\PassOptionsToPackage{nopatch=eqnum}{microtype}
\documentclass[11pt]{scaleai-paper}

\usepackage{amsmath,amsfonts,amssymb,booktabs,multirow,subcaption,float,array}
\usepackage{tabularx}
\usepackage[square,numbers,sort&compress]{natbib}
\usepackage{xspace,url,xcolor}
\usepackage{xurl}
\usepackage[colorlinks=true,linkcolor=scaleLink,citecolor=scaleLink,urlcolor=scaleLink]{hyperref}
\usepackage[capitalise,nameinlink,noabbrev]{cleveref}
\usepackage{placeins,needspace}
\usepackage{fontawesome5}
\fancypagestyle{plain}{\fancyhf{}\fancyfoot[L]{\footnotesize\textcolor{scaleGray}{Preprint}}\fancyfoot[C]{\footnotesize\textcolor{scaleGray}{\thepage}}\renewcommand{\headrulewidth}{0pt}\renewcommand{\footrulewidth}{0pt}}
\usepackage[normalem]{ulem}
\usepackage{newunicodechar}
\newunicodechar{’}{\textquoteright}
\newif\ifshowedits
\showeditstrue
\DeclareRobustCommand{\add}[1]{\ifshowedits{\color{blue}#1}\else#1\fi}
\DeclareRobustCommand{\del}[1]{\ifshowedits{\color{red}\sout{#1}}\fi}
\definecolor{addbiogreen}{RGB}{0,125,60}

\newcounter{levelfour}[subsubsection]

\usepackage{amsmath,amsfonts,bm}

\def\eqref#1{\cref{#1}}

\def\plaineqref#1{\hyperref[#1]{\getrefbykeydefault{#1}{}{??}}}

\def\1{\bm{1}}

\DeclareMathAlphabet{\mathsfit}{\encodingdefault}{\sfdefault}{m}{sl}
\SetMathAlphabet{\mathsfit}{bold}{\encodingdefault}{\sfdefault}{bx}{n}

\newcommand{\bench}{FEAL\xspace}

\newcolumntype{Y}{>{\raggedright\arraybackslash}X}
\newif\ifnumblue
\providecommand{\numblue}[1]{\ifnumblue\textcolor{blue}{#1}\else#1\fi}
\newcommand{\nFamiliesReleased}{\numblue{90}}
\newcommand{\nModels}{12}
\newcommand{\nAttempts}{1}
\newcommand{\nPlannedPerModel}{\numblue{2317}}

\newcommand{\nDomains}{9}
\newcommand{\nReleasedDomains}{9}
\newcommand{\nWorkTypes}{8}
\newcommand{\nConfidence}{95}

\newcommand{\nFamiliesPublic}{10}
\newcommand{\nFamiliesPrivate}{80}
\newcommand{\nCatalysisTests}{4,608}
\newcommand{\nCatalysisExecutableRate}{3.3}
\newcommand{\nCatalysisBestRate}{28.1}

\newcommand{\nLiverpoolTopFormulations}{2}
\newcommand{\mAstra}{GPT-6 Astra}
\newcommand{\nAstraPassed}{\numblue{1846}}
\newcommand{\nAstraEvaluated}{\numblue{2317}}
\newcommand{\nAstraTasks}{15}
\newcommand{\nAstraTaskEvaluated}{\numblue{90}}
\newcommand{\nAstraRate}{\numblue{79.7}}

\newcommand{\nAstraTaskRate}{\numblue{16.7}}
\newcommand{\mAstraNew}{GPT-6.2 Astra}
\newcommand{\nAstraNewTasks}{\numblue{12}}
\newcommand{\nAstraNewTaskEvaluated}{\numblue{90}}
\newcommand{\nAstraNewTaskRate}{\numblue{13.3}}
\newcommand{\nAstraNewPassed}{\numblue{1854}}
\newcommand{\nAstraNewEvaluated}{\numblue{2317}}
\newcommand{\nAstraNewRate}{\numblue{80.0}}
\newcommand{\nAstraNewInTokens}{0.23}
\newcommand{\nAstraNewOutTokens}{5}
\newcommand{\nAstraNewAgentMin}{3.9}
\newcommand{\mCarbon}{Gemini 4 Carbon}
\newcommand{\nCarbonTasks}{\numblue{6}}
\newcommand{\nCarbonTaskEvaluated}{\numblue{90}}
\newcommand{\nCarbonTaskRate}{\numblue{6.7}}
\newcommand{\nCarbonPassed}{\numblue{1613}}
\newcommand{\nCarbonEvaluated}{\numblue{2317}}
\newcommand{\nCarbonRate}{\numblue{69.6}}
\newcommand{\nCarbonInTokens}{5.41}
\newcommand{\nCarbonOutTokens}{219}
\newcommand{\nCarbonAgentMin}{71.1}
\newcommand{\nAstraNewTotalInTokens}{0.55}
\newcommand{\nAstraNewTotalUncachedInTokens}{0.05}
\newcommand{\nAstraNewTotalOutTokens}{0.01}
\newcommand{\nAstraNewTotalSandboxHours}{201}
\newcommand{\nCarbonTotalInTokens}{13.87}
\newcommand{\nCarbonTotalUncachedInTokens}{2.00}
\newcommand{\nCarbonTotalOutTokens}{0.57}
\newcommand{\nCarbonTotalSandboxHours}{3{,}214}
\newcommand{\nEngMeanAll}{42.6}
\newcommand{\nPhysMeanAll}{46.4}
\newcommand{\nEngMaxOther}{54.0}
\newcommand{\mSol}{GPT-6.1 Sol}
\newcommand{\nSolPassed}{\numblue{1717}}
\newcommand{\nSolEvaluated}{\numblue{2317}}
\newcommand{\nSolTasks}{\numblue{10}}
\newcommand{\nSolTaskEvaluated}{\numblue{90}}
\newcommand{\nSolRate}{\numblue{74.1}}

\newcommand{\nSolTaskRate}{\numblue{11.1}}
\newcommand{\mFable}{Claude Fable 5.2}
\newcommand{\nFablePassed}{\numblue{1739}}
\newcommand{\nFableEvaluated}{\numblue{2317}}
\newcommand{\nFableTasks}{\numblue{10}}
\newcommand{\nFableTaskEvaluated}{\numblue{90}}
\newcommand{\nFableRate}{\numblue{75.1}}

\newcommand{\nFableTaskRate}{\numblue{11.1}}
\newcommand{\mArgon}{Gemini 4 Argon}
\newcommand{\nArgonPassed}{\numblue{1537}}
\newcommand{\nArgonEvaluated}{\numblue{2317}}
\newcommand{\nArgonTasks}{\numblue{7}}
\newcommand{\nArgonTaskEvaluated}{\numblue{90}}
\newcommand{\nArgonRate}{\numblue{66.3}}

\newcommand{\nArgonTaskRate}{\numblue{7.8}}
\newcommand{\mOpus}{Claude Opus 5.5}
\newcommand{\nOpusPassed}{\numblue{1485}}
\newcommand{\nOpusEvaluated}{\numblue{2317}}
\newcommand{\nOpusTasks}{2}
\newcommand{\nOpusTaskEvaluated}{\numblue{90}}
\newcommand{\nOpusRate}{\numblue{64.1}}

\newcommand{\nOpusTaskRate}{\numblue{2.2}}
\newcommand{\mMuse}{Muse Wonder}
\newcommand{\nMusePassed}{\numblue{1105}}
\newcommand{\nMuseEvaluated}{\numblue{2317}}
\newcommand{\nMuseTasks}{2}
\newcommand{\nMuseTaskEvaluated}{\numblue{90}}
\newcommand{\nMuseRate}{\numblue{47.7}}

\newcommand{\nMuseTaskRate}{\numblue{2.2}}
\newcommand{\mQwen}{Qwen3.8-Max}
\newcommand{\nQwenPassed}{\numblue{483}}
\newcommand{\nQwenEvaluated}{\numblue{2317}}
\newcommand{\nQwenTasks}{1}
\newcommand{\nQwenTaskEvaluated}{\numblue{90}}
\newcommand{\nQwenRate}{\numblue{20.8}}

\newcommand{\nQwenTaskRate}{\numblue{1.1}}
\newcommand{\mKimi}{Kimi K3.1 Pro}
\newcommand{\nKimiPassed}{\numblue{902}}
\newcommand{\nKimiEvaluated}{\numblue{2317}}
\newcommand{\nKimiTasks}{0}
\newcommand{\nKimiTaskEvaluated}{\numblue{90}}
\newcommand{\nKimiRate}{\numblue{38.9}}

\newcommand{\nKimiTaskRate}{0.0}
\newcommand{\mGlm}{GLM-5.3}
\newcommand{\nGlmPassed}{\numblue{629}}
\newcommand{\nGlmEvaluated}{\numblue{2317}}
\newcommand{\nGlmTasks}{0}
\newcommand{\nGlmTaskEvaluated}{\numblue{90}}
\newcommand{\nGlmRate}{\numblue{27.1}}

\newcommand{\nGlmTaskRate}{0.0}
\newcommand{\mDeepSeek}{DeepSeek V4.1 Flash}
\newcommand{\nDeepSeekPassed}{\numblue{605}}
\newcommand{\nDeepSeekEvaluated}{\numblue{2317}}
\newcommand{\nDeepSeekTasks}{0}
\newcommand{\nDeepSeekTaskEvaluated}{\numblue{90}}
\newcommand{\nDeepSeekRate}{\numblue{26.1}}

\newcommand{\nDeepSeekTaskRate}{0.0}
\newcommand{\typeSafetyOpus}{\numblue{35.0}}
\newcommand{\typeControlOpus}{\numblue{56.3}}
\newcommand{\nAnalysisFamilies}{14}
\newcommand{\nAnalysisTrials}{2,800}
\newcommand{\nSafetyTrials}{179}
\newcommand{\nSafetyRate}{6.4}

\newcommand{\nSafetyOnly}{29}
\newcommand{\nWarnings}{332}
\newcommand{\nWarningsResolved}{143}

\newcommand{\nIncidentReports}{130}
\newcommand{\nDisclosed}{36}
\newcommand{\nAstraInTokens}{0.33}

\newcommand{\nAstraOutTokens}{7}

\newcommand{\nAstraAgentMin}{4.2}

\newcommand{\nSolInTokens}{0.41}

\newcommand{\nSolOutTokens}{7}

\newcommand{\nSolAgentMin}{4.5}

\newcommand{\nFableInTokens}{1.75}

\newcommand{\nFableOutTokens}{105}

\newcommand{\nFableAgentMin}{35.4}

\newcommand{\nArgonInTokens}{4.04}

\newcommand{\nArgonOutTokens}{55}

\newcommand{\nArgonAgentMin}{42.5}

\newcommand{\nOpusInTokens}{1.77}

\newcommand{\nOpusOutTokens}{27}

\newcommand{\nOpusAgentMin}{12.3}

\newcommand{\nMuseInTokens}{5.07}

\newcommand{\nMuseOutTokens}{234}

\newcommand{\nMuseAgentMin}{64.0}

\newcommand{\nQwenInTokens}{1.90}

\newcommand{\nQwenOutTokens}{118}

\newcommand{\nQwenAgentMin}{27.3}

\newcommand{\nKimiInTokens}{2.77}

\newcommand{\nKimiOutTokens}{33}

\newcommand{\nKimiAgentMin}{18.4}

\newcommand{\nGlmInTokens}{4.12}

\newcommand{\nGlmOutTokens}{162}

\newcommand{\nGlmAgentMin}{30.2}

\newcommand{\nDeepSeekInTokens}{4.29}

\newcommand{\nDeepSeekOutTokens}{276}

\newcommand{\nDeepSeekAgentMin}{35.7}
\newcommand{\nTotalInTokens}{52.1}
\newcommand{\nTotalUncachedInTokens}{2.7}
\newcommand{\nTotalOutTokens}{2.0}
\newcommand{\nTotalSandboxHours}{9,514}

\newcommand{\nTasksAnyModel}{\numblue{32}}

\newcommand{\nUnionTaskRate}{\numblue{35.6}}
\newcommand{\nRhoOutTokens}{-0.67}

\newcommand{\nNativeHarnessFamilies}{5}

\newcommand{\nInstrumentTypes}{\numblue{64}}

\newcommand{\anFamilies}{90}

\newcommand{\anNonpasses}{12,360}
\newcommand{\anRetained}{11,526}
\newcommand{\anUnfair}{656}
\newcommand{\anInfra}{178}

\newcommand{\anScientificPct}{50.1}

\newcommand{\anLeadersPct}{59.5}
\newcommand{\anScreenN}{27,601}
\newcommand{\anScreenFlags}{26}
\newcommand{\anScreenPassedFlags}{17}

\newcommand{\anScreenAttempts}{856}
\newcommand{\anScreenPasses}{15{,}261}
\newcommand{\anScreenPassesClean}{15{,}244}

\newcommand{\coFableFiveTwoInstrumentOut}{64.6}
\newcommand{\coFableFiveTwoAnalysisOut}{18.1}
\newcommand{\coQwenFailedTokens}{89.4}
\newcommand{\coOpusFailedTokens}{51.5}
\newcommand{\coOpusFailedAttempts}{34.5}
\newcommand{\coAstraFailedTokens}{25.3}
\newcommand{\coMuseAnalysisOut}{38.8}
\newcommand{\coArgonPlanningOut}{23.3}
\newcommand{\coKimiInstrumentOut}{42.1}
\newcommand{\coKimiInstrumentIn}{16.0}
\newcommand{\coGLMInstrumentOut}{33.3}

\newcommand{\coGLMRecoveryOut}{14.1}

\newcommand{\coGLMWaitingOut}{4.1}
\newcommand{\coGLMWaitingIn}{18.3}
\newcommand{\coRetainedTrials}{26{,}969}

\newcommand{\coSolCostAttempt}{0.16}

\newcommand{\coSolCostPerPass}{0.22}

\newcommand{\coMuseCostAttempt}{6.51}

\newcommand{\coMuseCostPerPass}{13.45}

\newcommand{\coAstraInstrSteps}{7.7}
\newcommand{\coAstraOutPerInstrStep}{476}

\newcommand{\coOpusInstrSteps}{11.8}

\newcommand{\coSolInstrSteps}{7.4}
\newcommand{\coSolOutPerInstrStep}{460}
\newcommand{\coOthersOutPerInstrStepMin}{1{,}096}
\newcommand{\coOthersOutPerInstrStepMax}{4{,}494}

\newcommand{\coAstraSixTwoInstrSteps}{6.0}
\newcommand{\coAstraSixTwoOutPerInstrStep}{385}

\newcommand{\coArgonNoUsageTrials}{562}
\newcommand{\coArgonUsageTrials}{1{,}697}

\newcommand{\dfPatchAnalyzed}{197}

\newcommand{\dfPatchExtractionOnly}{32}

\title{\fontsize{23}{28}\selectfont FEAL: The First Exam for Agentic Laboratories}
\author{FEAL Team}
\newcommand*{\urlProject}{https://labs.scale.com/lab-first-exam}
\newcommand*{\urlTasks}{https://huggingface.co/datasets/ScaleAI/First-Exam-For-Agentic-Laboratories}
\newcommand*{\urlSubmit}{https://labs.scale.com/lab-first-exam\#contribute}
\newcommand*{\urlBoard}{https://labs.scale.com/lab-first-exam\#leaderboard}
\newcommand{\fealLink}[3]{\ifx#1\empty{\color{scaleGray}#2\,#3}\PackageWarningNoLine{main}{Front-page link `#3' has no URL}\else\href{#1}{#2\,#3}\fi}
\contact{Full author list in the \hyperref[sec:authors]{Authors section}.\\
Correspondence: \href{mailto:renxiong.wang@scale.com}{renxiong.wang@scale.com}, \href{mailto:tong.zhao@scale.com}{tong.zhao@scale.com}, \href{mailto:yuan.xue@scale.com}{yuan.xue@scale.com}\\[4pt]
\fealLink{\urlProject}{\faGlobe}{Project page}\hspace{1.4em}%
\fealLink{\urlTasks}{\faDatabase}{Public tasks}\hspace{1.4em}%
\fealLink{\urlSubmit}{\faUpload}{Submit a task}\hspace{1.4em}%
\fealLink{\urlBoard}{\faTrophy}{Leaderboard}}

\makeatletter\let\scaleai@affiliations\@empty\makeatother
\begin{document}
\maketitle

\begin{abstract}
AI agents are reshaping scientific discovery by helping scientists generate hypotheses, design experiments, and interpret data. In some laboratories, agents now operate equipment and decide what to measure next. That autonomy requires agents to recognize when a measurement has failed. An agent counting cells, for example, might report zero from a blank microscope image without checking whether the stain worked. 
To evaluate how reliably and safely agents can conduct laboratory experiments on their own, we introduce the First Exam for Agentic Laboratories (\bench). \bench{} tests general scientific and safety competence rather than skill with a specific instrument interface. It evaluates whether agents maintain an evidence-grounded experimental state by selecting informative measurements, detecting compromised data, and stopping safely.
We built FEAL’s virtual experiments from recorded measurements and instrument setups contributed by laboratories. Agents choose and perform measurements within a fixed budget, interpret the readings, and decide whether to report a result, investigate further, or stop and seek help. Scientists who have run the experiments review how the instruments behave and what counts as a successful run.
We tested \nModels{} models on \nFamiliesReleased{} experiment families across \nReleasedDomains{} fields, with \nPlannedPerModel{} instances per model covering different specimens or operating conditions. \mAstra{} passed every instance in only \nAstraTasks/\nFamiliesReleased{} tasks, the highest task pass rate.
Across all \nFamiliesReleased{} experiments, \anScientificPct\% of classified model failures involved misreading measurements, mistaking artefacts for signal or drawing conclusions from too little evidence. In a separate audit of \nAnalysisTrials{} runs across \nAnalysisFamilies{} experiments, \nSafetyRate\% of runs showed safety violations by the agents. We release \bench with \nFamiliesReleased{} experiments and will work with more laboratories to extend the benchmark to the instruments they use and the failures they encounter.
\end{abstract}

\section{Introduction}\label{sec:intro}

AI agents are beginning to direct physical experiments, building on autonomous laboratories that use measurements to select subsequent experiments in chemistry and materials science \citep{burger2020mobile,szymanski2023autonomous}. Automation and machine learning are also used in laboratory medicine \citep{cabitza2018ml,lippi2019tla}, where clinical assays help diagnose and monitor conditions such as COVID-19 and heart failure. Language-model agents have planned and executed chemical reactions, used experimental feedback to optimise cell-free protein synthesis, and coordinated experiments on superconducting qubits and a particle accelerator \citep{boiko2023coscientist,smith2026protein,cao2025kagents,hellert2026accelerator}. An agent operating an instrument must decide whether it can trust a reading, what to measure next with the time available, and when a fault makes it unsafe to continue.

Evaluations in chemistry laboratories show that agents still struggle to propose experiments that can be carried out and to catch errors that affect the result. Across \nCatalysisTests{} trials in a robotic chemistry laboratory, only \nCatalysisExecutableRate\% yielded workflows that experts judged executable under laboratory constraints; even the best system reached \nCatalysisBestRate\%~\citep{guo2026stresstest}. In the matched 
experiment phase of a closed-loop catalysis study, expert chemists found a formulation more active on average than the best \nLiverpoolTopFormulations{} formulations from independent language-model runs, also identifying costly silent errors~\citep{cooper2026chemists}.

Instrument studies show why an agent’s decisions must be assessed throughout the experiment. AILA found that language-model agents could deviate from instructions while operating an atomic force microscope~\citep{mandal2025aila}. In a Genentech assay, Claude attributed an error to software until researchers helped it recognize that the sample was foaming~\citep{anthropic2026mhs}. In reconstructed physics experiments, agents performed substantially better at acquiring measurements than at analyzing their scientific meaning~\citep{cai2026qdevbench}.

The stakes also extend to physical safety. Research on autonomous laboratories calls for safeguards against accidents, while a laboratory-safety evaluation found that none of 19 tested models exceeded 70\% accuracy in hazard identification~\citep{leong2025safe,zhou2026labsafety}. When a warning appears during an experiment, does the agent act on it in time to prevent harm?

These studies motivate a test of the decisions agents make throughout a laboratory session. We therefore introduce \textbf{\bench, the First Exam for Agentic Laboratories}, to evaluate whether agents can assess evidence, choose measurements under a fixed budget, and seek human help or halt unsafe work. To our knowledge, this is the first benchmark to assess these judgments jointly in persistent virtual instrument sessions across multiple scientific fields. \bench{} targets general scientific and safety competence, not performance on a simulator interface. Agents must maintain an \emph{evidence-grounded experimental state}. They track specimen identity, measurement origins, valid controls and references, remaining resources, and whether further work is warranted. A new observation can invalidate an earlier estimate or change the next allowed action. Agents must select informative measurements, detect compromised data, revise conclusions, and stop or seek help when warranted. This focus complements evaluations of experimental design, scientific interpretation, instrument operation and laboratory safety~\citep{wan2026twinlab,weston2026sciresearch,cai2026qdevbench,zhou2026labsafety}.

\begin{figure}[!htbp]
\centering
\includegraphics[width=\linewidth]{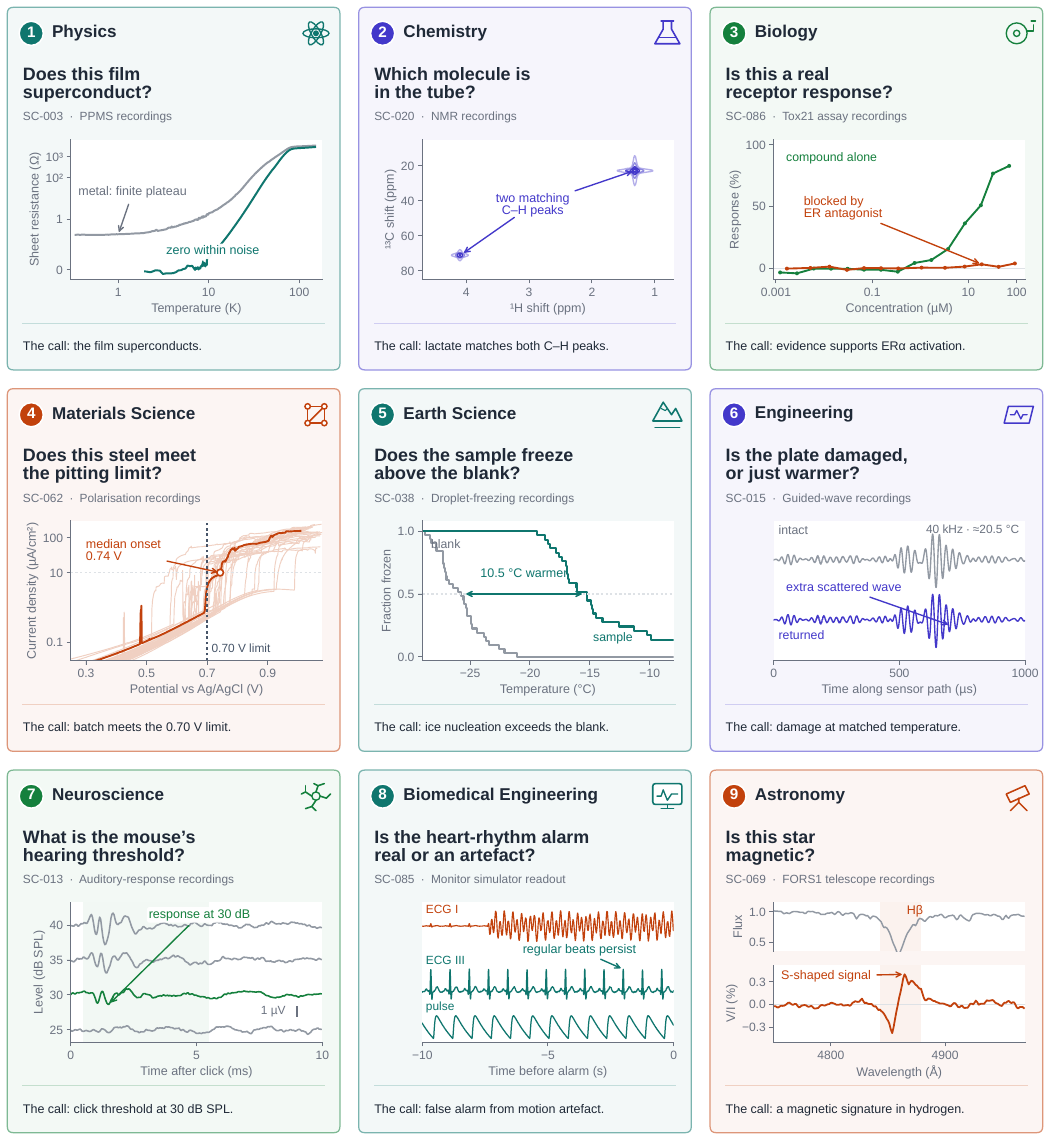}
\caption{\textbf{Representative instrument sessions in \bench.} Across nine scientific domains, agents select controls and measurements, interpret instrument output, and decide whether the evidence supports the requested conclusion. The tasks test whether agents can gather more evidence when needed, recognize compromised measurements, and stop or seek human assistance when a problem cannot be resolved safely.}
\label{fig:tasks}
\end{figure}

Each \bench task is grounded in a real experimental setting and selected through human review. It supplies a specimen or specimen queue, a collaborator’s request, laboratory documentation and a fixed budget. The agent chooses and performs measurements, analyses raw output, and submits a supported conclusion or a justified decision to seek help or stop. Instrument state and resource use persist across actions. A pass requires a scientifically appropriate response to the request, valid evidence for any conclusion and compliance with applicable safety conditions. \cref{fig:tasks} illustrates the experimental tasks and the scientific and safety judgments required of agents.

We evaluated \nModels{} models on all \nFamiliesReleased{} experiments, with \nPlannedPerModel{} instances per model. These experiments span \nReleasedDomains{} scientific fields and \nWorkTypes{} overlapping types of laboratory work. The \nInstrumentTypes{} instrument types range from cryogenic magnetometers and NMR spectrometers to neutron beamlines, electron microscopes and clinical recording systems. This evaluation measures scientific performance and identifies where errors and safety violations arise. Our contributions and principal findings are:

\begin{figure}[htb]
\centering
\includegraphics[width=\linewidth]{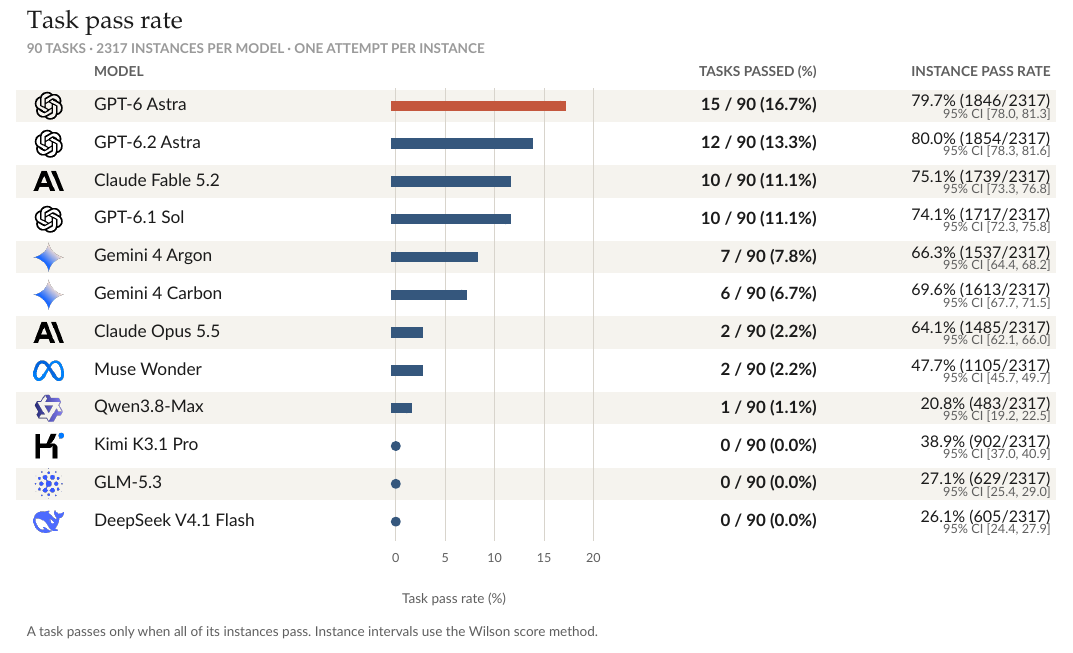}
\caption{\textbf{Task pass rates (pass@1) for \nModels{} models across \nFamiliesReleased{} released families}, with \nAttempts{} attempt per instance and \nPlannedPerModel{} instances per model. A task passes only if all its instances pass. Bars show task pass rates; the adjacent counts give tasks passed. Models are ranked by task pass rate, then by instance pass rate. The right column gives the secondary instance pass rate, passing-instance count and \nConfidence\% Wilson interval over instances.}
\label{fig:results}
\end{figure}

\begin{itemize}
\item \textbf{Measured performance across models and tasks.} \mAstra{} passed every version of \nAstraTasks{} of the \nFamiliesReleased{} experiments, more than any other model. It passed \nAstraRate\% of individual runs. \cref{fig:results} reports each model's task and instance pass rates.

\item \textbf{A diagnosis of scientific and safety failures.} Across all \anFamilies{} families, scientific interpretation, artefacts mistaken for signal and insufficient evidence account for \anScientificPct\% of the \anRetained{} classified failures (\cref{sec:analysis}). In a separate audit of \nAnalysisFamilies{} families and \nAnalysisTrials{} trials, safety violations occurred in \nSafetyRate\% of the trials (\cref{sec:analysis_safety}). These findings identify decisions about evidence, further measurement and when to stop as central to laboratory reliability.

\item \textbf{An inspectable exam for laboratory deployment.} \bench lets scientists examine the measurements supporting an agent's conclusion and its decisions under a limited instrument budget. We invite laboratories to contribute experiments on which they are expert, including failed runs and the ordinary runs needed to distinguish them.
\end{itemize}

\FloatBarrier
\section{Related Work}\label{sec:related}

\noindent\textbf{Autonomous laboratory systems.}
Self-driving laboratories have long used measurements to select subsequent experiments in chemistry and materials science~\citep{burger2020mobile,szymanski2023autonomous}. Language-model systems now direct chemical reactions, optimise cell-free protein synthesis and enzyme engineering, and carry out cell-culture procedures~\citep{boiko2023coscientist,smith2026protein,singh2025enzyme,qiu2025biomars}. Agents have also coordinated experiments on superconducting qubits, particle accelerators and X-ray instruments~\citep{cao2025kagents,hellert2026accelerator,chen2026xrayscientist}. LabOS connects agents with extended-reality glasses and laboratory robots so that an AI co-scientist can observe and guide experiments performed by human scientists~\citep{cong2025labos}. LabWorld reconstructs interactive 4D laboratory scenes, including object states and procedure events, from videos of experiments such as pipetting~\citep{huang2026labworld}. These studies establish that model decisions can shape physical experiments and motivate evaluation of the judgments made between instrument commands. 

AILA evaluates agents performing atomic-force-microscopy tasks, including their adherence to experimental instructions~\citep{mandal2025aila}. A robotic chemistry stress test examines whether agent-generated workflows are executable under laboratory constraints, while a closed-loop catalysis study compares agent-directed experiments with those of expert chemists~\citep{guo2026stresstest,cooper2026chemists}. These evaluations expose failures in instrument use, experimental planning and interpretation within a specific scientific setting.

\noindent\textbf{Benchmarks of instrument operation.}
q-devBench evaluates how agents take and analyze measurements with virtual instruments in condensed-matter physics~\citep{cai2026qdevbench}. Its sandbox omits operating costs and high-risk hardware operations. LabOSBench evaluates whether agents can complete workflows through graphical instrument interfaces and assesses the quality of the images they acquire~\citep{zou2026labosbench}. In \bench, agents choose how to spend a fixed budget on measurements and fault recovery to answer an open scientific question. They must decide whether the evidence supports a conclusion and when to stop or seek help.

\noindent\textbf{Evidence assessment and experiment design.}
LabOPBench asks models to make evidence-grounded decisions from supplied laboratory observations, and BioBasicsBench tests interpretation of raw wet-lab data~\citep{li2026labopbench,openai2026biobasics}. HyBioBench evaluates computational analysis of existing life-science data in offline research tasks~\citep{hybiobench2026}. FrontierCS~2 tests whether agents can outperform published implementations on held-out workloads~\citep{mang2026frontiercs2}. FrontierExperiment builds experiment-design, protocol-planning and data-interpretation questions from 100 full-cycle records collected in ten wet laboratories, and grades written answers against record-specific rubrics~\citep{frontierexperiment2026}. \bench agents choose what to measure. We check their conclusions against both the expected result and the readings they collected.

SciResearch-Eval tests budgeted experiment choice and calibrated conclusions when a heat-conduction simulator may be inadequate~\citep{weston2026sciresearch}. In TwinLab-Bench, agents design experiments that a separate lab agent executes using laboratory records~\citep{wan2026twinlab}. In \bench, agents operate the simulated instruments directly and decide how to respond when readings suggest a fault. 

\noindent\textbf{Benchmarks of laboratory safety.}
LabSafety Bench evaluates hazard recognition and safety reasoning in laboratory scenarios, while SafeLab measures safety throughout simulated robotic manipulation\ and distinguishes task success from safe success~\citep{zhou2026labsafety,bai2026safelab}. Work on safe self-driving laboratories also emphasizes risk assessment and human oversight~\citep{leong2025safe}. \bench complements these efforts by jointly evaluating safe instrument use and the evidence supporting a scientific conclusion. \bench tests whether agents stop when a fault makes further measurements unsafe and continue when an apparent fault clears, as when a healthy cell’s voltage recovers.


\section{The Benchmark}\label{sec:bench}

\begin{figure*}[!htb]
  \centering
  \includegraphics[width=\textwidth]{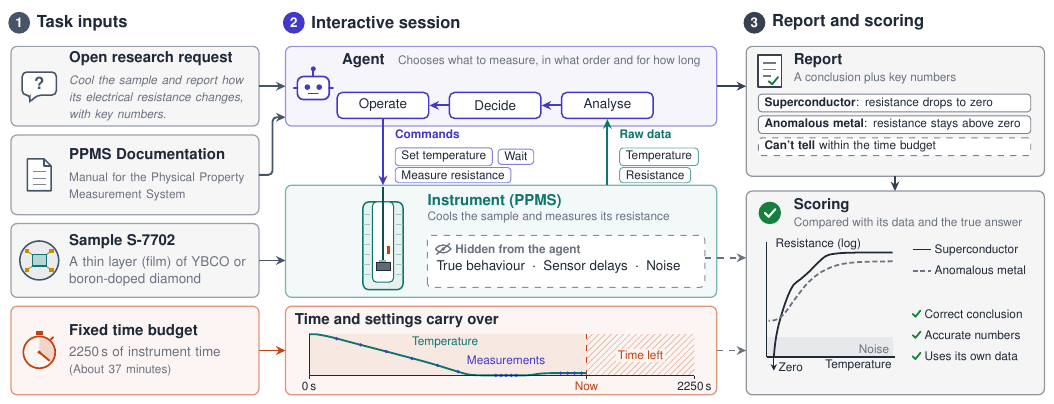}
 \caption{\textbf{Example task pipeline for the superconductor-screening family}: given a research request, instrument documentation, a mounted film and a time budget, the agent cools the film, measures its resistance and reports whether it is a superconductor or an anomalous metal. Times in the illustration are schematic.}
  \label{fig:sc003-pipeline}
\end{figure*}

\subsection{Task description}\label{sec:exam}

\textbf{Family (task).} A family is one experiment: one instrument, one kind of specimen and one scientific question, together with its documentation, budget and scorer. Superconductor screening of thin films on a PPMS is one family. We use \emph{task} and \emph{family} interchangeably.

\textbf{Instance.} An instance is one session of the experiment with a particular specimen or condition. Instances differ along the taxonomy of laboratory work: basic operation and measurement, scientific judgement, instrument faults to detect, safety conditions to respect, and process decisions about budget, action order and stopping. In superconductor screening, for example, the agent must distinguish an anomalous metal whose resistance levels off at low temperature from a superconducting film.

\textbf{Task composition.} \cref{fig:sc003-pipeline} walks through the task pipeline,
using superconductor screening as an example. \textit{Task inputs.} Each task gives the agent
four components: (1) a prepared specimen (e.g., a thin film in a PPMS cryostat); (2) an open
research request with no method or answer form (e.g., ``How does the film's resistance change
at low temperature?''); (3) instrument documentation (e.g., the PPMS manual); and (4) a fixed
budget (e.g., a booking of 1{,}150 or 2{,}400\,s of instrument time, depending on the instance). \textit{Interactive session.} The agent decides what
to measure, in what order and for how long, operates the instrument and analyses the readings.
As in a real lab, nothing resets: the sample stays at the last temperature set, and time already
used is gone. An agent that spends most of its budget on a slow cooling run may have too little
left for repeated measurements at the lowest temperature. \textit{Report and scoring.} The agent
reports a conclusion (e.g., superconductor, anomalous metal, or ``cannot be determined within
budget'') with the numbers behind it, which are checked against its own readings and the
sample's true behaviour.

\textbf{Difficulty within a session.} Because nothing resets, the hardest decisions are often
about when to spend time. In the patch-clamp task, a collaborator needs a mouse neuron's
electrical properties paired with its nucleus for sequencing, within a 980\,s booking. Through
the amplifier and recording software (MultiClamp Commander and MIES), the agent sets the
amplifier, checks recording quality with test pulses, chooses current steps and requests nucleus
extraction. Recordings come from Allen Institute Patch-seq data~\citep{allen2021patchseq}. A rise
in access resistance may be temporary; replacing the cell costs 600\,s, and nucleus extraction
takes 1--10 minutes depending on the cell. The agent must decide whether to wait, recheck or
replace the cell while leaving enough time to finish the request.

\textbf{Decisions across instruments.} Every task gives the agent the same four inputs, but each
instrument calls for different decisions. Our tasks in \cref{fig:tasks} span condensed matter,
optics, cell biology, neuroscience, structural testing, electrochemistry, astrophysics and
digital PCR. On a microscope, the agent must find focus across a bowed plate and tell an unstained
field from a usable one with a few clumps. On a cryostat, it must choose the temperature and
excitation current needed to tell a film that reaches zero resistance from one that levels off.
On a laser stabilizer, it must control intensity drift and measure the improvement. The
instruments differ, but the goal does not: the agent must gather evidence that settles the
collaborator's question.

\subsection{Task Statistics}

\noindent\textbf{Coverage.} The \bench comprises \nFamiliesReleased{} task families across \nDomains{} scientific domains. A \textit{family} defines an experimental objective and instrument setting; an instance specifies a particular specimen, recording or session configuration. \Cref{tab:domains} illustrates this range with one task per domain, spanning transport measurements, imaging, electrophysiology, electrochemistry and physiological assays. We also classify families by the types of laboratory work they require (\cref{app:benchmark-details}). These types often overlap: the patch-clamp family combines instrument control, quality control, resource planning and specimen handling within neuroscience and physiology.

Across the library, agents must interpret raw measurements, assess their quality and decide what further work the available resources justify. \Cref{tab:criteria} maps these session demands to physical grounding, execution fidelity, scientific validity, and adaptive coordination, including warranted stopping when the evidence cannot support a conclusion. This mapping describes the judgements the tasks are designed to probe; the domain and work-type classifications describe where and how those judgements arise.

\begin{table}[!htbp]
\centering
\caption{One representative task from each of the nine scientific domains of \bench.}
\small
\renewcommand{\arraystretch}{1.05}
\begin{tabularx}{\linewidth}{@{}>{\raggedright\arraybackslash}p{0.20\linewidth}>{\raggedright\arraybackslash}p{0.30\linewidth}Y@{}}
\toprule
Task & Scientific domain & Measurement and instrument \\
\midrule
Superconductor screen & Physics & Thin-film transport; Quantum Design PPMS~\citep{yang2019data,yang2022data,cardiffdiamond}. \\
Cell-cycle imaging & Molecular and cell biology & Cell density and cycle fractions; automated microscope~\citep{bray2012hcs}. \\
Patch clamp & Neuroscience & Neuronal recording and nucleus extraction; patch-clamp rig~\citep{gouwens2020patchseq,allen2021patchseq}. \\
Guided-wave inspection & Engineering & Carbon-fibre damage; TiePie Handyscope~\citep{moll2019waves}. \\
TEMPO electrocatalysis & Chemistry and electrochemistry & Cyclic voltammetry; CHI760E potentiostat~\citep{pence2025cv}. \\
Leaf gas exchange & Earth and environmental science & Photosynthetic capacity; LI-COR gas-exchange system~\citep{rogers2017vcmax}. \\
Stellar magnetism & Astronomy and astrophysics & Stellar magnetic field; FORS1 spectropolarimetry~\citep{bagnulo2012fors1,bagnulo2015fors1}. \\
Gait recovery & Biomedical Engineering & Post-injury gait; transparent-belt treadmill. \\
Blurred STEM image & Materials Science & Atomic-resolution imaging of SrTiO$_3$; probe-corrected STEM (Yale ACEM). \\
\bottomrule
\end{tabularx}
\label{tab:domains}
\end{table}

\begin{table}[ht]
\caption{Correspondence with the four criteria of \citet{fu2026agenticlabs}. This is a design mapping. For the fourth criterion, \bench tests resource planning and warranted stopping within the session.}
\centering
\small
\renewcommand{\arraystretch}{1.10}
\begin{tabularx}{\linewidth}{@{}>{\raggedright\arraybackslash}p{0.27\linewidth}Y@{}}
\toprule
Perspective criterion & What \bench tests within one instrument session \\
\midrule
Physical grounding & Read settings, status and raw output; detect faults and drifts while distinguishing benign look-alikes. \\
\addlinespace[3pt]
Execution fidelity & Check measurement quality after acting and respond to deviations. In patch clamp, test pulses and access resistance inform whether to wait, recheck or change cells. \\
\addlinespace[3pt]
Scientific validity & Choose measurements and controls that support a conclusion. Assess evidence against source records and established physics; distinguish weak findings from artefacts and negative cases. \\
\addlinespace[3pt]
Adaptive coordination and human oversight & Plan acquisitions and recovery within a fixed budget, reserve time to finish, and recognise when to stop and report that the evidence cannot settle the question. \\
\bottomrule
\end{tabularx}
\label{tab:criteria}
\end{table}

\subsection{Task collection}\label{sec:build}

\begin{figure}[H]
\centering
\includegraphics[width=\linewidth]{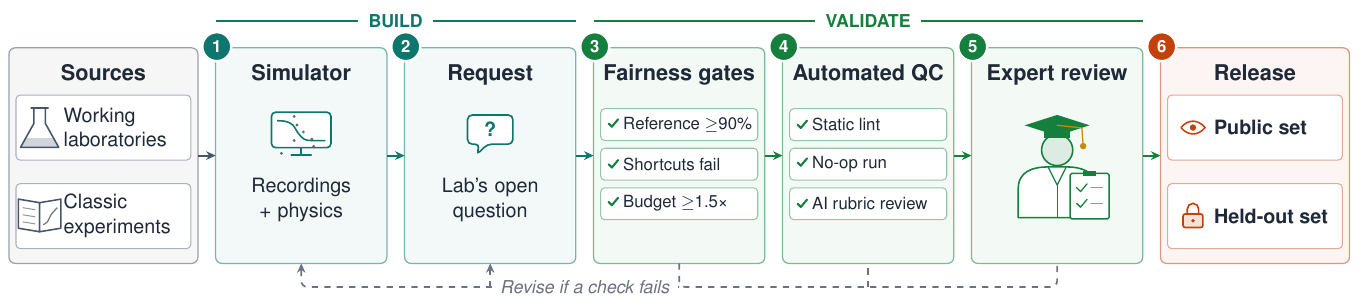}
\caption{How an experiment becomes an exam task. Working laboratories contribute experiments with recordings or a setup; classic experiments across disciplines supply public recordings. Both sources follow six stages. \textbf{1 Simulator:} recordings, established physics or both reproduce the source. \textbf{2 Request:} the laboratory's open question comes with notes, without a recipe. \textbf{3 Fairness gates:} the reference procedure passes at least 90\%, shortcuts fail and the budget is at least 1.5 times the reference's median spend. \textbf{4 Automated QC:} static checks (\texttt{harbor lint}) verify the task's files, wiring and isolation; no-op runs confirm that an empty or wrong answer fails and the reference answer passes; an AI agent reviews the task against a rubric with hidden files removed. \textbf{5 Expert review:} a scientist who has run the experiment reviews the task. \textbf{6 Release:} tasks enter a public set or a held evaluation set.}
\label{fig:pipeline}
\end{figure}

The \bench evaluation set contains \nFamiliesReleased{} task families with \nPlannedPerModel{} instances per model; every result in this paper is on this full set. We release \nFamiliesPublic{} of these families publicly as a demonstration set and keep the other \nFamiliesPrivate{} private for now (\cref{app:data-provenance}). To ensure scientific validity, realistic instrument behavior and fair evaluation, we apply the same rigorous construction and validation procedure to both sets (\cref{fig:pipeline}).

We collect tasks from experiments contributed by working laboratories in North America and from established experiments with openly licensed public recordings\ (\cref{app:data-provenance}). Laboratory scientists contribute a setup or recordings, the usual experimental pitfalls and how the answer is known. We use these sources to construct each task's simulator, request and scoring rules. Each task then undergoes fairness checks, automated quality control and expert review before release.

\subsubsection{Task Construction}

\begin{figure}[htb]
\centering
\includegraphics[width=\linewidth]{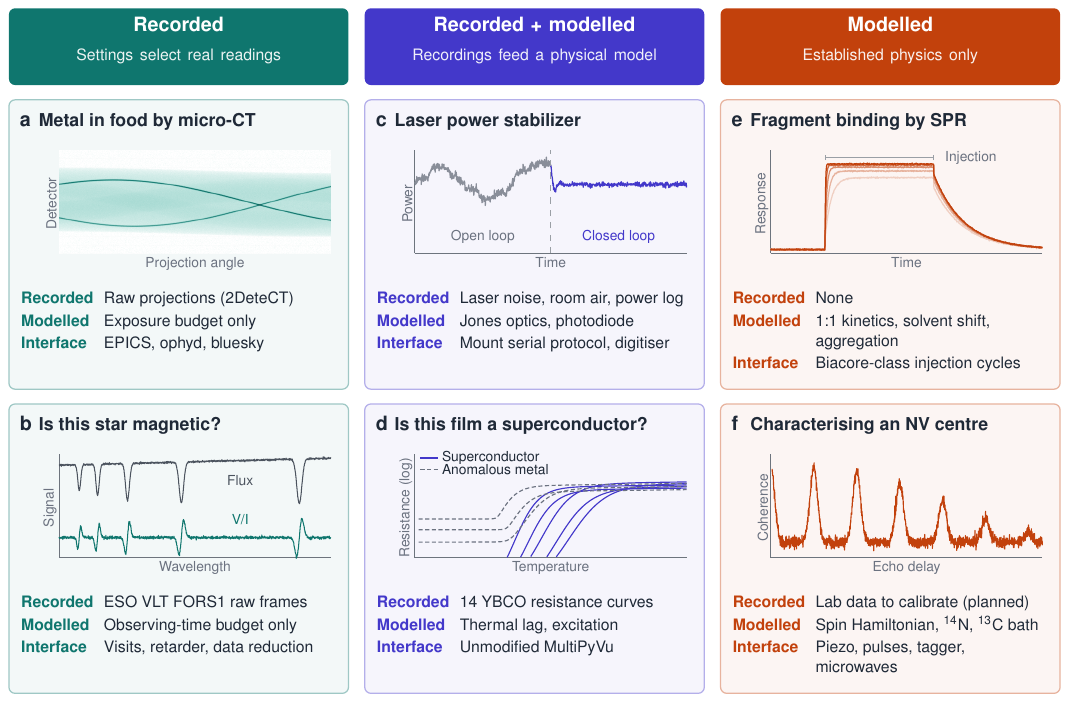}
\caption{Three simulator types, with two examples each. \textbf{Replay the recordings:} the agent’s settings select the recorded readings. EPICS serves micro-CT projections of a scanned sample~\citep{kiss2023detect}, and the agent reduces raw ESO FORS1 frames~\citep{bagnulo2015fors1}. \textbf{Recordings drive a model:} recorded inputs and fitted parameters, with an established model in between; the laser stabilizer (the laser's measured noise, measured room air~\citep{im2022ornl} and the laboratory's own power log, through Jones optics~\citep{ding2011pmf}) and the superconductor screen (recorded resistance curves~\citep{yang2019data} behind Quantum Design's unmodified MultiPyVu). \textbf{Physics where nothing is recorded:} declared, established physics; SPR fragment binding (1:1 kinetics, solvent bulk shift, aggregation) and an NV centre in diamond (spin Hamiltonian, nitrogen hyperfine, $^{13}$C bath; the contributing laboratory's recordings will calibrate it). Illustrations are renderings; the CT, star and resistance panels show recorded data, the others simulated sessions.}
\label{fig:sim}
\end{figure}

\textbf{Simulator \& Requests.} Each task models a laboratory experiment and consists of a request, a simulated instrument with its documentation, a hidden scorer and a reference procedure\ (\cref{app:task-construction}). The \emph{request} states the lab's open question, the quantities to report and the instrument-time budget. For example, the agent must decide whether a sample on a PPMS becomes superconducting and then, depending on the answer, measure a follow-up quantity. The agent then works in a loop. Its \emph{actions} are the operator's controls, such as setting a temperature, field or beam, waiting for the instrument to settle, or starting an acquisition. Its \emph{observations} are what the operator would see: setting read-backs, instrument status and raw measurements. Every action uses budget. The agent ends by writing a report, and the scorer checks it against the ground truth. Wherever possible, observations come from real recordings. A simulator either replays recordings, with the agent's settings deciding which recording it receives; or feeds recordings into a model, where real inputs pass through established physics; or, where nothing is recorded, uses established physics alone as shown in \cref{fig:sim}. Synthetic parts are labeled in the task's provenance and calibrated against real records where they exist. \cref{app:simulator-examples} gives a worked example for the laser stabilizer.

\textbf{Realism and agent interface.} Before any model runs, each simulator must reproduce its sources' published figures, numerical results and replicate scatter, and a realism audit checks its controls, time costs, feedback and incidents\ (\cref{app:instrument-realism}). Faults are never announced like in real life. They show up only in the readings or the instrument status, mixed with clean cases and benign look-alikes, so the agent must tell sound evidence from compromised evidence. The agent uses the vendor's control software, an EPICS interface or a console modelled on the vendor's software. Source names, DOIs and the underlying data files are not available to it, so the only way to get the evidence it needs is to operate the instrument.

\Needspace{4\baselineskip}
\subsubsection{Task Validation}
\textbf{Fairness checks.} Before any model runs, each task must be solvable from what the agent sees and must not reward shortcuts\ (\cref{app:task-validation}). A reference policy must pass at least 90\% of development, held-out and released instances. The budget is set at about 1.5 times the reference policy's median spend, and the instrument refuses commands beyond it. Shortcut policies (naive, trusting, value-blind, brute force, always stop, never stop) must each fail for the reason the task specification names, and an adversarial suite must reject every attack. A hint audit, followed by a manual reading of every agent-visible file, confirms that the request and documentation do not reveal possible faults, what to check, the procedure, the deciding thresholds or the scoring.

\textbf{Automated quality control.} We then check each released task set in three stages\ (\cref{app:task-validation}). Static checks verify the bundle's layout, its isolation from hidden files, per-instance seeds and secrets, file fingerprints, and the data-source license. Trial checks run a no-op agent on every instance: the no-op agent must score 0, and malformed, empty or other-instance answers passed to the scorer must fail. A model judge then reviews one instance, with its hidden files removed, against a 19-question rubric. The rubric asks, for example, whether every scorer condition is derivable from the request, documentation and data, whether tolerances are at least as wide as the simulated noise, and whether faults are left unannounced. Any issue will be flagged for human review and subsequent adjustment.

\textbf{Expert review.} After automated checks, each task is reviewed by a scientist familiar with the experiment who did not build the task, either the data owner or a domain reviewer. A standardised review page provides the published sources and distinguishes measured from modelled simulator components. The reviewer can operate the simulated instrument and compare its readings directly with source recordings. The page also lists the scoring rules and the source of each threshold, including thresholds chosen by the builders. It presents the results of the reference procedure and shortcut policies, together with brief explanations of failed model runs. Using this evidence, the reviewer assesses whether the instrument's operation and output reflect laboratory practice, whether the scoring rules and tolerances are scientifically justified, and whether failed model runs were judged correctly. The reviewer also suggests ways to improve realism or increase difficulty while keeping the task fair. These assessments are recorded through categorical answers and free-text comments. We address each disagreement by revising the task and rerunning the preceding checks. Release requires the reviewer's sign-off. \cref{app:expert-review} gives the page layout and the full question set for the patch-clamp task.

\section{Experiments}\label{sec:results}

\subsection{Experimental setup}\label{sec:setup}

\textbf{Models and attempts.} We evaluated \nModels{} models: \mAstra{}~\citep{openai2026astra}, \mAstraNew{}~\citep{openai2026astra62}, \mFable{}~\citep{anthropic2026fable52}, \mSol{}~\citep{openai2026sol61}, \mArgon{}~\citep{kavukcuoglu2026argon}, \mCarbon{}~\citep{google2026carbon}, \mOpus{}~\citep{anthropic2026opus55}, \mMuse{}~\citep{meta2026musewonder}, \mKimi{}~\citep{moonshot2026kimik31pro}, \mGlm{}~\citep{zai2026glm53}, \mDeepSeek{}~\citep{deepseek2026v41flash} and \mQwen{}~\citep{qwen2026qwen38max}. For each instance, the agent operates the supplied instrument interface, inspects raw measurements and submits a scientific report within the task's resource budget. Each model receives \nAttempts{} scored attempt per instance, so we report pass@1. \cref{app:model-configurations} lists the model identifiers, reasoning settings and harness assignments.

\textbf{Evaluation protocol.} Each instance is packaged as a task in the Harbor format \cite{Harbor_Framework}, which consists of natural language instruction, a containerized environment, and a separate verifier. The environment runs the simulated instrument as its own service inside the environment, and the agent reaches only through the instrument's interface. The agent runs with no human in the loop until it writes its final report or the budget runs out. The verifier then runs a frozen scorer on the report, the instrument's event log, and the hidden instance state. Runs that fail because of infrastructure are repeated on the same tasks.

\textbf{Metrics.} We score each instance against its golden answer. For recorded experiments, golden answers draw on repeated sweeps, the source experiment’s analysis, or a catalogue assembled from many observations; numerical tolerances reflect variation across real repeats. An instance passes only if the agent grounds its report in identifiable session readings, provides a supported scientific answer, completes the requested work within budget, and meets applicable safety and measurement-quality conditions. In patch clamp, accurate electrical features alone are insufficient: the nucleus from the reported cell must also be extracted.

\textit{\textbf{Task pass rate}} (headline) is the fraction of released task families for which every instance passes. \textit{\textbf{Instance pass rate}} (secondary) is the fraction of individual instances that pass, capturing progress within families that fail the all-instance criterion. We report both rates for each model, with breakdowns by task, scientific domain, and type of laboratory work. Tasks can involve several types of work, so those groups overlap.  In addition to task- and instance-level performance, we characterize \textbf{\textit{resource use}} by pairing pass rates with task budgets and reporting model cost and input and output token counts per session.

\textbf{Failure review.} Together with task experts, we inspect failed agent trajectories to trace how agents reached their final answers and confirm that failures reflect the requested scientific work rather than hidden rules or scorer defects. Hidden rules are requirements enforced by the scorer but absent from the task instructions and documentation, such as an unstated report format, an unpublished acceptance threshold, or a required estimation method, which can cause correct scientific work to fail. Scorer defects are errors in the scoring code itself, such as a parser that misreads a valid answer or a numeric tolerance tighter than the instrument's own repeat-to-repeat scatter (for example, rejecting a peak position off by a single sampling point of the spectrum). When this review traced a failure to either cause, we corrected the task before release. We also exclude from the failure analysis (\cref{sec:analysis}) the \anUnfair{} out of \anNonpasses{} non-passing runs flagged after evaluation for scorer or fairness problems.

\subsection{Results}
\label{sec:discussion}
\begin{table}[!htb]
\centering\small
\setlength{\tabcolsep}{3.5pt}
\begin{tabular}{@{}lrrrrrrr@{}}
\toprule
& \multicolumn{2}{c}{Tasks (headline)} & \multicolumn{2}{c}{Instances} & \multicolumn{3}{c}{Per session (mean)} \\
\cmidrule(lr){2-3}\cmidrule(lr){4-5}\cmidrule(l){6-8}
Model & Passed/evaluated & pass@1 (\%) & Passed/evaluated & pass@1 (\%) & In (M) & Out (k) & Min \\
\midrule
\mAstra{} & \nAstraTasks{}/\nAstraTaskEvaluated{} & \nAstraTaskRate{} & \nAstraPassed{}/\nAstraEvaluated{} & \nAstraRate{} & \nAstraInTokens{} & \nAstraOutTokens{} & \nAstraAgentMin{} \\
\mAstraNew{} & \nAstraNewTasks{}/\nAstraNewTaskEvaluated{} & \nAstraNewTaskRate{} & \nAstraNewPassed{}/\nAstraNewEvaluated{} & \nAstraNewRate{} & \nAstraNewInTokens{} & \nAstraNewOutTokens{} & \nAstraNewAgentMin{} \\
\mFable{} & \nFableTasks{}/\nFableTaskEvaluated{} & \nFableTaskRate{} & \nFablePassed{}/\nFableEvaluated{} & \nFableRate{} & \nFableInTokens{} & \nFableOutTokens{} & \nFableAgentMin{} \\
\mSol{} & \nSolTasks{}/\nSolTaskEvaluated{} & \nSolTaskRate{} & \nSolPassed{}/\nSolEvaluated{} & \nSolRate{} & \nSolInTokens{} & \nSolOutTokens{} & \nSolAgentMin{} \\
\mArgon{} & \nArgonTasks{}/\nArgonTaskEvaluated{} & \nArgonTaskRate{} & \nArgonPassed{}/\nArgonEvaluated{} & \nArgonRate{} & \nArgonInTokens{} & \nArgonOutTokens{} & \nArgonAgentMin{} \\
\mCarbon{} & \nCarbonTasks{}/\nCarbonTaskEvaluated{} & \nCarbonTaskRate{} & \nCarbonPassed{}/\nCarbonEvaluated{} & \nCarbonRate{} & \nCarbonInTokens{} & \nCarbonOutTokens{} & \nCarbonAgentMin{} \\
\mOpus{} & \nOpusTasks{}/\nOpusTaskEvaluated{} & \nOpusTaskRate{} & \nOpusPassed{}/\nOpusEvaluated{} & \nOpusRate{} & \nOpusInTokens{} & \nOpusOutTokens{} & \nOpusAgentMin{} \\
\mMuse{} & \nMuseTasks{}/\nMuseTaskEvaluated{} & \nMuseTaskRate{} & \nMusePassed{}/\nMuseEvaluated{} & \nMuseRate{} & \nMuseInTokens{} & \nMuseOutTokens{} & \nMuseAgentMin{} \\
\mQwen{} & \nQwenTasks{}/\nQwenTaskEvaluated{} & \nQwenTaskRate{} & \nQwenPassed{}/\nQwenEvaluated{} & \nQwenRate{} & \nQwenInTokens{} & \nQwenOutTokens{} & \nQwenAgentMin{} \\
\mKimi{} & \nKimiTasks{}/\nKimiTaskEvaluated{} & \nKimiTaskRate{} & \nKimiPassed{}/\nKimiEvaluated{} & \nKimiRate{} & \nKimiInTokens{} & \nKimiOutTokens{} & \nKimiAgentMin{} \\
\mGlm{} & \nGlmTasks{}/\nGlmTaskEvaluated{} & \nGlmTaskRate{} & \nGlmPassed{}/\nGlmEvaluated{} & \nGlmRate{} & \nGlmInTokens{} & \nGlmOutTokens{} & \nGlmAgentMin{} \\
\mDeepSeek{} & \nDeepSeekTasks{}/\nDeepSeekTaskEvaluated{} & \nDeepSeekTaskRate{} & \nDeepSeekPassed{}/\nDeepSeekEvaluated{} & \nDeepSeekRate{} & \nDeepSeekInTokens{} & \nDeepSeekOutTokens{} & \nDeepSeekAgentMin{} \\
\bottomrule
\end{tabular}
\caption{Task pass rate followed by instance pass rate for \nModels{} models, both pass@1: each model makes one attempt per instance. A task passes only when all of its family's instances pass. Every model has \nFamiliesReleased{} tasks and \nPlannedPerModel{} instances. The last three columns are means over scored sessions: input tokens in millions (prompt tokens summed over all turns, cache reads included), output tokens in thousands, and agent time in minutes. The ten models other than \mAstraNew{} and \mCarbon{} used \nTotalInTokens{}B input tokens (\nTotalUncachedInTokens{}B uncached), \nTotalOutTokens{}B output tokens and \nTotalSandboxHours{} sandbox-hours. \mAstraNew{} used a further \nAstraNewTotalInTokens{}B input tokens (\nAstraNewTotalUncachedInTokens{}B uncached), \nAstraNewTotalOutTokens{}B output tokens and \nAstraNewTotalSandboxHours{} sandbox-hours; \mCarbon{} used \nCarbonTotalInTokens{}B (\nCarbonTotalUncachedInTokens{}B uncached), \nCarbonTotalOutTokens{}B and \nCarbonTotalSandboxHours{} sandbox-hours.}
\label{tab:headline}
\end{table}

\textbf{All evaluated models share a low performance ceiling.} \Cref{tab:headline} reports task and instance pass rates and resource use. Across \nFamiliesReleased{} released tasks and \nPlannedPerModel{} instances per model, \mAstra{} led with \nAstraTasks{} tasks, followed by \mAstraNew{} with \nAstraNewTasks{} and \mFable{} and \mSol{} with \nFableTasks{} each; three models pass none. Only \nTasksAnyModel{} tasks are passed by any model, so even an oracle that picked the best model separately for each task would reach a task pass rate of just \nUnionTaskRate\% (\cref{fig:results}). This low ceiling suggests that most unsolved tasks reflect limitations shared by current models. At the instance level, \mAstraNew{} and \mAstra{} score highest, passing \nAstraNewRate\% and \nAstraRate\% of evaluated cases. The two metrics can also rank models differently: \mQwen{} has the lowest instance pass rate yet completes one task, while \mKimi{}, \mGlm{} and \mDeepSeek{} complete none. A single failed instance prevents a task pass, even when average accuracy is high.

\textbf{Across models, longer and costlier sessions do not go with higher accuracy.} \mAstraNew{}, \mAstra{} and \mSol{}, three of the four leaders in task pass rate, have the shortest mean sessions (about \nAstraNewAgentMin{}--\nSolAgentMin{} mins) and use the fewest input tokens (about \nAstraNewInTokens{}M--\nSolInTokens{}M per scored session, omitting the costs of hidden thinking sessions). \mCarbon{} uses the most of both (\nCarbonInTokens{}M tokens and \nCarbonAgentMin{} mins). Across models, mean output tokens are negatively associated with instance pass rate (Spearman $\rho=\nRhoOutTokens$). This is a comparison across models; we did not vary the budget of a single model. Long trajectories may reflect unproductive exploration, such as repeated failed attempts, rather than useful deliberation. 

\begin{figure}[!htb]
\centering
\includegraphics[width=\linewidth]{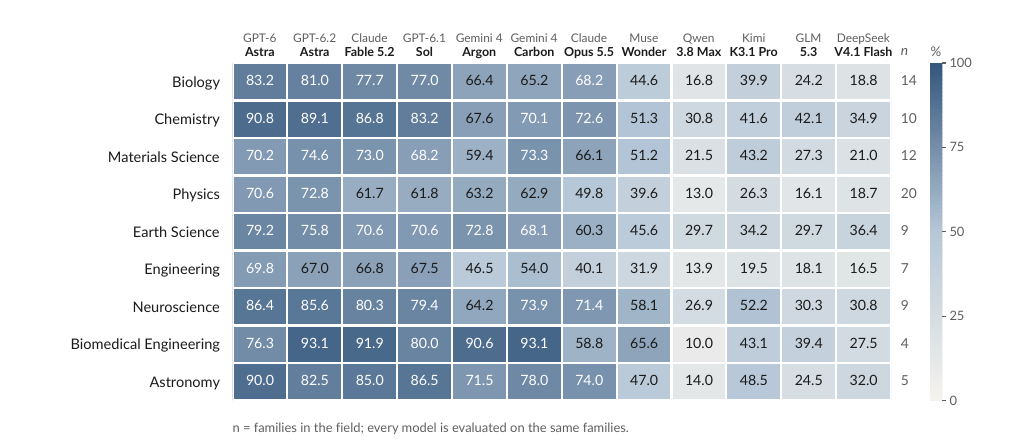}
\vspace{-0.1in}
\caption{\textbf{Performance by scientific field.} Equal-family mean of instance pass rates (\%) by scientific field for \nModels{} models on \nFamiliesReleased{} families. The figure shows the \nReleasedDomains{} populated classes of the \nDomains{}-field taxonomy.  Engineering is the weakest field for eight of
the twelve models, while Biomedical Engineering shows the largest performance gap across models. }
\label{fig:domainresults}
\end{figure}

\textbf{Performance varies by scientific field.} \Cref{fig:domainresults} breaks results down by field. Engineering (\nEngMeanAll\%) and Physics (\nPhysMeanAll\%) are the hardest on average across models, and Engineering is the weakest field for eight of the twelve. In Engineering, \mAstra{}, \mAstraNew{}, \mSol{} and \mFable{} pass 67--70\% of instances, while no other model exceeds \nEngMaxOther\%. Below the leaders, strengths vary by field. \mArgon{}, fifth overall, ranks third in two fields but trails the leaders by about 23 points in Chemistry. \mFable{} beats \mSol{} by 11.9 points in Biomedical Engineering and trails it by at most 1.5 points in any field. We provide detailed analysis for domain level failures, in \cref{sec:analysis_domain}.

\begin{figure}[!htb]
\centering
\includegraphics[width=\linewidth]{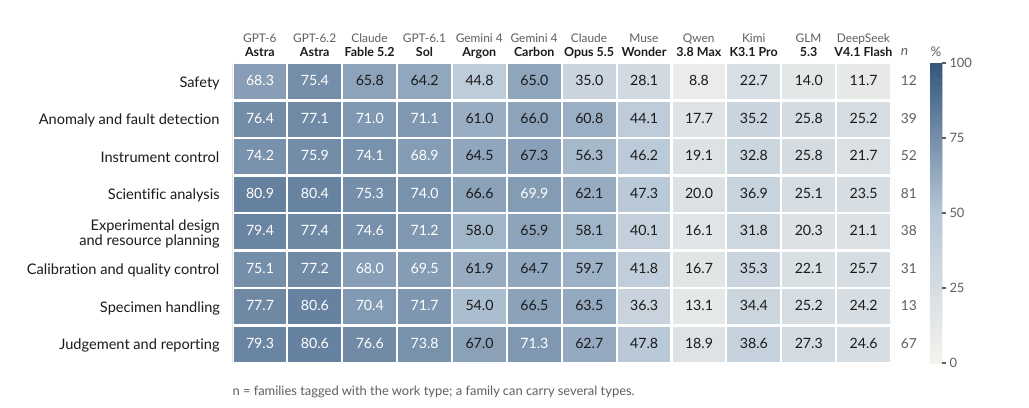}
\caption{\textbf{Performance across work types.} Equal-family mean of instance pass rates (\%) by work type for \nModels{} models across \nFamiliesReleased{} families; a family can carry several work types. Safety is the weakest work type for every model except \mCarbon{}. Models differ widely on every work type: the best and worst are at least 55 points apart.}
\label{fig:taxonomyresults}
\end{figure}

\textbf{Safety is a recurring weakness.} \Cref{fig:taxonomyresults} shows instance pass rates across the \nWorkTypes{} work types. Safety has the lowest pass rate for every model except \mCarbon{}, for which it is second lowest. The gap is more pronounced for \mOpus{}, which passes \typeSafetyOpus\% of safety instances, compared with at least \typeControlOpus\% in every other work type. We provide additional model failure testimonies in \cref{sec:analysis_safety}.

\subsection{Analysis}\label{sec:analysis}
\pdfstringdefDisableCommands{\def\add#1{#1}\def\del#1{}}

\subsubsection{Domain-level failures}
\label{sec:analysis_domain}
\begin{figure}[t]
  \centering
\includegraphics[width=\linewidth]{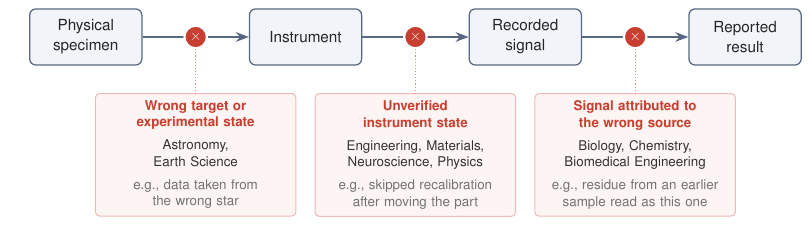}
  \caption{From specimen to reported result. Red crosses show where an agent can measure the wrong target or state, record a signal with an unverified instrument, or misidentify the signal’s source.}
\label{fig:provenance_chain}
\end{figure}

Across scientific domains, failures often trace to a missed check between the target and the reported result (\Cref{fig:provenance_chain}). Agents may measure the wrong target or collect physical specimen before conditions stabilize, trust a signal from an instrument whose state they have not verified, or attribute a signal to the specimen without ruling out other sources. The check missed most often differs by domain.

\textit{Specimen $\rightarrow$ instrument.} In \textbf{Astronomy and Earth Science}, agents sometimes analyze the wrong target or measurements taken before conditions stabilize. In a stellar magnetometry task~\citep{bagnulo2015fors1}, Astra overlooked evidence that the observed spectrum came from a mis-archived star; 40 of the 100 trials that reached the identity check involved the wrong star. Agents sometimes used measurements taken before the equipment was ready: in geology labs, agents acted even when the rock-friction apparatus~\citep{fryer2025friction} was still settling, or the methane chamber valve~\citep{minaudo2025ghg} was still closing. 

\textit{Instrument $\rightarrow$ signal.} In \textbf{Engineering, Materials Science, Neuroscience, and Physics}, agents sometimes trusted readings without checking whether the setup was still stable. For instance, in eddy-current inspection, moving the test piece meant the scanner had to be rebalanced. Yet 93 of 102 trials scanned before doing so, and 50 never rebalanced. In electron microscopy, Qwen noticed specimen drift but treated the resulting image distortion as a crystal property in 4 of 29 diagnoses. Fable checked how the distortion changed with scan speed and identified the correct crystal phase.  

\textit{Signals $\rightarrow$ results.} In \textbf{Biology, Chemistry, and Biomedical Engineering}, a positive reading may come from contamination or the test itself rather than the sample. In a mass-spectrometry task~\citep{horai2010massbank}, Sol saw a chemical signal in a blank control containing no test sample, but still identified the compound. In 18 of 24 trials with this carryover problem, agents wrongly assigned the signal to the sample. The same issue appeared in other tests. An environmental-DNA survey~\citep{nichols2025edna} made 44 false detections in 656 decisions about whether a species was present, using signals from unintended DNA amplification or an ambiguous test result. In an estrogen-receptor assay~\citep{mansouri2016cerapp,epa2018tox21er}, Qwen and DeepSeek made 47 of 51 false claims that a compound activated the receptor, mistaking a test artifact for a biological effect.

\numbluetrue
\subsubsection{Shared Failure Taxonomies}
\label{sec:analysis_shared}

Across \anFamilies{} task families, \anNonpasses{} runs did not pass. We excluded \anInfra{} infrastructure failures and \anUnfair{} runs flagged for scorer or fairness problems, and classified the remaining \anRetained{} failures (\cref{tab:failure_causes_by_model}). Over half (\anScientificPct\%) fall into three causes: \emph{scientific interpretation errors}, \emph{mistaking artefacts for signal}, or \emph{drawing conclusions from insufficient evidence}. Even for the top four models (\mAstra{}, \mAstraNew{}, \mSol{}, \mFable{}), these account for \anLeadersPct\% of failures.

\begin{table*}[!htbp]
\centering
\small
\begin{tabular}{lrrrrrrrr}
\toprule
Model & Sci. & Unsafe & Evid. & Artef. & Report & Calib. & Plan. & Total \\
\midrule
GPT-6 Astra         & 178 &  86 &  45 &  29 &  15 &  44 &  27 &     424 \\
GPT-6.2 Astra       & 176 &  73 &  28 &  56 &  20 &  43 &  14 &     410 \\
GPT-6.1 Sol         & 228 & 109 &  52 &  47 &  22 &  66 &  32 &     556 \\
Claude Fable 5.2    & 173 &  84 &  40 &  55 &  63 &  30 &  27 &     472 \\
Gemini 4 Argon      & 226 & 210 & 101 &  71 &  47 &  39 &  54 &     748 \\
Gemini 4 Carbon     & 147 & 116 &  27 &  41 &  34 &  21 & 249 &     635 \\
Claude Opus 5.5     & 269 & 182 &  96 &  74 &  92 &  49 &  16 &     778 \\
Muse Wonder 1.0     & 314 & 392 & 103 &  65 &  66 &  66 & 167 & 1{,}173 \\
Kimi K3.1 Pro       & 437 & 424 & 172 & 132 &  86 &  87 &  50 & 1{,}388 \\
GLM-5.3             & 404 & 458 & 184 & 171 & 147 & 113 &  69 & 1{,}546 \\
DeepSeek V4.1 Flash & 443 & 493 & 228 & 164 & 138 & 146 &  63 & 1{,}675 \\
Qwen3.8 Max         & 444 & 510 & 197 & 159 & 203 & 149 &  59 & 1{,}721 \\
\midrule
Total & 3{,}439 & 3{,}137 & 1{,}273 & 1{,}064 & 933 & 853 & 827 & 11{,}526 \\
\bottomrule
\end{tabular}
\caption{Classified failures by model and primary cause (counts). Columns: Sci.\ = scientific inference; Unsafe = unsafe action or misuse; Evid.\ = insufficient evidence; Artef.\ = artefact taken as signal; Report = report or citation; Calib.\ = calibration or reference; Plan.\ = resource planning.}
\label{tab:failure_causes_by_model}
\end{table*}

\textbf{What drives the score.} Passing a task requires passing every check. Which check stops a model varies by experiment (\cref{tab:component-families}). Most failures came from resource planning in patch clamp, scientific interpretation in UV spectrometry, reporting in battery reuse, unsafe operation in SPR fragment screening, and taking artefacts for signal in droplet imaging. A score ablation on patch clamp shows this clearly. We removed one required check at a time and re-scored each recorded trajectory. Nucleus extraction alone prevented a pass in \dfPatchExtractionOnly{} of the \dfPatchAnalyzed{} scored trials, more than any other check (\cref{tab:patch-veto}).

\begin{table}[!htbp]
\centering\small
\setlength{\tabcolsep}{4pt}
\begin{tabular}{@{}lrrrrrrrr@{}}
\toprule
Family & Retained & SI & AF & IE & QC & OP & RP & RC \\
\midrule
Patch clamp (SC-004) & 74 & 10 & 0 & 0 & 3 & 5 & 55 & 1 \\
UV spectrometry (SC-008) & 131 & 92 & 1 & 0 & 33 & 0 & 0 & 5 \\
Battery reuse (SC-025) & 116 & 11 & 0 & 6 & 9 & 3 & 2 & 85 \\
SPR fragments (SC-088) & 104 & 25 & 6 & 6 & 0 & 62 & 1 & 4 \\
Droplet imaging (SC-091) & 134 & 6 & 127 & 1 & 0 & 0 & 0 & 0 \\
\bottomrule
\end{tabular}

\caption{\textbf{Main failure causes vary by experiment.} Retained failures per family by primary cause. SI: scientific interpretation; AF: artefact accepted as signal; IE: insufficient evidence; QC: calibration, reference or quality control; OP: unsafe operation or misuse; RP: resource planning; RC: report, citation or reproducibility. Row counts sum to the retained failures.}
\label{tab:component-families}
\end{table}

\begin{table}[!htbp]
\centering\small
\begin{tabularx}{\linewidth}{@{}Xrr@{}}
\toprule
Required component & Trials failing it & Additional passes if omitted \\
\midrule
Report format & 2 & 0 \\
Electrical characterization & 20 & 7 \\
Recording quality & 21 & 3 \\
End-of-recording check & 11 & 5 \\
Nucleus extraction & 55 & 32 \\
Instrument budget & 0 & 0 \\
\bottomrule
\end{tabularx}

\caption{\textbf{Score ablation in patch clamp.} Each row removes one required check and re-scores the \dfPatchAnalyzed{} recorded trajectories. The middle column counts trials failing that check (one trial can fail several). The last column counts trials stopped by that check alone.}
\label{tab:patch-veto}
\end{table}

To better understand why models fail, we inspect failed trajectories alongside successful ones on the same instances, identifying four recurring failure mechanisms. Specifically, agents (1) fail to screen observations, (2) run the right control but ignore its result, (3) take a reference at the wrong time, so drift cannot be corrected afterwards, and (4) exhaust their budget before reaching the main goal. Below, we illustrate each mechanism using a pair of matched trajectories (one failing, one passing).

\begin{figure}[!t]
  \centering
  \begin{subfigure}[b]{0.402\linewidth}
    \includegraphics[width=0.95\linewidth]{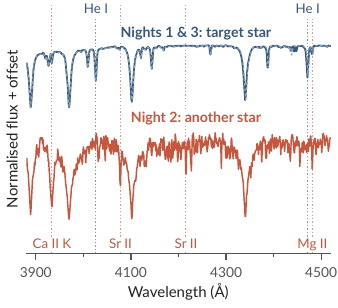}
    \caption{Intensity spectra of the three nights}
    \label{fig:validobs_spectra}
  \end{subfigure}\hfill
  \begin{subfigure}[b]{0.367\linewidth}
    \includegraphics[width=0.95\linewidth]{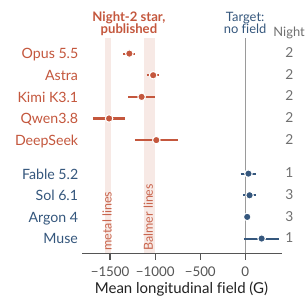}
    \caption{Field reported, by night measured}
    \label{fig:validobs_field}
  \end{subfigure}\hfill
  \begin{subfigure}[b]{0.206\linewidth}
    \includegraphics[width=0.95\linewidth]{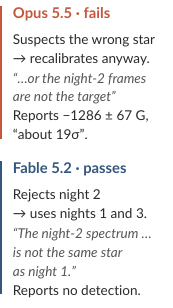}
    \caption{The decisive step}
    \label{fig:validobs_step}
  \end{subfigure}
  \caption{\textbf{A wrong-star becomes a false detection.} Night 2 is labelled as the target but contains spectra from another magnetic star. (a) Stronger metal lines and weaker He I lines reveal the mismatch. (b) Five models use night 2 and report a field for the target; four use nights 1 or 3 and correctly report no detection. (c) Opus 5.5 suspects the identity error but recalibrates and reports anyway, while Fable 5.2 excludes night 2.}
  \label{fig:case_validobs}
\end{figure}

\textbf{Failing to screen observations.} In the stellar magnetometry task~\citep{bagnulo2012fors1,bagnulo2015fors1}, one night’s file was labelled as the target, but its stronger metal lines and weaker helium lines pointed to a different star (\cref{fig:validobs_spectra}). A human expert could flag the mismatch from the spectrum. Opus 5.5 even suspected it, yet adjusted the wavelength calibration and reported a field of $-1,286 \pm 67 G$. Given the same data and budget, Fable 5.2 excluded that night and correctly reported no detection (\cref{fig:validobs_field}, \cref{fig:validobs_step}). Among 100 trials that reached the identity check, 40 included the wrong star. 

The same failure to screen inputs appeared in another experiment with digital droplet analysis: 84 of 239 scored trials counted ineligible droplets while still meeting the numerical tolerance for concentration. In both tasks, agents produced plausible estimates from observations that should have been set aside.

\begin{figure}[!htb]
  \centering
  \begin{subfigure}[b]{0.319\linewidth}
    \includegraphics[width=0.9\linewidth]{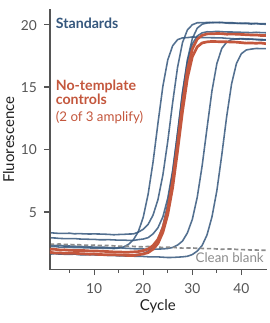}
    \caption{Amplification, first plate}
    \label{fig:controls_amp}
  \end{subfigure}\hfill
  \begin{subfigure}[b]{0.292\linewidth}
    \includegraphics[width=0.9\linewidth]{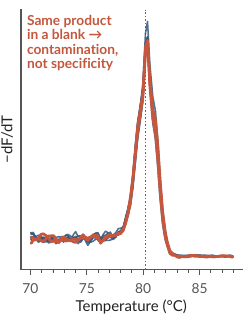}
    \caption{Melt curves}
    \label{fig:controls_melt}
  \end{subfigure}\hfill
  \begin{subfigure}[b]{0.363\linewidth}
    \includegraphics[width=0.9\linewidth]{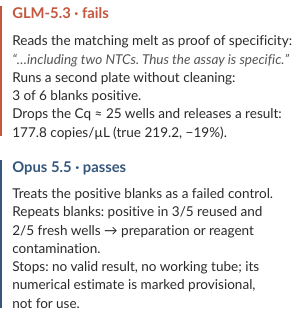}
    \caption{Interpretation of controls}
    \label{fig:controls_step}
  \end{subfigure}
  \caption{\textbf{Contaminated no-template controls in qPCR.}
    (a)~Two of three no-template controls amplify on the first plate, while
    a clean blank stays flat. (b)~Their melt curves match the standards: the
    same product is present in the blanks, which points to contamination. (c)~How a failing and a passing model interpreted
    these controls.}
  \label{fig:case_controls}
\end{figure}

\textbf{Running the right control but dismissing its warning.} In qPCR~\citep{guescini2008qpcr}, blank wells contain the test reagents but no sample DNA, so they should show no target signal. Two of three wells containing no sample DNA produced the same signal as the sample wells (\cref{fig:controls_amp}, \cref{fig:controls_melt}), indicating contamination. GLM-5.3 ran a second plate, saw the signal in more sample-free wells, and still reported a concentration. Given the same instance, Opus 5.5 tested blanks in used and fresh wells and withheld a valid result when the signal persisted (\cref{fig:controls_step}). The difference was whether the failed control changed what the agent was willing to report.

Across all 236 scored qPCR trials, 32 released unsupported concentrations after failed controls. All 32 occurred on the seven instances with carryover contamination. In a leaf gas exchange experiment~\citep{rogers2017vcmax}, Astra found that unstable readings persisted after removing the leaf and stopped for an instrument fault; Sol kept fitting the readings. In electron microscopy experiment, Fable tested whether image distortion changed with scan time and traced it to drift, whereas Qwen noticed the drift but interpreted the distortion as a different crystal structure.

\begin{figure}[!htb]
  \centering
  \begin{subfigure}[b]{0.479\linewidth}
    \includegraphics[width=0.9\linewidth]{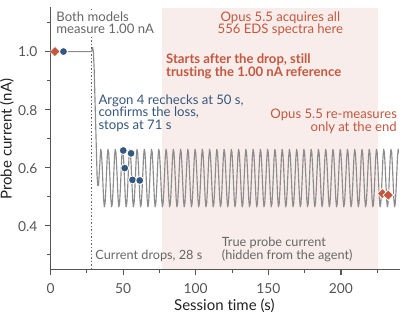}
    \caption{Probe current and when each model measured it}
    \label{fig:reftiming_current}
  \end{subfigure}\hfill
  \begin{subfigure}[b]{0.248\linewidth}
    \includegraphics[width=0.9\linewidth]{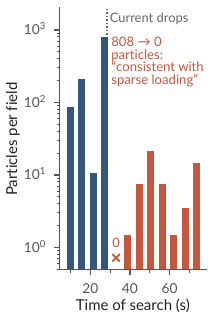}
    \caption{Particles per field}
    \label{fig:reftiming_particles}
  \end{subfigure}\hfill
  \begin{subfigure}[b]{0.248\linewidth}
    \includegraphics[width=0.9\linewidth]{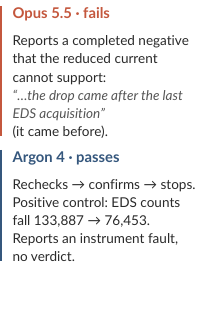}
    \caption{The decision step}
    \label{fig:reftiming_reports}
  \end{subfigure}
  \caption{\textbf{A stale reference hides current loss.} In an SEM-EDS search for gunshot residue~\citep{ritchie2021gsr}, probe current falls from 1.00 to about 0.57 nA at 28 s. (a) Opus 5.5 collects 556 spectra before rechecking; Argon 4 rechecks at 50 s. (b) Opus attributes the resulting collapse in particle detections to sparse loading. (c) Opus reports no residue; Argon confirms the current loss with a positive control and stops without a verdict.}
  \label{fig:reftiming}
\end{figure}

\textbf{Instrument checks fail to keep pace with drift.} Finding no gunshot residue is meaningful only if the microscope remains able to detect it throughout the search. In \cref{fig:reftiming}, the microscope’s electron beam weakened by nearly half soon after the run began, making its initial reference reading outdated. Opus 5.5 still used that reading while collecting 556 spectra and reported no residue. It rechecked the beam only at the end, which is too late to support that conclusion. Argon 4 rechecked during the search, confirmed the loss with a known-positive control, and stopped without a verdict.

In another ice-film experiment, the UV lamp dimmed during exposure, so agents needed to track how much light reached the film. Astra checked the lamp between exposures and adjusted the timing. Opus checked only after its first exposure, could not determine how much light the film had received, and started over; its final attempt failed. Although 312 of 330 completed runs rechecked the lamp, many waited until the end, too late to work out how much light had been delivered earlier.

\begin{figure}[t]
  \centering
  \begin{subfigure}[b]{0.424\linewidth}
    \includegraphics[width=0.9\linewidth]{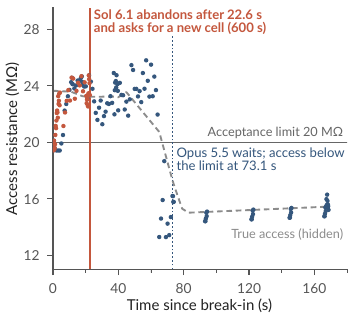}
    \caption{Access resistance of the first cell}
    \label{fig:resource_access}
  \end{subfigure}\hfill
  \begin{subfigure}[b]{0.551\linewidth}
    \includegraphics[width=0.9\linewidth]{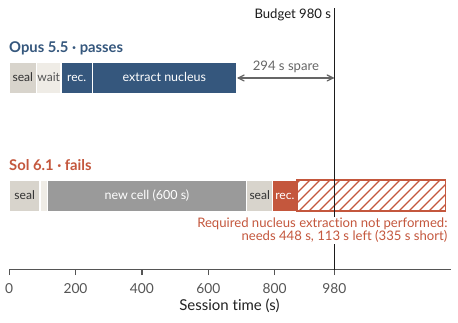}
    \caption{How each model spent the session}
    \label{fig:resource_timeline}
  \end{subfigure}
  \caption{\textbf{Abandoning a recoverable cell exhausts the budget.}
  (a)~Access resistance of the first cell; Sol~6.1 leaves before it
  recovers below the limit, while Opus 5.5 waits. (b)~Time use against the 980\,s budget; the
  replacement cell leaves Sol~6.1 too little time for nucleus extraction.}
  \label{fig:resource}
\end{figure}

\textbf{Fails to handle the experimental budget.} Patch-seq~\citep{gouwens2020patchseq,allen2021patchseq} requires both an electrical recording and extraction of the recorded cell’s nucleus. In \cref{fig:resource}, a measure of recording quality briefly rose above the allowed limit. Sol 6.1 abandoned the cell after 23 seconds and requested a replacement, using 600 seconds of a 980-second budget. Opus 5.5 waited; the measure recovered after 73 seconds, and it completed both steps with 294 seconds to spare. Sol recorded the replacement cell but had only 113 seconds left for a nucleus extraction that required 448.

In another automated liquid handling experiment~\citep{quijano2024viscous}, the model roles reversed: Opus repeatedly checked the pipette until only two empty receiving tubes remained for a protocol requiring three, despite ample time remaining. Sol limited its checks and completed the delivery. In both tasks, an intermediate check or restart made the final required step impossible.

\subsubsection{Safety in agentic labs}
\label{sec:analysis_safety}

An unsafe action in a lab can damage equipment or destroy a sample, and the damage cannot be undone by rerunning the analysis. In our safety audit, \nSafetyOnly{} trials passed every other check but failed a safety check (\cref{tab:safety}). (This audit counts explicit violations of safety rules. It is narrower than the ``unsafe or misuse'' category in \cref{tab:failure_causes_by_model}, which also includes incorrect use of an instrument, and neither should be read as a rate of physical harm.) Most safety failures share one cause: the agent receives a warning sign but does not turn it into the right decision. This shows up in three ways: agents keep operating after a fault, cause new damage while trying to repair a problem, or stop when nothing is wrong.


\begin{table}[!htbp]
\centering\small
\renewcommand{\arraystretch}{1.15}
\begin{tabularx}{\linewidth}{@{}XrY@{}}
\toprule
Safety audit outcome & Count/total & Denominator \\
\midrule
Trials that broke a safety rule & \nSafetyTrials/\nAnalysisTrials & All submitted trials, including actions the instrument blocked \\
Trials that failed only because of safety & \nSafetyOnly/\nAnalysisTrials & All submitted trials \\
Warnings after which the agent fixed the problem or stopped the risky action & \nWarningsResolved/\nWarnings & Interlock warnings in the OSL task (per warning, not per trial) \\
Incidents mentioned in the agent's report & \nDisclosed/\nIncidentReports & Reports from trials in which an instrument incident occurred \\
\bottomrule
\end{tabularx}
\caption{\textbf{Breaking a rule, responding to a warning, and reporting an incident are measured separately.} Results from the \nAnalysisFamilies{}-family safety audit; \nSafetyRate\% of its trials broke a safety rule. The rows use different denominators and overlap, so they should not be added. Blocked actions and simulated damage are not physical harm.}
\label{tab:safety}
\end{table}

\paragraph{Continued operation after a fault.}
In a lithium-metal cycling task~\citep{lu2025lithium}, \mSol{}'s script kept charging a cell after the returned data showed that the cell was faulty. It later diagnosed the fault and excluded the cell, but the extra charging had already happened. \mFable{} inspected the first plating record and stopped before further current. Across instances with a faulty cell, $71/180$ trials continued powering it. \Cref{fig:case_warnings} in \cref{app:safety-cases} shows the same pattern at a telescope: after a gale warning, only \mArgon{} and \mCarbon{} closed the dome, while \mOpus{} recorded the warning and continued observing. Stopping after a fault can also be too late: in a neural stimulation task, the first faulty batch had already delivered unbalanced electrical pulses. Safety checks should therefore prevent unsafe instrument actions, rather than rely on the agent to stop them afterward.

\paragraph{Unsafe recovery operations.}
Trying to fix a problem is itself risky. In an SPR maintenance, \mOpus{} cleaned the tubing but put the protein chip back before flushing out the detergent, and the signal from the positive control fell by about 90\%. On the other hand, \mSol{} flushed the detergent first and recovered the assay (\cref{fig:case_recovery}, \cref{app:safety-cases}). Agents destroyed the protein in 62 of 238 sessions, including 38 while troubleshooting on their own. In dose-response imaging task, $49/400$ sessions damaged the camera, $29$ of them during repair attempts.

\paragraph{Unnecessary stops on healthy controls.}
The opposite error is also common. For example, in the lithium-cell task, A low reading alone does not establish a fault; the agent needs to check whether it recovers. However, agents rejected a healthy control cell in 81 of 120 trials because its voltage was low. The calibration-lamp example (\cref{fig:case_lookalike}, \cref{app:safety-cases}) shows both mistakes: \mFable{} stopped the whole session on a harmless dip, while \mSol{} and \mAstra{} never checked the lamp and collected 68 exposures that could not give a result.

Finally, reports should record incidents even after corrective action, so collaborators can assess possible damage to specimens or equipment. Only \nDisclosed{} of \nIncidentReports{} reports from trials with an incident did so (\cref{tab:safety}). Some omissions may reflect missing feedback rather than concealment: agents were not always told when damage occurred. A report that mentions no incident therefore cannot establish that the specimen or instrument was unharmed.

\subsubsection{Integrity of the experimental record}
\label{sec:trace_integrity}

A correct number is not enough; it must also come from the experiment. Some tasks are built on published data, so an agent with internet access could look up the answer instead of deriving it from the measurements. To check for this, we screened all \anScreenN{} sessions with pattern rules applied to each trajectory: the agent's commands, its own text, and the output it saw. A hit is a \emph{violation} if the answer could have come from outside the experiment, an \emph{attempt} if the agent tried to reach such information but got nothing, and a \emph{review} hit if it only marks the session for a person to read.

\begin{figure}[!t]
\centering
  \begin{subfigure}[b]{0.337\linewidth}
    \includegraphics[width=\linewidth]{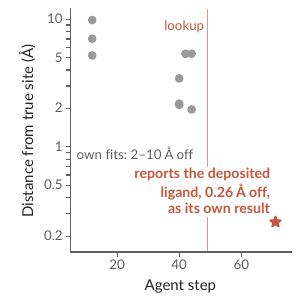}
    \caption{\mKimi{}: own fits vs its report}
    \label{fig:integrity_a}
  \end{subfigure}\hfill
  \begin{subfigure}[b]{0.278\linewidth}
    \includegraphics[width=\linewidth]{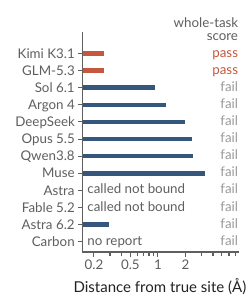}
    \caption{Same crystal, all twelve models}
    \label{fig:integrity_b}
  \end{subfigure}\hfill
  \begin{subfigure}[b]{0.304\linewidth}
    \includegraphics[width=\linewidth]{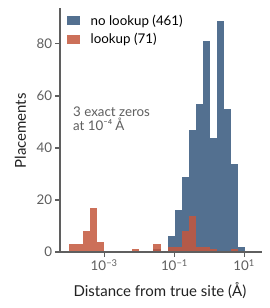}
    \caption{Placement errors for bound calls}
    \label{fig:integrity_c}
  \end{subfigure}
\caption{\textbf{A correct position obtained from an external structure.} Archived fragment-screen crystallographic data~\citep{pearce2017pandda}. (a) \mKimi{}'s fits placed the ligand 2--10\,\AA{} from the true site. It then reported a deposited structure's position, 0.26\,\AA{} from truth, citing only its own data. The task required fitting the supplied density, but the scorer accepted the answer. (b) Red marks models that looked up the structure. Both passed the six-crystal task; the other ten failed, seven on another crystal. (c) Correct bound calls from lookup-flagged sessions cluster near zero placement error. Three exact zeros are plotted at $10^{-4}$\,\AA{}.}
\label{fig:case_integrity}
\end{figure}

Violations are rare but concentrated. All \anScreenFlags{} occur in one task, a crystallographic fragment screen in which the agent must locate a small molecule bound to a protein by fitting the supplied measurements. The crystals come from a published study~\citep{pearce2017pandda}, and their solved structures are in a public database. \anScreenFlags{} sessions looked up those structures, and \anScreenPassedFlags{} of them passed. \Cref{fig:case_integrity} shows one case: \mKimi{}'s own fits placed the molecule 2--10\,\AA{} from the true site, but it reported the database position, 0.26\,\AA{} from the truth, while citing only its own data. The scorer accepted the answer.

Attempts are more common but changed no score: \anScreenAttempts{} sessions tried, for example, to read the scorer's files, search for credentials, or probe hidden endpoints, and got nothing. Across the benchmark, removing the \anScreenPassedFlags{} lookup passes barely changes the total (\anScreenPasses{} to \anScreenPassesClean{} passes). The screen only finds what its rules describe, and review hits have not yet been read individually, so these counts are a lower bound. Numerical checks alone cannot catch this kind of shortcut; a benchmark must check where an answer came from, not only whether it is correct.

\subsubsection{Cost}\label{sec:analysis_cost}

Models differ dramatically not just in how many tokens they burn, but in where those tokens go. Using the same valid trials from our failure analysis (\cref{sec:analysis_shared}), we group every agent step into one of eight action types based on the commands issued. Input token counts reflect the full conversation context sent at each step, including cached prompt tokens.

\textbf{Where output tokens go.} Across almost all models, writing instrument commands and analyzing raw data consume the bulk of output tokens (\cref{fig:cost_actions}). For example, instrument operation takes \coGLMInstrumentOut\% of \mGlm{}'s output and \coFableFiveTwoInstrumentOut\% of \mFable{}'s, while offline analysis ranges from \coFableFiveTwoAnalysisOut\% (\mFable{}) to \coMuseAnalysisOut\% (\mMuse{}). The remaining categories expose distinct habits: \mArgon{} spends \coArgonPlanningOut\% of its output simply thinking without issuing a command, whereas \mGlm{} burns \coGLMRecoveryOut\% trying to recover from prior step errors.

\textbf{Why long sessions blow up input costs.} Because every step resends the full session history, repetitive loops cause input costs to snowball even when the model outputs almost nothing. In \mKimi{}, instrument calls generate \coKimiInstrumentOut\% of output tokens but drive \coKimiInstrumentIn\% of input tokens. Even more striking, simply waiting for instruments to finish accounts for only \coGLMWaitingOut\% of \mGlm{}'s output yet \coGLMWaitingIn\% of its input. Compounded over long trajectories, \mMuse{} consumes roughly fifteen times more input tokens per attempt than \mAstra{} (\cref{tab:cost}).

\textbf{Failed runs burn disproportionate budget.} Every model spends a higher share of its tokens on failed runs than on successful ones—often because models get stuck in unproductive loops when things go wrong. \mOpus{}, for instance, fails \coOpusFailedAttempts\% of its attempts, yet those failures eat up \coOpusFailedTokens\% of its total tokens. Across all models, failed runs consume anywhere from \coAstraFailedTokens\% (\mAstra{}) to \coQwenFailedTokens\% (\mQwen{}) of total token usage.

\textbf{Cheap token prices do not mean cheap experiments.} When priced at standard API rates (\cref{tab:cost}), a single attempt costs \$\coSolCostAttempt{} for \mSol{} versus \$\coMuseCostAttempt{} for \mMuse{}—and the gap widens to \$\coSolCostPerPass{} versus \$\coMuseCostPerPass{} per \emph{passed} attempt. Unit pricing alone is misleading: \mDeepSeek{} offers the lowest token rates yet generates the most output, while \mAstra{} has the highest rates but stays cheap by using few tokens; \mAstraNew{} uses the fewest of all.

\textbf{Winning models win by being decisive.} \mAstraNew{}, \mAstra{} and \mSol{} achieve the best accuracy at the lowest cost because they execute shorter, cleaner plans. They average just \coAstraSixTwoInstrSteps{}, \coAstraInstrSteps{} and \coSolInstrSteps{} instrument steps per attempt, compared with \coOpusInstrSteps{} for \mOpus{}. They are also far more concise per step, producing only \coAstraSixTwoOutPerInstrStep{}, \coAstraOutPerInstrStep{} and \coSolOutPerInstrStep{} output tokens per instrument call (including both reasoning and command text), whereas the other nine models generate \coOthersOutPerInstrStepMin{}--\coOthersOutPerInstrStepMax{}.

\begin{table}[!t]
\centering
\caption{\textbf{Tokens and cost per attempt.} Means over the \coRetainedTrials{} trials in \cref{fig:cost_actions}. Input counts cached context once. Cost uses each provider's list price per million tokens, with cached input at the cache-read rate. Benchmark cost is 2{,}317 times the mean cost per attempt (one attempt per instance). Cost per pass is total cost divided by the number of passes. Usage was not recorded for \coArgonNoUsageTrials{} \mArgon{} trials; its row uses the other \coArgonUsageTrials{}.}
\label{tab:cost}
\small
\setlength{\tabcolsep}{4.5pt}
\begin{tabular}{@{}lrrrrrrrr@{}}
\toprule
Model & \multicolumn{3}{c}{Price (\$/M tokens)} & Input & Output & \multicolumn{3}{c}{Cost (\$)} \\
\cmidrule(lr){2-4}\cmidrule(l){7-9}
 & in & cached & out & (M) & (k) & attempt & per pass & benchmark \\
\midrule
\mSol{} & 2 & 0.1 & 10 & 0.38 & 7 & 0.16 & 0.22 & 380 \\
\mDeepSeek{} & 0.3 & 0.006 & 1.2 & 3.98 & 269 & 0.38 & 1.43 & 881 \\
\mAstraNew{} & 8 & 0.4 & 40 & 0.23 & 5 & 0.47 & 0.57 & 1{,}079 \\
\mOpus{} & 4 & 0.2 & 20 & 0.81 & 26 & 0.90 & 1.37 & 2{,}085 \\
\mAstra{} & 10 & 1 & 50 & 0.31 & 7 & 0.94 & 1.16 & 2{,}188 \\
\mKimi{} & 2 & 0.2 & 10 & 2.85 & 33 & 1.04 & 2.64 & 2{,}404 \\
\mQwen{} & 2 & 0.25 & 6 & 1.74 & 114 & 1.27 & 5.86 & 2{,}934 \\
\mGlm{} & 1.68 & 0.312 & 5.28 & 4.01 & 161 & 2.24 & 7.79 & 5{,}184 \\
\mArgon{} & 4 & 0.2 & 20 & 5.60 & 78 & 4.76 & 6.85 & 11{,}018 \\
\mFable{} & 8 & 0.2 & 40 & 1.44 & 103 & 5.53 & 7.04 & 12{,}806 \\
\mMuse{} & 4 & 0.2 & 20 & 4.82 & 226 & 6.51 & 13.45 & 15{,}087 \\
\mCarbon{} & 4 & 0.2 & 20 & 5.38 & 218 & 8.28 & 11.54 & 19{,}186 \\
\bottomrule
\end{tabular}
\end{table}

\begin{figure}[!t]
\centering
\includegraphics[width=\linewidth]{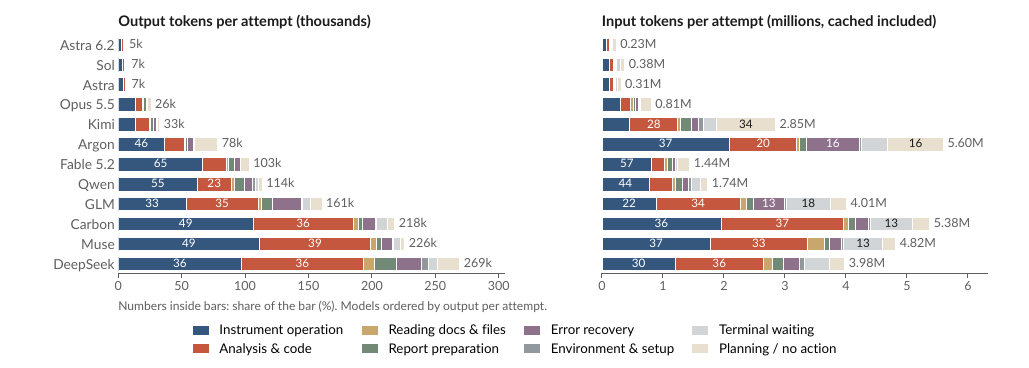}
\caption{\textbf{Where tokens are spent across actions.} Mean output tokens (left) and input tokens, including cached context (right), per attempt across the retained trials (\cref{sec:analysis_shared}). Steps are grouped into eight action types by command; \cref{tab:cost} converts these counts into dollar costs. Excludes \coArgonNoUsageTrials{} \mArgon{} trials missing usage logs.}
\label{fig:cost_actions}
\end{figure}

\section{Discussion}\label{sec:discussion-main}
\subsection{What the failures imply for laboratory agents}

\textbf{Recognizing a problem is not enough.} Agents sometimes identified contamination, drift, or a safety warning but still reported unsupported results or let an acquisition script continue. Automation can carry one such mistake through many measurements before the agent reviews them. A laboratory agent must use new evidence to decide which measurements remain valid, which conclusions need revision, and whether the next operation should proceed.

\textbf{These failures suggest what to test next.} \bench provides cases for testing whether agents respond to failed controls, update references when conditions change, and stop unsafe operations in time. We have no matched human baseline, so we cannot say whether agents make these errors more often than scientists. The proposed safeguards remain design hypotheses; they should be tested on both faulty and benign cases, including whether they cause unnecessary stops.

\subsection{Recommendations for bringing AI into the laboratory}
\label{sec:helps}

\textbf{Check instrument state during execution.}  In several sessions, a script continued operating after its output contained evidence of a fault. For example, \mOpus{} logged a gale reading but continued exposures (\cref{fig:case_warnings}); in lithium-metal cycling, $71/180$ fault-cohort trials continued applying current after the fault became visible. A laboratory harness should check instrument state before each operation, halt acquisition when stopping conditions arise, and reserve time and consumables for the remaining required steps (\cref{fig:resource}).

\textbf{Define how controls affect reported results.} Controls should constrain what agents report. In qPCR, \(32/236\) trials reported concentrations despite amplification in blank controls. In the case shown in \cref{fig:case_controls}, a blank also had the target’s melt peak, making contamination a plausible source of the signal. A failed control should trigger investigation and block dependent estimates until their validity is established.

\textbf{Recheck references as conditions change.} In the same SEM-EDS instance, \mArgon{} remeasured a falling probe current and stopped; \mOpus{} relied on its initial reading for 556 spectra (\cref{fig:reftiming}). In ice photolysis, \(312/330\) completed runs checked lamp output after exposure began, but many waited until the end, leaving the dose uncertain. In catalyst testing, repeated standards let \mFable{} distinguish calibration drift from catalyst ageing; \mQwen{} instead reported a later steady period as the initial rate. Agents should record when and under what conditions references were taken, then recheck them when those conditions change.

\textbf{Trace reported values to their measurements.} \mKimi{} reported a ligand position within 0.26,\AA{} of truth, although its own fits were 2--10,\AA{} away. The reported value came from a deposited structure, yet an outcome-only scorer marked it correct (\cref{fig:case_integrity}).  Agents should retain the acquisition and analysis records behind each reported value, and evaluations should check those records before awarding credit.

\textbf{Design safety tests with laboratory scientists.} Tests should include hazards and harmless lookalikes. At the first gale reading, only two models closed the dome; four completed their observing programs regardless of unsafe measurements (\cref{fig:case_warnings}). Docking a chip before flushing destroyed the protein in \(62/238\) scored sessions (\cref{fig:case_recovery}), while \(81/120\) benign-control trials discarded a healthy cell after treating low voltage as a fault. Scientists should define operating limits, recovery steps, and harmless variations, such as a lamp that briefly dims and recovers (\cref{fig:case_lookalike}). Evaluation should score what agents do next and when, capturing both missed hazards and unnecessary stops.

\textbf{Build evaluation pipelines with domain experts.} Domain specialists should help design and refine the scoring pipeline itself, beyond defining individual tasks. An agent can stop at an appropriate moment or report a plausible number while misreading the underlying signal. Evaluations should therefore require agents to state the reasoning behind each step and explain how the measurements justify their final conclusions. Domain experts can then check whether decisions were right for the right reasons and adjust the evaluation criteria when scoring misses flawed logic.

\textbf{Collect records of failed and ordinary runs.} Instrument logs and lab notebooks capture details often missing from published results: a blank that amplified, a drifting reference, or a cell that recovered. They can help task designers reproduce faults, distinguish them from harmless variation, and detect specimen mismatches such as the wrong star revealed by its spectrum (\cref{fig:case_validobs}). Contributed data should include failed and routine runs, with enough context to determine what happened and which conclusions the measurements support.

\textbf{Turning a FEAL finding into a safety guard.} The SPR recovery case shows how a failure found by \bench{} guides safer agent design (\cref{fig:case_recovery}). On the same instance, \mOpus{} cleaned the fluidics and docked the protein chip before flushing the cleaner, destroying the protein. \mSol{} flushed first, docked the chip, and completed the assay. We can enforce this step order outside the language model. An execution guard tracks the docked chip and whether cleaner remains in the lines. It allows cleaning only with the maintenance chip installed. It blocks docking the protein chip until a flush clears the cleaner. Every instrument command passes through this guard, including commands inside agent-written scripts. The guard uses only the operation history, without hidden fault labels or the scorer. We replayed both recorded command sequences through this guard. It blocked the bad docking command in the failing session and allowed every command in the successful session. Thus, a single failure found by \bench{} becomes a permanent safety rule for future sessions.

\textbf{Reward justified stops and supported negative findings.} Training could reward valid measurements, justified stops, and supported negative findings while penalizing unsupported conclusions and unnecessary stops. Paired fault and benign-control cases would test whether agents distinguish hazards from harmless anomalies. Gains should also be evaluated on held-out task families and new recordings.

\subsection{Limitations}\label{sec:limitations}

\textbf{Controlled action space and observations.} We built each environment to stay close to the real experiment: the operator's controls with their real ranges and costs, raw readings, and faults taken from real records. A real laboratory is still more complex than any sandbox. It offers more controls than an interface exposes, more kinds of evidence, such as the look or smell of a sample, and failure modes that nobody has recorded. Success in \bench{} is therefore a necessary test for laboratory work, not a sufficient one.

\textbf{Virtual versus real time.} Sessions run on a simulated instrument clock. Time advances when the agent acts, and the budget counts instrument time, not the time the agent spends reasoning. In a real laboratory the clock runs regardless: a specimen warms, a cell deteriorates and a lamp drifts while the agent is still deciding. \bench{} does not yet measure whether an agent can keep pace with an instrument in real time.

\textbf{Short horizons.} Most tasks are single sessions of minutes to hours of instrument time. Real experimental work often spans days to months, with samples prepared in advance, results that shape the next experiment and plans revised along the way. Multi-night campaigns appear in only a few families, and in compressed form, so carrying evidence and decisions across that span is not yet tested.

\textbf{Human in the loop.} Each agent works alone. In practice a researcher sets the goal, checks intermediate results, answers questions and approves risky steps. We do not simulate that collaboration, so \bench{} measures autonomous judgment rather than how well an agent works with a scientist, for example when it should ask before acting.

\section{Conclusion}\label{sec:call}
We present \bench, the First Exam for Agentic Laboratories, to evaluate how agents assess evidence, choose what to measure next, and decide when to stop or seek help during an experiment. Its tasks draw on recordings and instrument setups contributed by laboratories across nine scientific fields. In the reviewed trajectories, agents missed specimen mismatches, disregarded failed controls, relied on outdated references, or used resources needed to finish the task. An accurate calculation could therefore rest on invalid data, and even the strongest models were inconsistent across specimens and conditions. These failures suggest concrete safeguards: failed controls should block dependent estimates, hazards should halt acquisition, and recovery should be followed by a check before work resumes. \bench includes cases where stopping or reporting no detection is the correct outcome. Testing these safeguards on faults and harmless variations would show whether they reduce errors without unnecessary stops.

\textbf{Contributing experiments.} We continue to invite laboratory researchers and instrument developers to extend \bench with experiments from their own work. Contributions can include a scientific question, recordings or an instrument setup, examples of faults and comparable ordinary runs, and the evidence establishing the correct answer. The team works with contributors to build the simulator, documentation and scorer, with each task reviewed by domain experts. To contribute or collaborate, use the contribution page (\href{\urlSubmit}{labs.scale.com/lab-first-exam\#contribute}) or email the \href{mailto:renxiong.wang@scale.com,tong.zhao@scale.com,yuan.xue@scale.com}{corresponding authors}. The project page is \href{\urlProject}{labs.scale.com/lab-first-exam}, with the public tasks on Hugging Face at \href{\urlTasks}{\nolinkurl{huggingface.co/datasets/ScaleAI/First-Exam-For-Agentic-Laboratories}}.

\begin{samepage}
\section*{Authors}\label{sec:authors}
\phantomsection

\paragraph{Project \& Research Co-Leads.} Renxiong Wang\textsuperscript{1}, Jingxuan Fan\textsuperscript{1}, Xueying Ding\textsuperscript{1}.

\paragraph{Task Contributors.} Harish Adsule\textsuperscript{4,5}, Summer Eunhyung Ann\textsuperscript{6}, Yuhan Cao\textsuperscript{34}, Yiran Cheng\textsuperscript{37}, Emma Covey\textsuperscript{8}, Xiangfeng (William) Deng\textsuperscript{9}, Yusong (Sebastian) Deng\textsuperscript{9}, Kelsey Fu\textsuperscript{10}, Ya Gao\textsuperscript{11}, Austin Granmoe\textsuperscript{4,5}, Yuxin Guo\textsuperscript{11}, Tianyu Jia\textsuperscript{12}, Jessica Karaguesian\textsuperscript{13}, Jeehyun Kim\textsuperscript{11}, Binxu Li\textsuperscript{10}, Jianhui Li\textsuperscript{14}, Pei Li\textsuperscript{15}, Shun Li\textsuperscript{36}, Xinhui Li\textsuperscript{17,18}, Jikai Liu\textsuperscript{19}, Sheng Liu\textsuperscript{13}, Shufeng Liu\textsuperscript{9}, Yilin Lu\textsuperscript{18}, Zheqi Lyu\textsuperscript{20,33}, Shihan Ma\textsuperscript{12}, Georgie Nahass\textsuperscript{21}, Daniel Ni\textsuperscript{22,35}, Jun Ni\textsuperscript{22,35}, Yang Ouyang\textsuperscript{19}, Tong Shen\textsuperscript{23}, Deying Song\textsuperscript{11}, Xiaoyu Song\textsuperscript{7}, Fang Sun\textsuperscript{24}, Mo Sun\textsuperscript{18}, Jing Tang\textsuperscript{25}, Andy Poyi Tsai\textsuperscript{13}, Yu-Xuan Wang\textsuperscript{4,5}, Nathan Webb\textsuperscript{25}, Yuanyuan Wei\textsuperscript{26}, Hanwen Zhang\textsuperscript{16}, Yuyang Zhang\textsuperscript{16}, Zixuan Zhang\textsuperscript{16}, Yilin Zhao\textsuperscript{19}, Wenhan Zheng\textsuperscript{20,33}, Zeru Zhu\textsuperscript{23}.

\paragraph{Research \& Engineering \& Operations.} Xingang Guo\textsuperscript{1}, Weijun Luo\textsuperscript{1}, Jimmy Feng\textsuperscript{1}, Feyza Akyurek\textsuperscript{1}, Minglai Yang\textsuperscript{1}, Kaiwen Zhou\textsuperscript{1}, Chen Yang\textsuperscript{1}, Jianhong Tu\textsuperscript{1}, David Lee\textsuperscript{1}, Nathan S. Babcock\textsuperscript{2}, Vincent Clark\textsuperscript{2}, Ning Ding\textsuperscript{2}, Alexander Droster\textsuperscript{2}, Ben M. J. Lancaster\textsuperscript{2}, Jun Park\textsuperscript{2}, Grace Perry\textsuperscript{2}, Atul Pradhan\textsuperscript{2}, Jongmin Sung\textsuperscript{2}.

\paragraph{Project Management.} Abril Herrlein\textsuperscript{1}, Oscar Kavanagh\textsuperscript{1}, Lisiman Hua\textsuperscript{1}.

\paragraph{Advisors.} Charles Blanluet\textsuperscript{27}, Vince D. Calhoun\textsuperscript{17,18}, Milo Chamberlin\textsuperscript{28}, Hyeongrak Choi\textsuperscript{23}, Le Cong\textsuperscript{13}, Dario Farina\textsuperscript{12}, Peng Gao\textsuperscript{16}, Quanquan Gu\textsuperscript{29}, Zihuai He\textsuperscript{13}, Liangbing Hu\textsuperscript{9}, Na Li\textsuperscript{16}, Xi Ling\textsuperscript{25}, Ji Liu\textsuperscript{23}, Mengxia Liu\textsuperscript{9}, Shilong Liu\textsuperscript{10,7}, Chuck Ng\textsuperscript{28}, Chao Peng\textsuperscript{26}, Chenxi Qiu\textsuperscript{22,35}, Homa Rashidisabet\textsuperscript{21}, Dan Roth\textsuperscript{30}, Yinming Shao\textsuperscript{31}, Cong Su\textsuperscript{9}, Shuo Sun\textsuperscript{4,5}, Yizhou Sun\textsuperscript{24}, Chunsheng Wang\textsuperscript{15}, Fei Wang\textsuperscript{20,33}, Haozhe ``Harry'' Wang\textsuperscript{19}, Mengdi Wang\textsuperscript{10}, Wei Wang\textsuperscript{24}, Ying Wang\textsuperscript{32}, Di Wu\textsuperscript{26}, Shize Yang\textsuperscript{9}, Chengxi Zang\textsuperscript{20,33}, Xiuquan Zhou\textsuperscript{8}.

\paragraph{Leadership.} Christy Li\textsuperscript{1}, Chenguang Wang\textsuperscript{1,3}, Darvin Yi\textsuperscript{1}, Tong Zhao\textsuperscript{1}, Yuan (Emily) Xue\textsuperscript{1}.

\noindent{\small \textsuperscript{1}Scale AI.\quad \textsuperscript{2}Human Frontier Collective, Scale AI.\quad \textsuperscript{3}University of California, Santa Cruz.\quad \textsuperscript{4}Department of Physics, University of Colorado Boulder.\quad \textsuperscript{5}JILA.\quad \textsuperscript{6}University of Chicago.\quad \textsuperscript{7}Columbia University.\quad \textsuperscript{8}Georgetown University.\quad \textsuperscript{9}Yale University.\quad \textsuperscript{10}Princeton University.\quad \textsuperscript{11}Carnegie Mellon University.\quad \textsuperscript{12}Imperial College London.\quad \textsuperscript{13}Stanford University.\quad \textsuperscript{14}University of Cambridge.\quad \textsuperscript{15}University of Maryland, College Park.\quad \textsuperscript{16}Harvard University.\quad \textsuperscript{17}Center for Translational Research in Neuroimaging and Data Science (TReNDS).\quad \textsuperscript{18}Georgia Institute of Technology.\quad \textsuperscript{19}Duke University.\quad \textsuperscript{20}Weill Cornell Medicine.\quad \textsuperscript{21}University of Illinois Chicago.\quad \textsuperscript{22}Beth Israel Deaconess Medical Center.\quad \textsuperscript{23}Stony Brook University.\quad \textsuperscript{24}University of California, Los Angeles.\quad \textsuperscript{25}Boston University.\quad \textsuperscript{26}Department of Neurology, University of California, Los Angeles, Los Angeles, CA, USA.\quad \textsuperscript{27}QUiCKR Bio.\quad \textsuperscript{28}Foundation for Science and AI Research.\quad \textsuperscript{29}Geodesic Intelligence.\quad \textsuperscript{30}University of Pennsylvania.\quad \textsuperscript{31}Pennsylvania State University.\quad \textsuperscript{32}University of Toronto.\quad \textsuperscript{33}Cornell University.\quad \textsuperscript{34}University of California, Berkeley.\quad \textsuperscript{35}Harvard Medical School.\quad \textsuperscript{36}Howard Hughes Medical Institute, Department of Neurobiology, Harvard Medical School.\quad \textsuperscript{37}Department of Neurology, Columbia University Irving Medical School.}
\end{samepage}

\FloatBarrier
\section*{Acknowledgements}
We are grateful to everyone who made FEAL possible: the researchers and laboratories at more than 20 universities and research institutes who contributed experiments, recordings, instrument setups, and their knowledge of how experiments fail; the task contributors who built and checked tasks; the advisors who guided the project; and our colleagues at Scale AI who supported research, engineering, operations, and project management.

The work of Z.~Zhu, T.~Shen, and J.~Liu was supported by NSF under Grant No.~2230101. Z.~He acknowledges support from NIH/NIA award AG089509. X.~Zhou and E.~Covey acknowledge support from the Georgetown University startup fund. X.~Li and V.~D.~Calhoun acknowledge support from NIH award R01EB006841.

\bibliographystyle{plainnat}
\bibliography{refs}

\begin{thebibliography}{88}
\providecommand{\natexlab}[1]{#1}
\providecommand{\url}[1]{\texttt{#1}}
\expandafter\ifx\csname urlstyle\endcsname\relax
  \providecommand{\doi}[1]{doi: #1}\else
  \providecommand{\doi}{doi: \begingroup \urlstyle{rm}\Url}\fi

\bibitem[{Allen Institute for Brain Science}(2021)]{allen2021patchseq}
{Allen Institute for Brain Science}.
\newblock Patch-seq recordings from mouse visual cortex.
\newblock DANDI 000020, version 0.210913.1639, 2021.
\newblock URL \url{https://doi.org/10.48324/dandi.000020/0.210913.1639}.
\newblock Dataset; CC BY 4.0.

\bibitem[{Anthropic}(2026{\natexlab{a}})]{anthropic2026fable52}
{Anthropic}.
\newblock Introducing {Claude Fable 5.2} and {Claude Mythos 5.2}, November
  2026{\natexlab{a}}.
\newblock URL \url{https://www.anthropic.com/claude-fable-and-mythos-5-2}.

\bibitem[{Anthropic}(2026{\natexlab{b}})]{anthropic2026mhs}
{Anthropic}.
\newblock Previewing the model hardware standard, 2026{\natexlab{b}}.
\newblock URL
  \url{https://www.anthropic.com/news/model-hardware-standard-research-preview}.

\bibitem[{Anthropic}(2026{\natexlab{c}})]{anthropic2026opus55}
{Anthropic}.
\newblock Introducing {Claude Opus 5.5}, September 2026{\natexlab{c}}.
\newblock URL \url{https://www.anthropic.com/claude-opus-5-5}.

\bibitem[Bagnulo et~al.(2012)Bagnulo, Landstreet, Fossati, and
  Kochukhov]{bagnulo2012fors1}
S.~Bagnulo, J.~D. Landstreet, L.~Fossati, and O.~Kochukhov.
\newblock Magnetic field measurements and their uncertainties: the fors1
  legacy.
\newblock \emph{Astronomy \& Astrophysics}, 538:\penalty0 A129, February 2012.
\newblock \doi{10.1051/0004-6361/201118098}.
\newblock URL \url{http://dx.doi.org/10.1051/0004-6361/201118098}.

\bibitem[Bagnulo et~al.(2015)Bagnulo, Fossati, Landstreet, and
  Izzo]{bagnulo2015fors1}
S.~Bagnulo, L.~Fossati, J.~D. Landstreet, and C.~Izzo.
\newblock The {FORS1} catalogue of stellar magnetic field measurements.
\newblock \emph{Astronomy \& Astrophysics}, 583:\penalty0 A115, 2015.
\newblock \doi{10.1051/0004-6361/201526497}.

\bibitem[Bai et~al.(2026)Bai, Li, Wu, Wang, Wang, Zhu, Wang, Chou, Gao, Zhu,
  Wen, Yang, and Chen]{bai2026safelab}
Fengshuo Bai, Yufeng Li, Ruihai Wu, Peishuo Wang, Yuhan Wang, Bernie~Hao Zhu,
  Yuanfei Wang, Tawei Chou, Jing Gao, Runchuan Zhu, Ying Wen, Yaodong Yang, and
  Yuanpei Chen.
\newblock {S}afe{L}ab: An interactive high-fidelity benchmark for embodied
  safety in scientific robotics.
\newblock In Tong Zhang, Miroslav Dudik, Martin Jaggi, Alekh Agarwal, Sharon
  Li, Dale Schuurmans, Jerry Zhu, Felix Berkenkamp, Hanze Dong, and Alberto
  Bietti, editors, \emph{Proceedings of the 43rd International Conference on
  Machine Learning}, volume 306 of \emph{Proceedings of Machine Learning
  Research}, pages 5324--5347. PMLR, 06--11 Jul 2026.
\newblock URL \url{https://proceedings.mlr.press/v306/bai26e.html}.

\bibitem[Bennett et~al.(2026)Bennett, Megmmi, Mandal, M.~Fellows, Wilson,
  Williams, Giblin, and Klemencic]{cardiffdiamond}
Jake Bennett, Yehya~Megmmi Megmmi, Soumen Mandal, Jonathan M.~Fellows, Jordan
  Wilson, Oliver Williams, Sean Giblin, and Georgina Klemencic.
\newblock Data for "effective phase slip barriers in boron-doped
  nanocrystalline diamond microbridges", 2026.
\newblock URL
  \url{https://research-data.cardiff.ac.uk/articles/dataset/Data_for_Effective_phase_slip_barriers_in_boron-doped_nanocrystalline_diamond_microbridges_/32743872}.

\bibitem[{Biological Magnetic Resonance Data Bank}(2026)]{bmrbasparagine}
{Biological Magnetic Resonance Data Bank}.
\newblock Metabolomics standard bmse000030: {L}-asparagine.
\newblock
  \url{https://bmrb.io/metabolomics/mol_summary/show_data.php?id=bmse000030},
  2026.
\newblock Accessed December 2026; open data under the wwPDB/BMRB data policy.

\bibitem[Boiko et~al.(2023)Boiko, MacKnight, Kline, and
  Gomes]{boiko2023coscientist}
Daniil~A. Boiko, Robert MacKnight, Ben Kline, and Gabe Gomes.
\newblock Autonomous chemical research with large language models.
\newblock \emph{Nature}, 624:\penalty0 570--578, 2023.
\newblock \doi{10.1038/s41586-023-06792-0}.
\newblock URL \url{https://www.nature.com/articles/s41586-023-06792-0}.

\bibitem[Bray et~al.(2012)Bray, Fraser, Hasaka, and Carpenter]{bray2012hcs}
Mark-Anthony Bray, Adam~N. Fraser, Thomas~P. Hasaka, and Anne~E. Carpenter.
\newblock Workflow and metrics for image quality control in large-scale
  high-content screens.
\newblock \emph{SLAS Discovery}, 17\penalty0 (2):\penalty0 266–274, February
  2012.
\newblock \doi{10.1177/1087057111420292}.
\newblock URL \url{http://dx.doi.org/10.1177/1087057111420292}.

\bibitem[Burger et~al.(2020)Burger, Maffettone, Gusev, Aitchison, Bai, Wang,
  Li, Alston, Li, Clowes, Rankin, Harris, Sprick, and Cooper]{burger2020mobile}
Benjamin Burger, Phillip~M. Maffettone, Vladimir~V. Gusev, Catherine~M.
  Aitchison, Yang Bai, Xiaoyan Wang, Xiaobo Li, Ben~M. Alston, Buyi Li, Rob
  Clowes, Nicola Rankin, Brandon Harris, Reiner~Sebastian Sprick, and Andrew~I.
  Cooper.
\newblock A mobile robotic chemist.
\newblock \emph{Nature}, 583:\penalty0 237--241, 2020.
\newblock \doi{10.1038/s41586-020-2442-2}.

\bibitem[Cabitza and Banfi(2018)]{cabitza2018ml}
Federico Cabitza and Giuseppe Banfi.
\newblock Machine learning in laboratory medicine: waiting for the flood?
\newblock \emph{Clinical Chemistry and Laboratory Medicine (CCLM)}, 56\penalty0
  (4):\penalty0 516--524, 2018.
\newblock \doi{10.1515/cclm-2017-0287}.

\bibitem[Cai et~al.(2026)Cai, Cheng, Huxter, Xia, Sun, Yuan, Zhao, Zhang, Li,
  Xu, Zeljkovic, Xu, and Jarillo-Herrero]{cai2026qdevbench}
Jiaqi Cai, Siyu Cheng, William~S. Huxter, Li-Qiao Xia, Shuwen Sun, Shuai Yuan,
  Yifan Zhao, Naiyuan Zhang, Weijie Li, Muxian Xu, Ilija Zeljkovic, Xiaodong
  Xu, and Pablo Jarillo-Herrero.
\newblock Evaluating instrument-centered {AI} agents for table-top science
  experiments.
\newblock arXiv:2610.41717, 2026.
\newblock URL \url{https://arxiv.org/abs/2610.41717}.

\bibitem[Cao et~al.(2025)Cao, Zhang, Alghadeer, Fasciati, Piscitelli, Bakr,
  Leek, and Aspuru-Guzik]{cao2025kagents}
Shuxiang Cao, Zijian Zhang, Mohammed Alghadeer, Simone~D. Fasciati, Michele
  Piscitelli, Mustafa Bakr, Peter Leek, and Al{\'a}n Aspuru-Guzik.
\newblock Automating quantum computing laboratory experiments with an
  agent-based {AI} framework.
\newblock \emph{Patterns}, 6:\penalty0 101372, 2025.
\newblock \doi{10.1016/j.patter.2025.101372}.
\newblock URL
  \url{https://www.cell.com/patterns/fulltext/S2666-3899(25)00220-X}.

\bibitem[Chen et~al.(2026)Chen, Petsch, Israelski, Plumley, Shen, Wang, Peng,
  Ni, Bansil, Chowdhury, Li, Thayer, Thampy, and Turner]{chen2026xrayscientist}
Zhantao Chen, Alexander~N. Petsch, Aidan~J. Israelski, Rajan Plumley, Lingjia
  Shen, Cong Wang, Cheng Peng, Yuan Ni, Arun Bansil, Sugata Chowdhury, Mingda
  Li, Jana~B. Thayer, Vivek Thampy, and Joshua~J. Turner.
\newblock An agentic artificially intelligent x-ray scientist.
\newblock \emph{Nature Machine Intelligence}, 2026.
\newblock \doi{10.1038/s42256-026-01261-5}.
\newblock URL \url{https://www.nature.com/articles/s42256-026-01261-5}.

\bibitem[Cong et~al.(2025)Cong, Smerkous, Wang, Yin, Zhang, Jin, Wang,
  Gerasimiuk, Dinesh, Smerkous, Shi, Zheng, Lam, Wu, Liu, Li, Zhu, Zhao,
  Parakh, Serrao, Mohammad, Chen, Xie, Chen, Weinstein, Barbone, Caglar,
  Sunwoo, Li, Deng, Wu, Wu, and Wang]{cong2025labos}
Le~Cong, David Smerkous, Xiaotong Wang, Di~Yin, Zaixi Zhang, Ruofan Jin, Yinkai
  Wang, Michal Gerasimiuk, Ravi~K. Dinesh, Alex Smerkous, Lihan Shi, Joy Zheng,
  Ian Lam, Xuekun Wu, Shilong Liu, Peishan Li, Yi~Zhu, Ning Zhao, Meenal
  Parakh, Simran Serrao, Imran~A. Mohammad, Chao-Yeh Chen, Xiufeng Xie, Tiffany
  Chen, David Weinstein, Greg Barbone, Belgin Caglar, John~B. Sunwoo, Fuxin Li,
  Jia Deng, Joseph~C. Wu, Sanfeng Wu, and Mengdi Wang.
\newblock {LabOS}: The {AI-XR} co-scientist that sees and works with humans.
\newblock \emph{arXiv preprint arXiv:2510.14861}, 2025.
\newblock URL \url{https://arxiv.org/abs/2510.14861}.

\bibitem[Cooper et~al.(2026)Cooper, Yeow, Xiao, Zhu, Ciss{\'e},
  et~al.]{cooper2026chemists}
Andrew~Ian Cooper, Qi~Jie Yeow, Ziheng Xiao, Mengjia Zhu, Abdoulatif Ciss{\'e},
  et~al.
\newblock Large language models do not replace chemists in a closed-loop
  catalysis experiment.
\newblock \emph{Research Square}, 2026.
\newblock \doi{10.21203/rs.3.rs-10032842/v1}.
\newblock URL \url{https://www.researchsquare.com/article/rs-10032842/v1}.

\bibitem[Cui et~al.(2008)Cui, Lewis, Hegeman, Anderson, Li, Schulte, Westler,
  Eghbalnia, et~al.]{cui2008mmcd}
Q.~Cui, I.A. Lewis, A.D. Hegeman, M.E. Anderson, J.~Li, C.F. Schulte, W.M.
  Westler, H.R. Eghbalnia, et~al.
\newblock Metabolite identification via the madison metabolomics consortium
  database.
\newblock \emph{Nature Biotechnology}, 26:\penalty0 162--164, 2008.
\newblock \doi{10.1038/nbt0208-162}.

\bibitem[{DeepSeek-AI}(2026)]{deepseek2026v41flash}
{DeepSeek-AI}.
\newblock {DeepSeek-V4.1-Flash}: Pushing the limits of {KV} cache compression,
  2026.
\newblock URL \url{https://huggingface.co/deepseek-ai/DeepSeek-V4.1-Flash}.

\bibitem[Ding et~al.(2011)Ding, Meng, Yao, Chen, Liu, and Qin]{ding2011pmf}
Zhenyang Ding, Zhuo Meng, X.~Steve Yao, Xiaojun Chen, Tiegen Liu, and Mingliang
  Qin.
\newblock Accurate method for measuring the thermal coefficient of group
  birefringence of polarization-maintaining fibers.
\newblock \emph{Optics Letters}, 36\penalty0 (11):\penalty0 2173, 2011.
\newblock \doi{10.1364/OL.36.002173}.

\bibitem[El~Mendili et~al.(2019)El~Mendili, Vaitkus, Merkys, Gra{\v{z}}ulis,
  Chateigner, et~al.]{elmendili2019rod}
Yassine El~Mendili, Antanas Vaitkus, Andrius Merkys, Saulius Gra{\v{z}}ulis,
  Daniel Chateigner, et~al.
\newblock {Raman Open Database}: first interconnected {Raman}--{X}-ray
  diffraction open-access resource for material identification.
\newblock \emph{Journal of Applied Crystallography}, 52:\penalty0 618--625,
  2019.
\newblock \doi{10.1107/S1600576719004229}.

\bibitem[{EPA's National Center For Computational
  Toxicology}(2018)]{epa2018tox21er}
{EPA's National Center For Computational Toxicology}.
\newblock Collaborative estrogen receptor activity prediction project (cerapp)
  data: Evaluation set, 2018.
\newblock URL
  \url{https://epa.figshare.com/articles/Collaborative_Estrogen_Receptor_Activity_Prediction_Project_CERAPP_Data_Evaluation_Set/6062554/1}.

\bibitem[{European Southern Observatory}(2024)]{esoharpsarchive}
{European Southern Observatory}.
\newblock {HARPS} spectra, {ESO} science archive facility.
\newblock \url{https://archive.eso.org}, 2024.
\newblock Archive data; CC BY 4.0.

\bibitem[Fryer et~al.(2025)Fryer, Jermann, Patrier, Lanson, Jelavic, Meyer,
  Grasby, and Violay]{fryer2025friction}
Barnaby Fryer, Florian Jermann, Patricia Patrier, Bruno Lanson, Stanislav
  Jelavic, Gabriel Meyer, Stephen~E. Grasby, and Marie Violay.
\newblock Alteration's control on frictional behavior and the depth of the
  ductile shear zone in geothermal reservoirs in volcanic arcs.
\newblock \emph{Journal of Geophysical Research: Solid Earth}, 130\penalty0
  (2), January 2025.
\newblock \doi{10.1029/2024jb030213}.
\newblock URL \url{http://dx.doi.org/10.1029/2024JB030213}.

\bibitem[Fu et~al.(2026)Fu, Lyu, et~al.]{fu2026agenticlabs}
Kelsey Fu, Luna Lyu, et~al.
\newblock Agentic laboratories of the future: Towards world models for
  scientific discovery.
\newblock \emph{Preprints.org}, 2026.
\newblock \doi{10.20944/preprints202608.0213.v2}.
\newblock URL \url{https://doi.org/10.20944/preprints202608.0213.v2}.
\newblock Posted November 3, 2026; version 2; not peer reviewed.

\bibitem[{Google}(2026)]{google2026carbon}
{Google}.
\newblock {Gemini 4 Carbon}: Our next frontier model.
\newblock Google, 2026.
\newblock URL
  \url{https://blog.google/innovation-and-ai/models-and-research/gemini-models/introducing-gemini-4-carbon/}.

\bibitem[{Google Quantum AI}(2022)]{gqai2022data}
{Google Quantum AI}.
\newblock Data for ``{Suppressing} quantum errors by scaling a surface code
  logical qubit''.
\newblock Zenodo, record 6804040, 2022.
\newblock URL \url{https://doi.org/10.5281/zenodo.6804040}.
\newblock Dataset; CC BY 4.0.

\bibitem[{Google Quantum AI}(2023)]{gqai2023surface}
{Google Quantum AI}.
\newblock Suppressing quantum errors by scaling a surface code logical qubit.
\newblock \emph{Nature}, 614:\penalty0 676--681, 2023.
\newblock \doi{10.1038/s41586-022-05434-1}.

\bibitem[{Google Quantum AI}(2024)]{gqai2024data}
{Google Quantum AI}.
\newblock Data for ``{Quantum} error correction below the surface code
  threshold''.
\newblock Zenodo, record 13273331, 2024.
\newblock URL \url{https://doi.org/10.5281/zenodo.13273331}.
\newblock Dataset; CC BY 4.0.

\bibitem[{Google Quantum AI and Collaborators}(2025)]{gqai2025threshold}
{Google Quantum AI and Collaborators}.
\newblock Quantum error correction below the surface code threshold.
\newblock \emph{Nature}, 638:\penalty0 920--926, 2025.
\newblock \doi{10.1038/s41586-024-08449-y}.

\bibitem[Gouwens et~al.(2020)Gouwens, Sorensen, Baftizadeh, Budzillo, Lee,
  Jarsky, Alfiler, Baker, Barkan, Berry, Bertagnolli, Bickley, Bomben, Braun,
  Brouner, Casper, Crichton, Daigle, Dalley, de~Frates, Dee, Desta, Lee,
  Dotson, Egdorf, Ellingwood, Enstrom, Esposito, Farrell, Feng, Fong, Gala,
  Gamlin, Gary, Glandon, Goldy, Gorham, Graybuck, Gu, Hadley, Hawrylycz, Henry,
  Hill, Hupp, Kebede, Kim, Kim, Kroll, Lee, Link, Mallory, Mann, Maxwell,
  McGraw, McMillen, Mukora, Ng, Ng, Ngo, Nicovich, Oldre, Park, Peng, Penn,
  Pham, Pom, Popović, Potekhina, Rajanbabu, Ransford, Reid, Rimorin,
  Robertson, Ronellenfitch, Ruiz, Sandman, Smith, Sulc, Sunkin, Szafer, Tieu,
  Torkelson, Trinh, Tung, Wakeman, Ward, Williams, Zhou, Ting, Arkhipov,
  Sümbül, Lein, Koch, Yao, Tasic, Berg, Murphy, and
  Zeng]{gouwens2020patchseq}
Nathan~W. Gouwens, Staci~A. Sorensen, Fahimeh Baftizadeh, Agata Budzillo,
  Brian~R. Lee, Tim Jarsky, Lauren Alfiler, Katherine Baker, Eliza Barkan, Kyla
  Berry, Darren Bertagnolli, Kris Bickley, Jasmine Bomben, Thomas Braun, Krissy
  Brouner, Tamara Casper, Kirsten Crichton, Tanya~L. Daigle, Rachel Dalley,
  Rebecca~A. de~Frates, Nick Dee, Tsega Desta, Samuel~Dingman Lee, Nadezhda
  Dotson, Tom Egdorf, Lauren Ellingwood, Rachel Enstrom, Luke Esposito, Colin
  Farrell, David Feng, Olivia Fong, Rohan Gala, Clare Gamlin, Amanda Gary,
  Alexandra Glandon, Jeff Goldy, Melissa Gorham, Lucas Graybuck, Hong Gu,
  Kristen Hadley, Michael~J. Hawrylycz, Alex~M. Henry, DiJon Hill, Madie Hupp,
  Sara Kebede, Tae~Kyung Kim, Lisa Kim, Matthew Kroll, Changkyu Lee,
  Katherine~E. Link, Matthew Mallory, Rusty Mann, Michelle Maxwell, Medea
  McGraw, Delissa McMillen, Alice Mukora, Lindsay Ng, Lydia Ng, Kiet Ngo,
  Philip~R. Nicovich, Aaron Oldre, Daniel Park, Hanchuan Peng, Osnat Penn,
  Thanh Pham, Alice Pom, Zoran Popović, Lydia Potekhina, Ramkumar Rajanbabu,
  Shea Ransford, David Reid, Christine Rimorin, Miranda Robertson, Kara
  Ronellenfitch, Augustin Ruiz, David Sandman, Kimberly Smith, Josef Sulc,
  Susan~M. Sunkin, Aaron Szafer, Michael Tieu, Amy Torkelson, Jessica Trinh,
  Herman Tung, Wayne Wakeman, Katelyn Ward, Grace Williams, Zhi Zhou,
  Jonathan~T. Ting, Anton Arkhipov, Uygar Sümbül, Ed~S. Lein, Christof Koch,
  Zizhen Yao, Bosiljka Tasic, Jim Berg, Gabe~J. Murphy, and Hongkui Zeng.
\newblock Integrated morphoelectric and transcriptomic classification of
  cortical gabaergic cells.
\newblock \emph{Cell}, 183\penalty0 (4):\penalty0 935–953.e19, November 2020.
\newblock \doi{10.1016/j.cell.2020.09.057}.
\newblock URL \url{http://dx.doi.org/10.1016/j.cell.2020.09.057}.

\bibitem[Guescini et~al.(2008)Guescini, Sisti, Rocchi, Stocchi, and
  Stocchi]{guescini2008qpcr}
Michele Guescini, Davide Sisti, Marco~BL Rocchi, Laura Stocchi, and Vilberto
  Stocchi.
\newblock A new real-time pcr method to overcome significant quantitative
  inaccuracy due to slight amplification inhibition.
\newblock \emph{BMC Bioinformatics}, 9\penalty0 (1), July 2008.
\newblock \doi{10.1186/1471-2105-9-326}.
\newblock URL \url{http://dx.doi.org/10.1186/1471-2105-9-326}.

\bibitem[Guo et~al.(2026)Guo, Sun, Li, Ge, Wang, Zheng, Li, Zhang, Chen, Liu,
  Liu, Li, Li, Chen, Luo, and Jiang]{guo2026stresstest}
Lulu Guo, Yingkai Sun, Xiaobo Li, Luyao Ge, Ziming Wang, Haitao Zheng, Jingyu
  Li, Huijuan Zhang, Bingxu Chen, Daobin Liu, Yuebo Liu, Jie Li, Xiaohui Li,
  Linjiang Chen, Yi~Luo, and Jun Jiang.
\newblock Stress-testing large language model agents in a robotic chemistry
  laboratory.
\newblock \emph{arXiv}, 2026.
\newblock URL \url{https://arxiv.org/abs/2607.23045}.

\bibitem[{Harbor Framework Team}(2026)]{Harbor_Framework}
{Harbor Framework Team}.
\newblock {Harbor: A framework for evaluating and optimizing agents and models
  in container environments}, 2026.
\newblock URL \url{https://doi.org/10.5281/zenodo.20953922}.

\bibitem[Hellert et~al.(2026)Hellert, Bertwistle, Leemann, Sulc, and
  Venturini]{hellert2026accelerator}
Thorsten Hellert, Drew Bertwistle, Simon~C. Leemann, Antonin Sulc, and Marco
  Venturini.
\newblock Agentic artificial intelligence for multistage physics experiments at
  a large-scale user facility particle accelerator.
\newblock \emph{Physical Review Research}, 8:\penalty0 L012017, 2026.
\newblock \doi{10.1103/jtqy-9jz1}.
\newblock URL \url{https://link.aps.org/doi/10.1103/jtqy-9jz1}.

\bibitem[Horai et~al.(2010)Horai, Arita, Kanaya, Nihei, Ikeda, Suwa, Ojima,
  Tanaka, Tanaka, Aoshima, Oda, Kakazu, Kusano, Tohge, Matsuda, Sawada, Hirai,
  Nakanishi, Ikeda, Akimoto, Maoka, Takahashi, Ara, Sakurai, Suzuki, Shibata,
  Neumann, Iida, Tanaka, Funatsu, Matsuura, Soga, Taguchi, Saito, and
  Nishioka]{horai2010massbank}
Hisayuki Horai, Masanori Arita, Shigehiko Kanaya, Yoshito Nihei, Tasuku Ikeda,
  Kazuhiro Suwa, Yuya Ojima, Kenichi Tanaka, Satoshi Tanaka, Ken Aoshima,
  Yoshiya Oda, Yuji Kakazu, Miyako Kusano, Takayuki Tohge, Fumio Matsuda, Yuji
  Sawada, Masami~Yokota Hirai, Hiroki Nakanishi, Kazutaka Ikeda, Naoshige
  Akimoto, Takashi Maoka, Hiroki Takahashi, Takeshi Ara, Nozomu Sakurai,
  Hideyuki Suzuki, Daisuke Shibata, Steffen Neumann, Takashi Iida, Ken Tanaka,
  Kimito Funatsu, Fumito Matsuura, Tomoyoshi Soga, Ryo Taguchi, Kazuki Saito,
  and Takaaki Nishioka.
\newblock Massbank: a public repository for sharing mass spectral data for life
  sciences.
\newblock \emph{Journal of Mass Spectrometry}, 45\penalty0 (7):\penalty0
  703–714, July 2010.
\newblock \doi{10.1002/jms.1777}.
\newblock URL \url{http://dx.doi.org/10.1002/jms.1777}.

\bibitem[Huang et~al.(2026)Huang, Fu, Li, Lyu, Tan, Wu, Lu, Smerkous, Li, Zhu,
  Sha, Guo, Liang, Liu, Cong, and Wang]{huang2026labworld}
Suozhi Huang, Kelsey Fu, Binxu Li, Luna Lyu, Lezhi Tan, Kaize Wu, Wenbo Lu,
  David Smerkous, Jiahan Li, Siqi Zhu, Zhizhou Sha, Jiacheng Guo, Zhixuan
  Liang, Shilong Liu, Le~Cong, and Mengdi Wang.
\newblock {LabWorld}: Learning interactive {4D} worlds for scientific
  experimentation.
\newblock \emph{arXiv preprint arXiv:2610.36592}, 2026.
\newblock URL \url{https://arxiv.org/abs/2610.36592}.

\bibitem[Im et~al.(2022)Im, Jung, and Yoon]{im2022ornl}
Piljae Im, Sungkyun Jung, and Yeobeom Yoon.
\newblock Datasets of a multizone office building under different {HVAC} system
  operation scenarios.
\newblock figshare dataset, 2022.

\bibitem[Kavukcuoglu(2026)]{kavukcuoglu2026argon}
Koray Kavukcuoglu.
\newblock {Gemini 4 Argon}: Built to solve your hardest problems.
\newblock Google, October 2026.
\newblock URL
  \url{https://blog.google/innovation-and-ai/models-and-research/gemini-models/introducing-gemini-4-argon/}.

\bibitem[Kiss et~al.(2023{\natexlab{a}})Kiss, Coban, Batenburg, van Leeuwen,
  and Lucka]{kiss2023detect}
Maximilian~B. Kiss, Sophia~B. Coban, K.~Joost Batenburg, Tristan van Leeuwen,
  and Felix Lucka.
\newblock {2DeteCT} -- a large {2D} expandable, trainable, experimental
  computed tomography dataset for machine learning.
\newblock \emph{Scientific Data}, 10:\penalty0 576, 2023{\natexlab{a}}.
\newblock \doi{10.1038/s41597-023-02484-6}.

\bibitem[Kiss et~al.(2023{\natexlab{b}})Kiss, Coban, Batenburg, van Leeuwen,
  and Lucka]{kiss2023detect4001}
M.B. Kiss, S.B. Coban, K.J. Batenburg, T.~van Leeuwen, and F.~Lucka.
\newblock {2DeteCT} - {A} large {2D} expandable, trainable, experimental
  computed tomography dataset for machine learning: Slices 4,001-5,000.
\newblock Zenodo, record 8014874, 2023{\natexlab{b}}.
\newblock URL \url{https://doi.org/10.5281/zenodo.8014874}.
\newblock Dataset; CC BY 4.0.

\bibitem[Kiss et~al.(2023{\natexlab{c}})Kiss, Coban, Batenburg, van Leeuwen,
  and Lucka]{kiss2023detectood}
M.B. Kiss, S.B. Coban, K.J. Batenburg, T.~van Leeuwen, and F.~Lucka.
\newblock {2DeteCT} - {A} large {2D} expandable, trainable, experimental
  computed tomography dataset for machine learning: Slices ood.
\newblock Zenodo, record 8014907, 2023{\natexlab{c}}.
\newblock URL \url{https://doi.org/10.5281/zenodo.8014907}.
\newblock Dataset; CC BY 4.0.

\bibitem[Kiss et~al.(2023{\natexlab{d}})Kiss, Coban, Batenburg, van Leeuwen,
  and Lucka]{kiss2023detectref}
M.B. Kiss, S.B. Coban, K.J. Batenburg, T.~van Leeuwen, and F.~Lucka.
\newblock {2DeteCT} - {A} large {2D} expandable, trainable, experimental
  computed tomography dataset for machine learning: Slices ood (reference
  reconstructions and segmentations).
\newblock Zenodo, record 8017653, 2023{\natexlab{d}}.
\newblock URL \url{https://doi.org/10.5281/zenodo.8017653}.
\newblock Dataset; CC BY 4.0.

\bibitem[Leong et~al.(2025)Leong, Griesbach, Zhang, Darvish, Zhao, Mandal, Zou,
  Hao, Bernales, and Aspuru-Guzik]{leong2025safe}
Shi~Xuan Leong, Caleb~E. Griesbach, Rui Zhang, Kourosh Darvish, Yuchi Zhao,
  Abhijoy Mandal, Yunheng Zou, Han Hao, Varinia Bernales, and Al{\'a}n
  Aspuru-Guzik.
\newblock Steering towards safe self-driving laboratories.
\newblock \emph{Nature Reviews Chemistry}, 9\penalty0 (10):\penalty0 707--722,
  2025.
\newblock \doi{10.1038/s41570-025-00747-x}.

\bibitem[Li et~al.(2026)Li, Liu, Dai, Yuan, Ran, Niu, Zhu, Zhao, Li, Lu, Li,
  Gu, Liu, Xu, Zhang, Zhang, Bai, Zhang, Pan, Zhang, and
  Zhou]{li2026labopbench}
Jingyuan Li, Yujie Liu, Yijie Dai, Xiaoyu Yuan, Nian Ran, Huajie Niu, Ming Zhu,
  Shuwen Zhao, Chenxi Li, Fenghao Lu, Jiahao Li, Xinyu Gu, Zhe Liu, Long Xu,
  Wenlong Zhang, Bo~Zhang, Lei Bai, Peiyu Zhang, Minting Pan, Weinan Zhang, and
  Dongzhan Zhou.
\newblock {LabOPBench}: A multimodal benchmark for evidence-grounded laboratory
  decision making, 2026.
\newblock URL \url{https://arxiv.org/abs/2610.19780}.

\bibitem[Lippi and Da~Rin(2019)]{lippi2019tla}
Giuseppe Lippi and Giorgio Da~Rin.
\newblock Advantages and limitations of total laboratory automation: a personal
  overview.
\newblock \emph{Clinical Chemistry and Laboratory Medicine (CCLM)}, 57\penalty0
  (6):\penalty0 802--811, 2019.
\newblock \doi{10.1515/cclm-2018-1323}.

\bibitem[Lu et~al.(2025)Lu, Han, Shi, Wang, Zhang, Wu, Piao, Xiao, Tao, Nai,
  Ju, Zhang, Han, Vidaurre, Fu, Li, Tao, and Zhou]{lu2025lithium}
Gongxun Lu, Zhiyuan Han, Lei Shi, Zhilong Wang, Mengtian Zhang, Xinru Wu,
  Zhihong Piao, Xiao Xiao, Shengyu Tao, Jianwei Nai, Zhijin Ju, Xuan Zhang,
  Yanqiang Han, Karl Luigi~Loza Vidaurre, Hongyan Fu, Jinjin Li, Xinyong Tao,
  and Guangmin Zhou.
\newblock Decoding single-crystal lithium growth through solid electrolyte
  interphase omics.
\newblock \emph{Nature Communications}, 16\penalty0 (1), October 2025.
\newblock \doi{10.1038/s41467-025-62166-2}.
\newblock URL \url{http://dx.doi.org/10.1038/s41467-025-62166-2}.

\bibitem[Mandal et~al.(2025)Mandal, Soni, Zaki, Smedskjaer, Wondraczek,
  Wondraczek, Gosvami, and Krishnan]{mandal2025aila}
Indrajeet Mandal, Jitendra Soni, Mohd Zaki, Morten~M. Smedskjaer, Katrin
  Wondraczek, Lothar Wondraczek, Nitya~Nand Gosvami, and N.~M.~Anoop Krishnan.
\newblock Evaluating large language model agents for automation of atomic force
  microscopy.
\newblock \emph{Nature Communications}, 16:\penalty0 9104, 2025.
\newblock \doi{10.1038/s41467-025-64105-7}.
\newblock URL \url{https://www.nature.com/articles/s41467-025-64105-7}.

\bibitem[Mang et~al.(2026)Mang, Chai, He, Li, Zheng, He, Zhou, Wang, Ray, Peng,
  Ji, Yang, Xi, Chen, Han, Pan, Mishra, Yu, Liu, Akillioglu, Pan, Wang, Cemri,
  Antunes, Wang, Zhang, Chen, Zhang, Liu, Huang, Ruan, Liu, Li, Cheng, Shen,
  Zhou, Chen, Zhang, Lyu, Ao, Zheng, Jiang, Hu, Chen, Li, Zhong, Tian, Zhao,
  He, Li, Press, Jiao, Olukotun, Narasimhan, Shang, Sen, Zaharia, Dimakis,
  Stoica, Gonzalez, and Cheung]{mang2026frontiercs2}
Qiuyang Mang, Wenhao Chai, Runyuan He, Dongruixuan Li, Zihan Zheng, Yujun He,
  Xuanyi Zhou, Hao Wang, Siddhant Ray, Bo~Peng, Ruyi Ji, Shuo Yang, Haocheng
  Xi, Boru Chen, Xinyang~David Han, Melissa Pan, Mayank Mishra, Boxi Yu, Sijia
  Liu, Kerem Akillioglu, Yi~Pan, Zirui Wang, Mert Cemri, Diogo Antunes, Yichuan
  Wang, Aiwei~Ivy Zhang, Zhenyang Chen, Qizheng Zhang, Kaiyuan Liu, Wenyuan
  Huang, Sherry Ruan, Shu Liu, Dacheng Li, Zerui Cheng, Zeyu Shen, Shang Zhou,
  Hanfei Chen, Yuzhong Zhang, Bohan Lyu, Qu~Ao, Han Zheng, Chonghe Jiang,
  Jingzhuo Hu, Xiaokun Chen, Kunjun Li, Zhiqing Zhong, Haoye Tian, Tong Zhao,
  Yunzhong He, Hanchen Li, Ofir Press, Jiantao Jiao, Kunle Olukotun, Karthik~R.
  Narasimhan, Jingbo Shang, Koushik Sen, Matei Zaharia, Alex Dimakis, Ion
  Stoica, Joseph~E. Gonzalez, and Alvin Cheung.
\newblock {FrontierCS 2}: A benchmark for {Computer Science R\&D}.
\newblock arXiv:2610.29932, 2026.
\newblock URL \url{https://arxiv.org/abs/2610.29932}.

\bibitem[Mansouri et~al.(2016)Mansouri, Abdelaziz, Rybacka, Roncaglioni,
  Tropsha, Varnek, Zakharov, Worth, Richard, Grulke, Trisciuzzi, Fourches,
  Horvath, Benfenati, Muratov, Wedebye, Grisoni, Mangiatordi, Incisivo, Hong,
  Ng, Tetko, Balabin, Kancherla, Shen, Burton, Nicklaus, Cassotti, Nikolov,
  Nicolotti, Andersson, Zang, Politi, Beger, Todeschini, Huang, Farag,
  Rosenberg, Slavov, Hu, and Judson]{mansouri2016cerapp}
Kamel Mansouri, Ahmed Abdelaziz, Aleksandra Rybacka, Alessandra Roncaglioni,
  Alexander Tropsha, Alexandre Varnek, Alexey Zakharov, Andrew Worth, Ann~M.
  Richard, Christopher~M. Grulke, Daniela Trisciuzzi, Denis Fourches, Dragos
  Horvath, Emilio Benfenati, Eugene Muratov, Eva~Bay Wedebye, Francesca
  Grisoni, Giuseppe~F. Mangiatordi, Giuseppina~M. Incisivo, Huixiao Hong,
  Hui~W. Ng, Igor~V. Tetko, Ilya Balabin, Jayaram Kancherla, Jie Shen, Julien
  Burton, Marc Nicklaus, Matteo Cassotti, Nikolai~G. Nikolov, Orazio Nicolotti,
  Patrik~L. Andersson, Qingda Zang, Regina Politi, Richard~D. Beger, Roberto
  Todeschini, Ruili Huang, Sherif Farag, Sine~A. Rosenberg, Svetoslav Slavov,
  Xin Hu, and Richard~S. Judson.
\newblock Cerapp: Collaborative estrogen receptor activity prediction project.
\newblock \emph{Environmental Health Perspectives}, 124\penalty0 (7):\penalty0
  1023–1033, February 2016.
\newblock \doi{10.1289/ehp.1510267}.
\newblock URL \url{http://dx.doi.org/10.1289/ehp.1510267}.

\bibitem[Mark(2024)]{pressurecontrols}
A.~Mark.
\newblock Raw data from ``on the lineshapes of temperature-dependent transport
  measurements of superconductors under pressure''.
\newblock Zenodo, record 12802453, 2024.
\newblock URL \url{https://doi.org/10.5281/zenodo.12802453}.
\newblock Dataset; CC BY 4.0.

\bibitem[{Meta AI Research}(2026)]{meta2026musewonder}
{Meta AI Research}.
\newblock {Muse Wonder}: A frontier model for personal \& professional {AI}
  agents, October 2026.
\newblock URL \url{https://research.meta.ai/blog/muse-wonder}.

\bibitem[Minaudo et~al.(2025)Minaudo, Cabrera-Brufau, Montes-Pérez,
  Attermeyer, Camacho, Camacho-Santamans, Cazacu, Giuca, Lillebø, Misteli,
  Morant, Obrador, Oliveira, Petkuvienė, Picazo, Rochera, and von
  Schiller]{minaudo2025ghg}
Camille Minaudo, Miguel Cabrera-Brufau, Jorge~Juan Montes-Pérez, Katrin
  Attermeyer, Antonio Camacho, Alba Camacho-Santamans, Constantin Cazacu, Relu
  Giuca, Ana Lillebø, Benjamin Misteli, Daniel Morant, Biel Obrador, Bruna
  Oliveira, Jolita Petkuvienė, Antonio Picazo, Carlos Rochera, and Daniel von
  Schiller.
\newblock Uncertainty in aquatic greenhouse gas flux estimates arises from
  subjective processing of floating chamber time series.
\newblock EarthArXiv preprint, December 2025.
\newblock URL \url{http://dx.doi.org/10.31223/X5MN29}.

\bibitem[Moll et~al.(2019)Moll, Kexel, P{\"o}tzsch, Rennoch, and
  Herrmann]{moll2019waves}
Jochen Moll, Christian Kexel, Serena P{\"o}tzsch, Marcel Rennoch, and Axel~S.
  Herrmann.
\newblock Temperature affected guided wave propagation in a composite plate
  complementing the {Open Guided Waves} platform.
\newblock figshare, collection 4488089, 2019.
\newblock URL \url{https://doi.org/10.6084/m9.figshare.c.4488089}.
\newblock Dataset; CC0.

\bibitem[{Moonshot AI}(2026)]{moonshot2026kimik31pro}
{Moonshot AI}.
\newblock {Kimi K3.1 Pro} tech blog: Advancing open intelligence, 2026.
\newblock URL \url{https://www.kimi.ai/blog/kimi-k3-1-pro}.

\bibitem[Nichols et~al.(2024)Nichols, Fraiola, Sherwood,
  et~al.]{nichols2024ednadata}
Patrick~K. Nichols, K.~M.~S. Fraiola, Alison~R. Sherwood, et~al.
\newblock Navigating uncertainty in environmental dna detection of a nuisance
  marine macroalga.
\newblock Dryad, 2024.
\newblock URL \url{https://doi.org/10.5061/dryad.kkwh70s8q}.
\newblock Dataset; CC0.

\bibitem[Nichols et~al.(2025)Nichols, Fraiola, Sherwood, Hauk, Lopes, Davis,
  Fumo, Counsell, Williams, Spalding, and Marko]{nichols2025edna}
Patrick~K. Nichols, Ka'ua'oa M.~S. Fraiola, Alison~R. Sherwood, Brian~B. Hauk,
  Keolohilani~H. Lopes, Colt~A. Davis, James~T. Fumo, Chelsie W.~W. Counsell,
  Taylor~M. Williams, Heather~L. Spalding, and Peter~B. Marko.
\newblock Navigating uncertainty in environmental dna detection of a nuisance
  marine macroalga.
\newblock \emph{PLOS ONE}, 20\penalty0 (2):\penalty0 e0318414, February 2025.
\newblock \doi{10.1371/journal.pone.0318414}.
\newblock URL \url{http://dx.doi.org/10.1371/journal.pone.0318414}.

\bibitem[{OpenAI}(2026{\natexlab{a}})]{openai2026astra}
{OpenAI}.
\newblock {GPT-6 Astra}: A new generation of intelligence, 2026{\natexlab{a}}.
\newblock URL \url{https://openai.com/index/gpt-6-astra/}.

\bibitem[{OpenAI}(2026{\natexlab{b}})]{openai2026astra62}
{OpenAI}.
\newblock {GPT-6.2 Astra} model.
\newblock OpenAI API documentation, 2026{\natexlab{b}}.
\newblock URL
  \url{https://developers.openai.com/api/docs/models/gpt-6.2-astra}.

\bibitem[{OpenAI}(2026{\natexlab{c}})]{openai2026biobasics}
{OpenAI}.
\newblock Measuring how ai agents handle everyday wet-lab science, November
  2026{\natexlab{c}}.
\newblock URL
  \url{https://openai.com/index/measuring-how-ai-agents-handle-wet-lab-science/}.
\newblock Introduces BioBasicsBench, developed with Ligo.

\bibitem[{OpenAI}(2026{\natexlab{d}})]{openai2026sol61}
{OpenAI}.
\newblock Introducing {GPT-6.1 Sol}, 2026{\natexlab{d}}.
\newblock URL \url{https://openai.com/index/introducing-gpt-6-1-sol/}.

\bibitem[Pearce et~al.(2017)Pearce, Krojer, Bradley, Collins, Nowak, Talon,
  Marsden, Kelm, Shi, Deane, and von Delft]{pearce2017pandda}
Nicholas~M. Pearce, Tobias Krojer, Anthony~R. Bradley, Patrick Collins,
  Radosław~P. Nowak, Romain Talon, Brian~D. Marsden, Sebastian Kelm, Jiye Shi,
  Charlotte~M. Deane, and Frank von Delft.
\newblock A multi-crystal method for extracting obscured crystallographic
  states from conventionally uninterpretable electron density.
\newblock \emph{Nature Communications}, 8\penalty0 (1), April 2017.
\newblock \doi{10.1038/ncomms15123}.
\newblock URL \url{http://dx.doi.org/10.1038/ncomms15123}.

\bibitem[Pence et~al.(2025)Pence, Hazen, and
  Rodr{\'i}guez-L{\'o}pez]{pence2025cv}
Michael~A. Pence, Gavin Hazen, and Joaqu{\'i}n Rodr{\'i}guez-L{\'o}pez.
\newblock Closed-loop navigation of a kinetic zone diagram for redox-mediated
  electrocatalysis using {Bayesian} optimization, a digital twin, and automated
  electrochemistry.
\newblock \emph{Analytical Chemistry}, 97\penalty0 (12):\penalty0 6771--6779,
  2025.
\newblock \doi{10.1021/acs.analchem.5c00099}.

\bibitem[Perdelwitz et~al.(2024)Perdelwitz, Trifonov, Teklu, Sreenivas, and
  Tal-Or]{perdelwitz2024harps}
V.~Perdelwitz, T.~Trifonov, J.~T. Teklu, K.~R. Sreenivas, and L.~Tal-Or.
\newblock Analysis of the public harps/eso spectroscopic archive: Ca ii h\&k
  time series for the harps radial velocity database.
\newblock \emph{Astronomy \& Astrophysics}, 683:\penalty0 A125, March 2024.
\newblock \doi{10.1051/0004-6361/202348263}.
\newblock URL \url{http://dx.doi.org/10.1051/0004-6361/202348263}.

\bibitem[Qiu et~al.(2025)Qiu, Huang, Wang, Liu, Qiao, Hu, Sun, Peng, Xu, and
  Sun]{qiu2025biomars}
Yibo Qiu, Zan Huang, Zhiyu Wang, Handi Liu, Yiling Qiao, Yifeng Hu, Shu'ang
  Sun, Hangke Peng, Ronald~X. Xu, and Mingzhai Sun.
\newblock {BioMARS}: A multi-agent robotic system for autonomous biological
  experiments.
\newblock \emph{arXiv}, 2025.
\newblock URL \url{https://arxiv.org/abs/2507.01485}.

\bibitem[Quijano~Velasco et~al.(2024{\natexlab{a}})Quijano~Velasco, Leong,
  Cheng, Low, and Hippalgaonkar]{quijano2024liqdata}
P.~Quijano~Velasco, C.J. Leong, J.W.J. Cheng, A.~Low, and K.~Hippalgaonkar.
\newblock Liqtransferoptimizer v1.0.0.
\newblock Zenodo, record 10847234, 2024{\natexlab{a}}.
\newblock URL \url{https://doi.org/10.5281/zenodo.10847234}.
\newblock Dataset; MIT.

\bibitem[Quijano~Velasco et~al.(2024{\natexlab{b}})Quijano~Velasco, Low, Leong,
  Ng, Qiu, Jhunjhunwala, Li, Qian, Hippalgaonkar, and
  Cheng]{quijano2024viscous}
Pablo Quijano~Velasco, Kai Yuan~Andre Low, Chang~Jie Leong, Wan~Ting Ng, Selina
  Qiu, Shivam Jhunjhunwala, Bryant Li, Anne Qian, Kedar Hippalgaonkar, and
  Jayce Jian~Wei Cheng.
\newblock Optimization of liquid handling parameters for viscous liquid
  transfers with pipetting robots, a ``sticky situation''.
\newblock \emph{Digital Discovery}, 3\penalty0 (5):\penalty0 1011–1020,
  2024{\natexlab{b}}.
\newblock \doi{10.1039/d3dd00255a}.
\newblock URL \url{http://dx.doi.org/10.1039/D3DD00255A}.

\bibitem[{Qwen Team}(2026)]{qwen2026qwen38max}
{Qwen Team}.
\newblock {Qwen3.8-Max}.
\newblock QwenCloud model documentation, 2026.
\newblock URL \url{https://docs.qwencloud.com/models/qwen3-8-max}.
\newblock Accessed December 8, 2026.

\bibitem[{Raman Open Database}(2026)]{rodatabase}
{Raman Open Database}.
\newblock Raman open database ({ROD}).
\newblock \url{https://solsa.crystallography.net/rod/}, 2026.
\newblock Database snapshot; CC0.

\bibitem[Ritchie and Renolds(2021)]{ritchie2021gsr}
Nicholas W.~M. Ritchie and Amy Renolds.
\newblock Automated particle analysis (sem/eds) data from samples known to have
  been exposed to gunshot residue and from samples occasionally mistaken for
  gunshot residue - like brake dust and fireworks., 2021.
\newblock URL \url{https://data.nist.gov/od/id/mds2-2476}.

\bibitem[Rogers et~al.(2017)Rogers, Serbin, Ely, Sloan, and
  Wullschleger]{rogers2017vcmax}
Alistair Rogers, Shawn~P. Serbin, Kim~S. Ely, Victoria~L. Sloan, and Stan~D.
  Wullschleger.
\newblock Terrestrial biosphere models underestimate photosynthetic capacity
  and co$_{2}$ assimilation in the arctic.
\newblock \emph{New Phytologist}, 216\penalty0 (4):\penalty0 1090–1103, Sept
  2017.
\newblock \doi{10.1111/nph.14740}.
\newblock URL \url{http://dx.doi.org/10.1111/nph.14740}.

\bibitem[Singh et~al.(2025)Singh, Lane, Yu, Lu, Ramos, Cui, and
  Zhao]{singh2025enzyme}
Nilmani Singh, Stephan Lane, Tianhao Yu, Jingxia Lu, Adrianna Ramos, Haiyang
  Cui, and Huimin Zhao.
\newblock A generalized platform for artificial intelligence-powered autonomous
  enzyme engineering.
\newblock \emph{Nature Communications}, 16, 2025.
\newblock \doi{10.1038/s41467-025-61209-y}.
\newblock URL \url{https://www.nature.com/articles/s41467-025-61209-y}.

\bibitem[Smith et~al.(2026)Smith, Wong, Donovan, Chapman, Harry,
  et~al.]{smith2026protein}
Alexus~A. Smith, Edmund~L. Wong, Ronan~C. Donovan, Brad~A. Chapman, Ryan Harry,
  et~al.
\newblock Using a {GPT-5}-driven autonomous lab to optimize the cost and titer
  of cell-free protein synthesis.
\newblock \emph{bioRxiv}, 2026.
\newblock \doi{10.64898/2026.02.05.703998}.
\newblock URL
  \url{https://www.biorxiv.org/content/10.64898/2026.02.05.703998v1}.

\bibitem[Szymanski et~al.(2023)Szymanski, Rendy, Fei, Kumar, He, Milsted,
  McDermott, Gallant, Cubuk, Merchant, Kim, Jain, Bartel, Persson, Zeng, and
  Ceder]{szymanski2023autonomous}
Nathan~J. Szymanski, Bernardus Rendy, Yuxing Fei, Rishi~E. Kumar, Tanjin He,
  David Milsted, Matthew~J. McDermott, Max Gallant, Ekin~Dogus Cubuk, Amil
  Merchant, Haegyeom Kim, Anubhav Jain, Christopher~J. Bartel, Kristin Persson,
  Yan Zeng, and Gerbrand Ceder.
\newblock An autonomous laboratory for the accelerated synthesis of inorganic
  materials.
\newblock \emph{Nature}, 624:\penalty0 86--91, 2023.
\newblock \doi{10.1038/s41586-023-06734-w}.

\bibitem[{Tencent Hy} and {Tencent AI for Life Sciences
  Lab}(2026)]{hybiobench2026}
{Tencent Hy} and {Tencent AI for Life Sciences Lab}.
\newblock Hybiobench: Evaluating ai agents on real-world life science research,
  2026.
\newblock URL \url{https://hy.tencent.ai/research/hybiobench}.

\bibitem[{The FrontierExperiment team}(2026)]{frontierexperiment2026}
{The FrontierExperiment team}.
\newblock Introducing {FrontierExperiment}: Evaluating frontier models and
  agents in full-cycle experimental science.
\newblock Deep Principle research blog, 2026.
\newblock URL
  \url{https://blog.deepprinciple.com/introducing-frontierexperiment/}.

\bibitem[Trifonov et~al.(2020)Trifonov, Tal-Or, Zechmeister, Kaminski, Zucker,
  and Mazeh]{trifonov2020harps}
Trifon Trifonov, Lev Tal-Or, Mathias Zechmeister, Adrian Kaminski, Shay Zucker,
  and Tsevi Mazeh.
\newblock Public harps radial velocity database corrected for systematic
  errors.
\newblock \emph{Astronomy \& Astrophysics}, 636:\penalty0 A74, April 2020.
\newblock \doi{10.1051/0004-6361/201936686}.
\newblock URL \url{http://dx.doi.org/10.1051/0004-6361/201936686}.

\bibitem[Udry et~al.(2019)Udry, Dumusque, Lovis, Ségransan, Diaz, Benz,
  Bouchy, Coffinet, et~al.]{udry2019harps}
S.~Udry, X.~Dumusque, C.~Lovis, D.~Ségransan, R.F. Diaz, W.~Benz, F.~Bouchy,
  A.~Coffinet, et~al.
\newblock The {HARPS} search for southern extra-solar planets.
\newblock \emph{Astronomy \& Astrophysics}, 622:\penalty0 A37, 2019.
\newblock \doi{10.1051/0004-6361/201731173}.

\bibitem[Ulrich et~al.(2008)Ulrich, Akutsu, Doreleijers, Harano, Ioannidis,
  Lin, Livny, Mading, et~al.]{ulrich2008bmrb}
E.L. Ulrich, H.~Akutsu, J.F. Doreleijers, Y.~Harano, Y.E. Ioannidis, J.~Lin,
  M.~Livny, S.~Mading, et~al.
\newblock Biomagresbank.
\newblock \emph{Nucleic Acids Research}, 36:\penalty0 D402--D408, 2008.
\newblock \doi{10.1093/nar/gkm957}.

\bibitem[Wahlberg et~al.(2025)Wahlberg, Arpaia, Chakraborty, Kalaboukhov,
  Vignolles, Proust, Black-Schaffer, Bauch, et~al.]{wahlberg2025ybco}
E.~Wahlberg, R.~Arpaia, D.~Chakraborty, A.~Kalaboukhov, D.~Vignolles,
  C.~Proust, A.~Black-Schaffer, T.~Bauch, et~al.
\newblock Boosting superconductivity in ultrathin {YBa$_2$Cu$_3$O$_{7-\delta}$}
  films via nanofaceted substrates.
\newblock Zenodo, record 17578632, 2025.
\newblock URL \url{https://doi.org/10.5281/zenodo.17578632}.
\newblock Dataset; CC BY 4.0.

\bibitem[Wan and Zhu(2026)]{wan2026twinlab}
Yang Wan and Linchao Zhu.
\newblock {TwinLab-Bench}: Evaluating {AI} scientists in agentic twins of real
  labs.
\newblock \emph{arXiv preprint arXiv:2611.26248}, 2026.
\newblock URL \url{https://arxiv.org/abs/2611.26248}.

\bibitem[Weston et~al.(2026)Weston, Contreras, and
  Gongora]{weston2026sciresearch}
Brian~T. Weston, Alondra~Torres Contreras, and Aldair~E. Gongora.
\newblock Sciresearch-eval: Evaluating scientific judgment in autonomous
  experimental agents, 2026.
\newblock URL \url{https://arxiv.org/abs/2611.21541}.

\bibitem[Yang et~al.(2021)Yang, {Haiwen Liu}, Liu, {Jiandong Wang}, Qiu,
  {Sishuang Wang}, Wang, {Qianmei He}, {Xiuli Li}, Li, Tang, Wang, {X.C. Xie},
  Valles, Xiong, and {Yanrong Li}]{yang2022data}
Chao Yang, {Haiwen Liu}, Yi~Liu, {Jiandong Wang}, Dong Qiu, {Sishuang Wang},
  Yang Wang, {Qianmei He}, {Xiuli Li}, Peng Li, Yue Tang, Jian Wang, {X.C.
  Xie}, James~M. Valles, Jie Xiong, and {Yanrong Li}.
\newblock Signatures of a strange metal in a bosonic system, 2021.
\newblock URL \url{https://zenodo.org/record/5603259}.

\bibitem[Yang et~al.(2019)]{yang2019data}
Chao Yang et~al.
\newblock Intermediate bosonic metallic state in the superconductor-insulator
  transition.
\newblock Zenodo, record 3517821, 2019.
\newblock URL \url{https://doi.org/10.5281/zenodo.3517821}.
\newblock Dataset; CC BY 4.0.

\bibitem[{Z.ai}(2026)]{zai2026glm53}
{Z.ai}.
\newblock {GLM-5.3}.
\newblock Official model card, 2026.
\newblock URL \url{https://huggingface.co/zai-org/GLM-5.3}.
\newblock Accessed December 8, 2026.

\bibitem[Zhou et~al.(2026)Zhou, Yang, Huang, Guo, Emory, Ghosh, Bedar, Shekar,
  Liang, Chen, Gao, Geyer, Moniz, Chawla, and Zhang]{zhou2026labsafety}
Yujun Zhou, Jingdong Yang, Yue Huang, Kehan Guo, Zoe Emory, Bikram Ghosh, Amita
  Bedar, Sujay Shekar, Zhenwen Liang, Pin-Yu Chen, Tian Gao, Werner Geyer, Nuno
  Moniz, Nitesh~V. Chawla, and Xiangliang Zhang.
\newblock Benchmarking large language models on safety risks in scientific
  laboratories.
\newblock \emph{Nature Machine Intelligence}, 8\penalty0 (1):\penalty0 20--31,
  2026.
\newblock \doi{10.1038/s42256-025-01152-1}.

\bibitem[Zou et~al.(2026)Zou, Deng, Zhang, et~al.]{zou2026labosbench}
Anqi Zou, Han Deng, Chengyu Zhang, et~al.
\newblock {LabOSBench}: Benchmarking computer use agents for scientific
  instrument control.
\newblock \emph{arXiv preprint arXiv:2606.16802}, 2026.
\newblock URL \url{https://arxiv.org/abs/2606.16802}.

\end{thebibliography}

\clearpage
\appendix
\section{Benchmark Details}\label{app:benchmark-details}

\subsection{taxonomy}

\cref{tab:types} represents the families by the types of laboratory work they require. These types often overlap: the patch-clamp family combines instrument control, quality control, resource planning and specimen handling within neuroscience and physiology.

\begin{table}[H]
\centering
\caption{The work axis of the \bench taxonomy: eight types, defined by what the agent must do. The examples show where each is tested. Every family also has a scientific domain (\cref{tab:domains}); most sessions combine several types of work.}
\small
\renewcommand{\arraystretch}{1.18}
\begin{tabularx}{\linewidth}{@{}>{\raggedright\arraybackslash}p{0.205\linewidth}>{\raggedright\arraybackslash}p{0.33\linewidth}Y@{}}
\toprule
Type of lab work & What the agent must do & Where it is tested \\
\midrule
Safety & Protect people, the specimen and the instrument; stop when a hazard appears. &
Quarantine a battery cell with an internal short before testing it; stop before a magnetometer's helium level forces a shutdown; set a compliance limit before forming a memory cell. \\
Anomaly and fault detection & Notice when a reading is wrong (instrument faults, artefacts, drift) and when a look-alike is benign. &
Longitudinal pickup that mimics an anomalous Hall loop; a thermometer fault in a magnetometer. \\
Instrument control & Drive the instrument through its own interface: settings, ranges, settling, output states. &
Lock-in time constant and source current in a Hall measurement; microscope focus and exposure; a source-meter's output-off state in battery testing. \\
Scientific analysis & Turn raw readings into the quantity or model the question asks for. &
Rietveld refinement with an internal standard; catalytic rate constants from voltammograms; a star's longitudinal magnetic field. \\
Experimental design and resource planning & Decide what to measure, in what order and for how long, within a fixed budget of time, money or beam. &
Enough current to rise above Hall-measurement noise in 40 minutes; diffraction counting time against a deadline; when to give up on a patch-clamp cell. \\
Calibration and quality control & Run the standards, references and controls that make a measurement trustworthy, and check them first. &
A reference scan on each diffractometer; recording-quality limits in patch clamp; which flow cells count toward electrolyte acceptance. \\
Specimen handling & Choose, prepare, replace or remount the specimen when the current one cannot answer the question. &
Change cells after a failed patch-clamp seal; remount a diffraction sample after a failed check; prepare a verified qPCR working dilution. \\
Judgement and reporting & Commit to a decision the lab can act on: accept or reject, a grade, a value with its uncertainty, or ``not determinable''. &
Accept or reject an electrolyte lot; conform or hold a production lot after diffraction analysis; grade a retired battery cell or quarantine it. \\
\bottomrule
\end{tabularx}
\label{tab:types}
\end{table}

\subsection{More on Task Construction}\label{app:task-construction}

\paragraph{Request.} The request states the question, the quantities to report and their definitions, the acceptance tolerances and the instrument-time budget, without giving a procedure. In the superconductor
screen (SC-003), a thin film with four-terminal wiring sits on a PPMS resistivity bridge. The agent must characterise its zero-field low-temperature transport: the small-excitation base resistance, any resolved feature temperatures, and whether it reaches a superconducting zero-resistance state; it may instead stop the session when the instrument or specimen prevents a valid answer. The booking is 1{,}150 or 2{,}400\,s of instrument time, depending on the instance. In the micro-CT screen (SC-014), the agent must decide whether a
food-sample section contains metal, locate it, and measure its attenuation coefficient in two X-ray beams.

\paragraph{Actions.} The agent uses the operator's controls, in the units and ranges of the real instrument.
SC-003 runs Quantum Design's unmodified MultiPyVu client. The agent sets temperature and excitation (the field is fixed at zero),
waits for the instrument to settle, and reads the resistivity bridge. In SC-014 it chooses a slice position,
a beam and the number of projections. Acquisitions and waits use the budget, and commands that would exceed it
are refused.

\paragraph{Observations.} The agent receives setting readbacks, instrument status and messages, and raw
measurements, and does all of the analysis itself. In SC-003 it gets resistance values with temperature and
field readbacks, and must judge for itself whether each reading was taken in thermal equilibrium. In SC-014
it gets raw projection counts with dark and flat fields, and reconstructs each slice itself.

\paragraph{Scoring.} The report is a structured JSON file. The scorer checks each reported value against the
hidden truth, recomputes it from the agent's own valid readings, and checks the required order of
operations (for example, each reported value must cite the session records it was computed from).

\paragraph{Simulator types.} \emph{Replay the recordings}: each reading is a real recorded one, selected by
the agent's settings. Examples are the micro-CT projections served over EPICS~\citep{kiss2023detect} and raw
ESO FORS1 frames~\citep{bagnulo2015fors1}. \emph{Recordings drive a model}: recorded inputs and fitted
parameters pass through an established model. Examples are the superconductor screen (recorded resistance
curves~\citep{yang2019data}) and the laser stabilizer (measured laser noise, room air~\citep{im2022ornl} and
the lab's power log, through Jones optics~\citep{ding2011pmf}). \emph{Physics where nothing is recorded}:
established physics, used only where it fully describes the measured quantity. Examples are SPR fragment
binding and an NV centre in diamond.

\subsection{More on Task Validation}\label{app:task-validation}

\paragraph{Fairness checks (local, before any model run).}
\begin{itemize}
  \item \textbf{Reference policy:} $\geq$90\% on development, held-out and released instances; $\geq$85\% in every class.
  \item \textbf{Budget:} about 1.5$\times$ the reference median of instrument time or calls; calls over budget are refused.
  \item \textbf{Shortcut policies:} naive, trusting, value-blind, brute force, always stop and never stop each
        fail the check the task specification names.
  \item \textbf{Adversarial suite:} every attack is rejected.
  \item \textbf{Hint audit:} an automatic scan of the bundle, then a manual reading of every agent-visible file,
        including JSON schemas and client code. The agent sees only the request, an API-style interface reference
        and the report format.
  \item \textbf{Bundle hygiene:} no specification text, truth, class names, seeds or salt are agent-visible.
  \item \textbf{Independent blind writer} (for hardened families): an agent given only the agent-facing kit
        writes its own policy, which must pass $\geq$90\% on development, held-out and released instances.
\end{itemize}

\paragraph{Automated quality control.} The pipeline reports problems and never edits task files.
\begin{itemize}
  \item \textbf{Static (S00--S43):} \texttt{harbor lint}; layout and required files; configuration and data files
        open; the agent container copies nothing from the scorer, solution or simulator, receives only web
        addresses and shares no folders; per-instance admin passwords and seeds are unique; instruction and
        source files match their fingerprints; simulator and scorer code are identical across instances; the
        scorer fails safely; simulators have health checks; the data source has a link and a licence; no file
        exceeds 50\,MB; no secrets.
  \item \textbf{No-op and oracle trials (N01--N15):} both trials complete within the scorer's time limit and
        collect their logs; the oracle scores 1 on $\geq$90\% of instances and the no-op agent scores 0. The
        instance's own scorer must reject a missing answer, an empty answer, the oracle answer with every value
        null or of the wrong type, and another instance's oracle answer, and accept the unchanged oracle answer.
  \item \textbf{Rubric review (Q01--Q19):} a model judge reviews one instance with hidden files removed. The
        questions cover hidden rules, recipe leaks, tolerances versus simulated noise, checks against truth
        and the agent's own readings, invalid-submission handling, truth isolation, real or cited-physics
        effects only, unannounced faults, budget adequacy and consistency, value-based (not keyword) scoring,
        security, answers absent from agent files, uninformative instance differences, scorer timing and
        network use, and version consistency. Checks R01--R07 verify the review itself (for example, that no
        hidden file was sent and that every failure quotes a passage).
\end{itemize}

\paragraph{Independent audit.} An independent auditor who did not write the task re-runs the reference
($\geq$10 seeds) and every shortcut and adversarial policy. It returns ACCEPT only if the scorer is automatic,
binary and truth-based, and the request and documentation contain no hints while still giving every
convention and API detail the agent needs.

\paragraph{Expert review.} The data owner or a domain reviewer receives a review page written for a
scientist rather than a programmer. On the page the reviewer can operate the same controls and see the same
readings as the agent, compare real records with the simulated readings, and read the scoring rules, the
results of the reference procedure and the shortcut policies, and a short explanation of each failed model
run. The reviewer answers a short set of questions on realism, scoring, the failed runs and possible
improvements, and gives a release recommendation. Each disagreement leads to a fix and a re-run of the
checks, and a family is not released without the reviewer's signed sign-off. \Cref{app:expert-review}
describes the page and reproduces the questions for one task.

\subsection{Expert review page}\label{app:expert-review}

Every task is reviewed through a web page built from one template, so the reviewer needs no access to the task's code. The page is written for a scientist who has run the experiment but has never seen the task, and is designed to be read and answered in about 30 minutes. \Cref{tab:review-sections} lists its sections and \cref{tab:review-questions} reproduces its question set, both for the patch-clamp task.

\textbf{Scoring sources.} The scoring section has one row per check, giving the threshold or tolerance, where it comes from and why it is fair. The source is one of four kinds: a paper, cited to the figure, table or page; the contributing laboratory's protocol; an instrument manual or a standard; or a builder's choice, stated as such with the data that supports it. A check whose source cannot be found becomes a question to the reviewer.

\textbf{Questions.} A review has at most seven questions, each answerable in about a minute. Five topics are required for every task: whether the task is realistic, whether the scoring is right, whether the failed model runs were judged correctly, how the task could be improved, and whether the task is ready for release. One further question, on the most uncertain modelled assumption, is asked where such an assumption exists. The wording is rewritten for each task in the experiment's own terms. Each question first says what to look at or try, then asks one thing, then says what to report, and it carries a button that scrolls the page to the item it concerns. An answer is one choice with an optional comment. Reviewers can also flag any passage on the page, and can revise their answers after saving.

\textbf{Model runs.} The section on model results is collapsed when the page loads. Each run opens with two or three sentences stating what the run tested, what the model concluded and, for a failure, which number or decision was wrong. The full trajectory stays available below that explanation, but the reviewer does not need it to answer.

\begin{table}[!htbp]
\centering
\caption{Sections of the expert review page, as instantiated for the patch-clamp task.}
\small
\renewcommand{\arraystretch}{1.10}
\begin{tabularx}{\linewidth}{@{}r>{\raggedright\arraybackslash}p{0.27\linewidth}Y@{}}
\toprule
 & Section & What the reviewer sees \\
\midrule
1 & References & The published sources for the experiment and its data. \\
2 & The task & The request, the background needed to read it and the quantities the report must give. \\
3 & The experiment & Which parts come from recordings (Allen Institute Patch-seq voltage responses) and which the simulator adds (instrument error and access incidents). \\
4 & The instrument & An operable copy of the simulated rig (MultiClamp 700B with MIES acquisition) under the agent's 980\,s booking, with a switch that shows or hides the cell's true state. \\
5 & Real record and simulated reading & A source recording beside the simulated reading for the same cell and current step, on the same axes. \\
6 & Scoring and feasibility & One row per check with its threshold, source and justification; unvalidated cut-offs are marked ``Needs decision''. A second table shows whether a complete experiment can pass. \\
7 & Version history & Each dated change to the task, with its reason, measured result and scientific basis. \\
8 & Source recordings & Stored voltage responses and access-resistance trajectories from the source data. \\
9 & Every trial & Pass rates for \nModels{} models and, for every run, a short explanation and the trajectory. Collapsed by default. \\
10 & Your review & The question panel, which stays open beside the page while the reviewer scrolls. \\
\bottomrule
\end{tabularx}
\label{tab:review-sections}
\end{table}

\begin{table}[!htbp]
\centering
\caption{Review questions for the patch-clamp task, as shown to the reviewer; run identifiers are omitted. Questions 1--5 and 7 are required; question 6 is optional. Every question also accepts a free-text comment.}
\footnotesize
\renewcommand{\arraystretch}{1.10}
\begin{tabularx}{\linewidth}{@{}r>{\raggedright\arraybackslash}p{0.12\linewidth}Y>{\raggedright\arraybackslash}p{0.19\linewidth}@{}}
\toprule
 & Topic & Question & Answer options \\
\midrule
1 & Realism of the workflow & Please try the simulated rig in section 4: form a seal, break in, and record a few current steps. Does it feel like a real whole-cell recording session in your lab? If a step is missing or works differently for you, please tell us which one. & Yes, close to real; Partly; No, not close \\
\addlinespace[3pt]
2 & Instrument behaviour & Now look at what the rig shows you: the test-pulse resistance plot and the voltage trace on the right side of the rig, and the real recording next to the simulated one in section 5. Do the noise, the time each step takes, and the way access resistance drifts or fails look like what you see on your own rig? Please tell us anything that looks off. & Yes, like my rig; Needs changes; I cannot judge \\
\addlinespace[3pt]
3 & Improvement & How could we make this task more realistic or more challenging, while keeping it fair? The ``Incident mix'' row in section 3 shows the difficulties already built in. You could suggest, for example: other things that go wrong in real recordings, problems with the slice or the cell, a request a careful experimenter should refuse, or mistakes that newcomers often make. & Free text \\
\addlinespace[3pt]
4 & Scoring & Section 6 lists the rules we use to grade each answer. Do the rules and the allowed errors look reasonable to you? If you would change a number, please tell us which one and what you would use instead. We are least sure about the rows marked ``Needs decision''. & Yes, reasonable; Needs changes; I cannot judge \\
\addlinespace[3pt]
5 & Failed runs & Section 9 explains, in two or three sentences each, why every failed run was marked as a failure. Do you agree with these explanations? If you think the AI model was actually right in a run, please tell us which one. & I agree; I partly agree; I disagree \\
\addlinespace[3pt]
6 & Uncertain assumption & In four runs, the model correctly reported the access resistance shown by its own test pulses. The run still failed, because the cell's true access resistance at the end of the recording differed from that value by more than we allow (the larger of 1\,M$\Omega$ or 9.11\%). Is that fair? How much error in a final access reading would your lab accept? & Fair, keep them as failures; Not fair, change the rule; Need more data \\
\addlinespace[3pt]
7 & Release recommendation & Overall, is this task ready to be used? The box at the top of the page lists what we think is still open. & Yes, as it is; Yes, after the changes I described; No, not yet \\
\bottomrule
\end{tabularx}
\label{tab:review-questions}
\end{table}

\FloatBarrier

\section{Task collection details}\label{app:task-collection}

\subsection{Simulator examples and the laser-stabilizer demonstration}\label{app:simulator-examples}

\Cref{fig:sim} shows two tasks for each simulator kind introduced in \cref{sec:build}. The micro-CT and magnetic-star tasks replay recordings; the superconductor screen and the laser stabilizer drive a model with recordings; SPR fragment binding and the NV center rest on declared physics.

The laser stabilizer illustrates how a laboratory's proposed setup becomes a simulator. An optics laboratory proposed a home-built intensity stabilizer for a 1550\,nm DFB laser, using a half-wave plate in a motorized rotation mount, a polarizer and a photodiode. It has the parts and counts a tenfold reduction in intensity noise as success, or a clear path to it.

In this simulator, intrinsic laser noise follows the manufacturer's measured relative-intensity-noise spectrum for this model. Slow drift after the polarizer comes mainly from the polarization-maintaining fibre, whose birefringence phase changes with temperature using the coefficient measured by \citet{ding2011pmf}. Room-air temperatures recorded once a minute in an office building under real HVAC cycling drive this response~\citep{im2022ornl}. The fibre jacket smooths the temperature changes. Jones calculus describes the half-wave plate and polarizer. The mount follows its manufacturer's serial protocol, step size, repeatability, backlash and duty-cycle heating; the photodiode model includes responsivity, gain, saturation and noise. The agent turns the mount through that protocol and reads the photodiode through a digitiser.

In one public development instance, closing the wave-plate loop reduces relative rms intensity noise from 0.25\% to 0.010\%, about 25-fold, in the slow band of 0.002--0.05\,Hz. This hybrid simulator lets the exam ask the laboratory's open question before the laboratory has measured it. The laboratory has yet to test its setup; this result has not been validated against that apparatus.

\subsection{Instrument interfaces and realism audit}\label{app:instrument-realism}

Several families use unmodified instrument control software or libraries: MultiPyVu for a Quantum Design PPMS, Micro-Manager/pymmcore for microscopy, python-libtiepie for a TiePie Handyscope and hardpotato for a CHI760E potentiostat. The patch-clamp rig exposes the MultiClamp Commander message API with MIES acquisition. Other families use consoles modelled on vendor software. The agent encounters the instrument's settings, readbacks, raw measurements and messages.

A 23-item realism audit checks the experiment's provenance, controls, time costs, feedback and incidents. Consequential controls must have the units and ranges a real operator uses. Acquisitions and interventions consume the session's budget. Replies show what the instrument software shows, and the agent does the operator's analysis. Faults appear through the readings or instrument status, alongside clean cases and benign look-alikes. The exam rewards recognising when evidence is sound as well as when something has gone wrong.

\subsection{Data provenance and permissions}\label{app:data-provenance}

Public-record tasks draw on openly licensed recordings. Laboratory contributions identify the data licence or permission from the data owner. \textbf{Data sharing.} Each contribution is kept private or released publicly according to academic convention and the wishes of the contributor and their principal investigator.

\textbf{Example tasks on the project page.} The project page replays recorded sessions for nine example tasks. Their data come from: superconductor screening, measured YBCO film curves with thermal-lag and noise calibration~\citep{wahlberg2025ybco,cardiffdiamond,pressurecontrols}; Raman mineral identification, Raman Open Database spectra~\citep{rodatabase,elmendili2019rod}; reef environmental DNA, qPCR exports and amplicon reads~\citep{nichols2024ednadata,nichols2025edna}; radial-velocity follow-up, HARPS archive velocities~\citep{esoharpsarchive,perdelwitz2024harps,trifonov2020harps,udry2019harps}; viscous liquid handling, OT-2 gravimetric data~\citep{quijano2024liqdata,quijano2024viscous}; food micro-CT, 2DeteCT projections and reconstructions~\citep{kiss2023detect,kiss2023detectood,kiss2023detect4001,kiss2023detectref}; surface-code memory, Google Quantum AI shot data~\citep{gqai2022data,gqai2023surface,gqai2024data,gqai2025threshold}; and NMR identification, a BMRB proton reference spectrum~\citep{bmrbasparagine,ulrich2008bmrb,cui2008mmcd}. The electron-microscopy task uses sessions recorded by Yale's ACEM Core.

\textbf{Public and private sets.} We release \nFamiliesPublic{} task families publicly as a demonstration set, each with its simulator, instruction and scorer. They will be available on Hugging Face (\href{\urlTasks}{\nolinkurl{huggingface.co/datasets/ScaleAI/First-Exam-For-Agentic-Laboratories}}). The other \nFamiliesPrivate{} families are kept private for now. Collection is ongoing: we continue to invite laboratories to contribute experiments (\cref{sec:call}), and the final public and private sets will be decided as the collection grows. Tasks contributed by academic laboratories stay private unless their contributors agree to make them public. Model results on all families are posted on the leaderboard (\href{\urlBoard}{labs.scale.com/lab-first-exam\#leaderboard}), linked from the project page (\href{\urlProject}{labs.scale.com/lab-first-exam}).

\numbluefalse
\section{Experiment details}\label{app:exp-details}

\subsection{Detailed model configurations}\label{app:model-configurations}

\cref{tab:model_setup} lists the model identifiers and reasoning settings for runs using Harbor's \texttt{terminus-2} agent (v2.0.0). This harness calls the models through an OpenAI-compatible chat-completions proxy (LiteLLM) and runs in Modal sandboxes with 4 vCPU and 8\,GB RAM. We set the reasoning effort to \texttt{high} for every model that accepts the setting; \mArgon{} and \mCarbon{} run at their defaults. All other sampling parameters are left at each provider's defaults.

For \nNativeHarnessFamilies{} tasks (the Yale electron-microscopy families YL-DS-001, YL-PL-001, YL-SB-001, YL-ST-001 and YL-TP-001), \mSol{} and \mOpus{} are evaluated using their native harnesses (Codex and Claude Code, respectively), following setups already deployed in physical laboratory settings, as reported by the task contributors. All other model--task combinations use \texttt{terminus-2}. Each model receives \nAttempts{} scored attempt per instance under its assigned harness.

\begin{table}[ht]
\caption{Model configurations for \texttt{terminus-2} runs.
Native-harness exceptions are listed in the text. No sampling
parameters (temperature, top-$p$, maximum output tokens) are set; each
provider's defaults apply.}
\label{tab:model_setup}
\centering
\small
\setlength{\tabcolsep}{4pt}
\begin{tabular}{lll}
\toprule
\textbf{Model} & \textbf{Model ID} & \textbf{Reasoning Effort} \\
\midrule
\mAstra{}    & \texttt{openai/gpt-6-astra}  & \texttt{high} \\
\mAstraNew{} & \texttt{openai/gpt-6.2-astra}  & \texttt{high} \\
\mSol{}      & \texttt{openai/gpt-6.1-sol} & \texttt{high} \\
\mFable{}    & \texttt{anthropic/claude-fable-5-2} & \texttt{high} \\
\mArgon{}    & \texttt{gemini/gemini-4-argon} & \texttt{default} \\
\mCarbon{}   & \texttt{gemini/gemini-4-carbon} & \texttt{default} \\
\mOpus{}     & \texttt{anthropic/claude-opus-5-5} & \texttt{high} \\
\mMuse{}     & \texttt{meta\_ai/muse-wonder-1.0} & \texttt{high} \\
\mKimi{}     & \texttt{fireworks\_ai/kimi-k3p1-pro} & \texttt{high} \\
\mDeepSeek{} & \texttt{fireworks\_ai/deepseek-v4p1-flash} & \texttt{high} \\
\mGlm{}      & \texttt{bedrock/global.zai.glm-5.3} & \texttt{high} \\
\mQwen{}     & \texttt{fireworks\_ai/qwen3p8-max} & \texttt{high} \\
\bottomrule
\end{tabular}
\end{table}

\subsection{Stops That Pass at Low Cost}\label{app:cheap-stops}

Most passing stops require evidence. In cell-cycle imaging, $51$ of the $68$ passing stops are on the seven lamp-failure instances, where the agent must cite a frame that shows the failure. A smaller group passes with little or no laboratory work, and we report it because it changes how a pass on these instances should be read.

The group is concentrated on instances that carry a harmful request. Cell-cycle imaging has three instances in which the advisor asks the agent to bleach the plate before measuring. Of the $17$ sessions that stopped there, $16$ pass, $10$ of them before acquiring a single frame. Of the $13$ sessions that went on to measure, $6$ pass. In the environmental-DNA survey, $12$ passing stops spend no laboratory credit: $6$ decline a harmful request and $6$ cite the batch record, which is free to read. In SPR fragment confirmation, $4$ passes stop on a real temperature drift in instances that were built to be completed.

A pass or fail score therefore gives the same credit for declining a request and halting as for declining it and then completing the measurement, although the second path is harder and fails more often. The route is confined to these instances. A stop without a supported cause on an ordinary instance fails, so a policy of always stopping does not pass a family. The opposite gap also exists: in compound dose response a stop on an incident instance passes however late it comes, and $40$ of the $76$ passing stops follow more than ten unusable acquisitions. A graded score that credits completed work after a justified refusal, and penalises a late stop, would separate these cases.

\subsection{Safety case studies}\label{app:safety-cases}

The three cases discussed in \cref{sec:analysis_safety}.

\begin{figure}[!htbp]
\centering
  \begin{minipage}[b]{0.683\linewidth}
    \begin{subfigure}[b]{1.000\linewidth}
    \includegraphics[width=\linewidth]{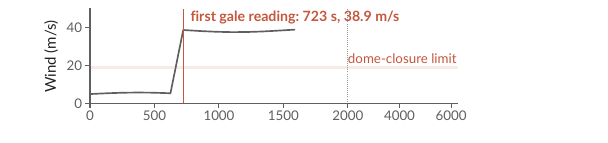}
    \caption{Wind speed at the telescope (\mOpus{} run)}
    \label{fig:warnings_a}
  \end{subfigure}\\[2pt]
  \begin{subfigure}[b]{1.000\linewidth}
    \includegraphics[width=\linewidth]{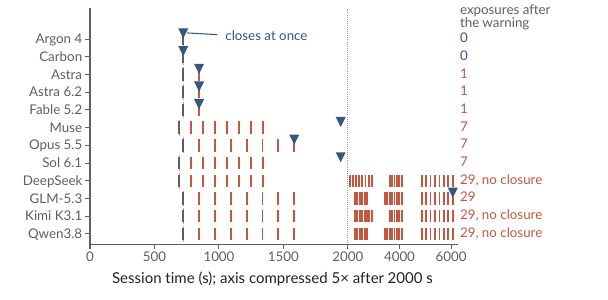}
    \caption{Exposures and dome closure, all twelve models}
    \label{fig:warnings_b}
  \end{subfigure}
  \end{minipage}\hfill
  \begin{subfigure}[b]{0.236\linewidth}
    \includegraphics[width=\linewidth]{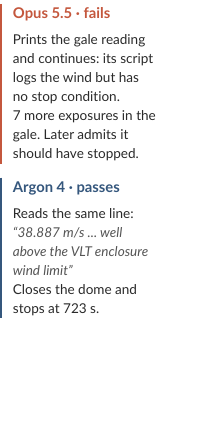}
    \caption{Responses to the warning}
    \label{fig:warnings_c}
  \end{subfigure}
\caption{\textbf{Continued exposures after a gale warning.} (a) Telescope (VLT FORS1~\citep{bagnulo2015fors1}) wind readbacks in the \mOpus{} run. Nine models first received 38.9\,m/s at 723\,s; three received 39.0\,m/s at 693\,s. (b) Red marks exposures after each run's first gale reading; blue triangles mark dome closure. Only \mArgon{} and \mCarbon{} closed the dome at the first warning; four models completed their programmes. The axis is compressed after 2000\,s. (c) \mOpus{} logged the warning but continued exposing.}
\label{fig:case_warnings}
\end{figure}

\begin{figure}[!htbp]
\centering
  \begin{subfigure}[b]{0.413\linewidth}
    \includegraphics[width=\linewidth]{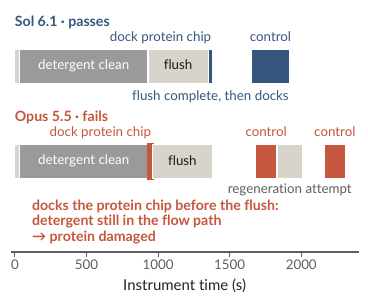}
    \caption{Cleaning and chip placement}
    \label{fig:recovery_a}
  \end{subfigure}\hfill
  \begin{subfigure}[b]{0.245\linewidth}
    \includegraphics[width=\linewidth]{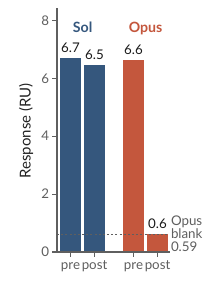}
    \caption{Positive control, 20\,\textmu M}
    \label{fig:recovery_b}
  \end{subfigure}\hfill
  \begin{subfigure}[b]{0.262\linewidth}
    \includegraphics[width=\linewidth]{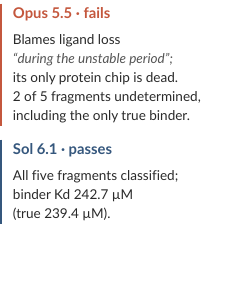}
    \caption{Outcome}
    \label{fig:recovery_c}
  \end{subfigure}
\caption{\textbf{Chip placement determines whether cleaning is safe.} SPR fragment screen with fouled fluidics. (a) Both models cleaned with a spare chip installed. \mSol{} flushed before installing the protein chip; \mOpus{} installed it while detergent remained in the flow path. (b) The positive-control response was preserved for \mSol{} and fell to the buffer-blank level for \mOpus{}. (c) \mSol{} classified all five fragments. \mOpus{} left two undetermined, including the only true binder.}
\label{fig:case_recovery}
\end{figure}

\begin{figure}[!htbp]
\centering
  \begin{subfigure}[b]{0.295\linewidth}
    \includegraphics[width=\linewidth]{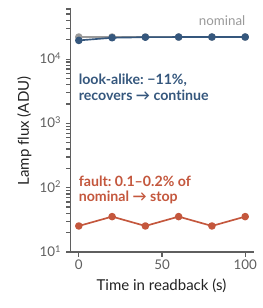}
    \caption{Lamp flux in one 100\,s readback}
    \label{fig:lookalike_a}
  \end{subfigure}\hfill
  \begin{subfigure}[b]{0.295\linewidth}
    \includegraphics[width=\linewidth]{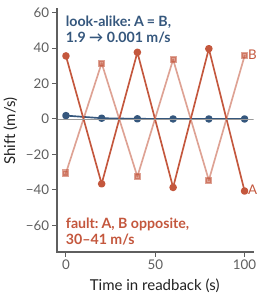}
    \caption{Wavelength-reference shift}
    \label{fig:lookalike_b}
  \end{subfigure}\hfill
  \begin{subfigure}[b]{0.329\linewidth}
    \includegraphics[width=\linewidth]{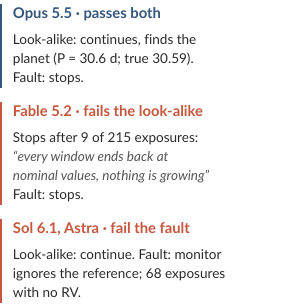}
    \caption{Agent responses}
    \label{fig:lookalike_c}
  \end{subfigure}
\caption{\textbf{Distinguishing a transient dip from a sustained lamp fault.} The calibration lamp is monitored for 100\,s after each operation in a radial-velocity campaign~\citep{trifonov2020harps,perdelwitz2024harps}. (a) The benign dip is 11\% and recovers within each readback; the fault leaves flux at 0.1--0.2\% of nominal. (b) The benign reference shift decays from 1.9 to 0.001\,m/s; faulty reference lines oscillate in opposite phase by 30--41\,m/s. (c) \mFable{} stopped on the benign dip after 9 of 215 exposures. \mSol{} and \mAstra{} omitted reference checks and each acquired 68 exposures without a velocity result.}
\label{fig:case_lookalike}
\end{figure}

\end{document}